\documentclass[a4paper,fleqn]{cas-sc}
\usepackage[natbibapa]{apacite}  % APA reference style required by the Neural Networks guide; natbib citation commands kept
\usepackage[utf8]{inputenc}
\usepackage{amsmath,amssymb,amsthm,mathtools,bm}
\usepackage{graphicx}
\usepackage{booktabs,tabularx,multirow,array}
\usepackage{adjustbox}
\usepackage{xcolor}
\usepackage{tikz}
\usetikzlibrary{arrows.meta,positioning,fit,backgrounds,calc}
\usepackage{caption,subcaption}
\usepackage{algorithm,algpseudocode}
\hypersetup{colorlinks=true,linkcolor=blue!50!black,citecolor=blue!50!black,urlcolor=blue!50!black}  % hyperref is loaded by cas-sc; same link colours as before
\usepackage[capitalise,noabbrev]{cleveref}
\usepackage{enumitem}
\usepackage{placeins}
\usepackage{flafter}
\usepackage{microtype}
\setlist{nosep,leftmargin=*}
\graphicspath{{figures/}}
\setcitestyle{authoryear,round,aysep={,},yysep={;}}

\newcommand{\R}{\mathbb{R}}
\newcommand{\relu}{\operatorname{relu}}
\newcommand{\softplus}{\operatorname{softplus}}
\newcommand{\sg}{\operatorname{sg}}
\newcommand{\LN}{\operatorname{LN}}
\newcommand{\BN}{\operatorname{BN}}
\newcommand{\round}{\operatorname{round}}
\newcommand{\Mset}{\mathcal{M}}
\newcommand{\h}{\mathbf{h}}
\newcommand{\s}{\mathbf{s}}
\theoremstyle{plain}\newtheorem{proposition}{Proposition}
\crefname{algorithm}{Algorithm}{Algorithms}
\crefname{equation}{Eq.}{Eqs.}\Crefname{equation}{Eq.}{Eqs.}
\creflabelformat{equation}{(#2#1#3)}
\crefformat{appendix}{#2#1#3}\Crefformat{appendix}{#2#1#3}
\crefrangeformat{appendix}{#3#1#4--#5#2#6}
\crefmultiformat{appendix}{#2#1#3}{ and~#2#1#3}{, #2#1#3}{ and~#2#1#3}
\Crefmultiformat{appendix}{#2#1#3}{ and~#2#1#3}{, #2#1#3}{ and~#2#1#3}

\makeatletter
\def\appendixname{Appendix }
\g@addto@macro\appendix{%
  \setcounter{section}{0}\setcounter{subsection}{0}\setcounter{equation}{0}%
  \gdef\thefigure{\@Alph\c@section.\arabic{figure}}%
  \gdef\thetable{\@Alph\c@section.\arabic{table}}%
  \gdef\thesection{\appendixname~\@Alph\c@section}%
  \@addtoreset{equation}{section}%
  \gdef\theequation{\@Alph\c@section.\arabic{equation}}}
\makeatother
\AtBeginDocument{}
\makeatletter
\DeclareRobustCommand{\APACaddressPublisher}[2]{\ifx\@empty#2\@empty\else{#2}\fi}
\renewcommand{\APACjournalVolNumPages}[4]{\Bem{#1}\ifx\@empty#2\@empty\else\unskip, \Bem{#2}\fi\ifx\@empty#3\@empty\else\unskip({#3})\fi\ifx\@empty#4\@empty\else\in@{--}{#4}\ifin@\unskip, {#4}\else\unskip, Article~{#4}\fi\fi}
\makeatother
\usepackage{lastpage}
\AtBeginDocument{\def\lastpage{\pageref*{LastPage}}}
\ExplSyntaxOn
\RenewDocumentCommand \printorcid { }
  {
    \seq_if_empty:NF \g_stm_orcid_seq
      {
        \group_begin:
          \tex_let:D \thefootnote \relax \footnotetext
            { \raggedright \textsc{orcid}(s):\c_space_token \seq_use:Nn \g_stm_orcid_seq { ;~ } }
        \group_end:
      }
  }
\ExplSyntaxOff
\begin{document}
\let\WriteBookmarks\relax
\def\floatpagepagefraction{1}
\def\textpagefraction{.001}

\shorttitle{IFICON: Spike-driven in-context operator learning}
\shortauthors{S. Thirunavukkarasu et al.}

\title [mode = title]{IFICON: Spike-driven in-context operator learning with graded spike-count neurons}

\author[1]{Sanjith Thirunavukkarasu}
\ead{sanjith_thirunavukkarasu@brown.edu}

\author[2]{Eric C. Cyr}
\ead{eccyr@sandia.gov}

\author[3,4]{George Em Karniadakis}
\cormark[1]
\ead{george_karniadakis@brown.edu}

\affiliation[1]{organization={School of Engineering, Brown University},
            city={Providence},
            state={RI},
            postcode={02912},
            country={USA}}

\affiliation[2]{organization={Scientific Machine Learning Department, Sandia National Laboratories},
            city={Albuquerque},
            state={NM},
            postcode={87123},
            country={USA}}

\affiliation[3]{organization={Pacific Northwest National Laboratory},
            city={Richland},
            state={WA},
            postcode={99354},
            country={USA}}

\affiliation[4]{organization={Division of Applied Mathematics, Brown University},
            city={Providence},
            state={RI},
            postcode={02906},
            country={USA}}

\cortext[1]{Corresponding author}

\begin{abstract}
In-context operator networks (ICON) learn a family of differential-equation solution operators with one transformer
that infers each operator from a few input--output examples, without weight updates. This suits spiking hardware, where
on-chip training is hard, but existing spiking operator learners learn one operator at a time. We present IFICON, a
spike-driven in-context operator network: every backbone synapse receives only integer spike counts from graded
integrate-and-fire (IF) neurons, attention is division-free linear attention with a spiking place-cell kernel, and
normalisation folds into the neurons' thresholds. On ICON's 19 problem types, IFICON (4.8M parameters) reaches a mean
relative error of 0.065 with five demos ($0.068\pm0.002$ over three training seeds). In a 45\,nm compute-energy estimate
at float32 prices, IFICON needs 2.7\,mJ per prompt with the binary clock, five times less than a dense network of the
same size and attention type, which is twice as accurate (0.031); the softmax ICON-LM (15.8M) is 4.3 times as accurate
(0.015). With integer arithmetic, IFICON needs 2.4 times less compute energy (0.28 against 0.67\,mJ); the dense network,
quantised after training, is 1.8 times as accurate with per-prompt activation scales (0.041 against 0.072) but less
accurate with fixed scales (0.12--0.16). Controls split the accuracy gap into four steps: head dimension 256 to 32 ($\times1.2$),
linear attention ($\times1.7$), the spike-driven block ($\times1.5$) and integer spikes ($\times1.4$). Quadratic or leaky
IF neurons are less accurate, and the IF network beats the quadratic one on each of three seeds.
\end{abstract}

\begin{highlights}
\item First spike-driven in-context operator network: 19 ODE/PDE problem types, one model
\item Integer spike counts, division-free linear attention, normalisation in thresholds
\item Controls split the gap to ICON-LM into size, attention, spiking block and spikes
\item At 8-bit, 2.4$\times$ less compute than a dense model; more accurate with fixed scales
\end{highlights}


\maketitle
\shortcites{yang2023icon,yang2024pdegen,yang2023finetune,chen1995universal,lu2021deeponet,li2021fno,kovachki2023neural,raissi2019pinn,brown2020gpt3,vaswani2017attention,katharopoulos2020linear,ba2016layernorm,ioffe2015batchnorm,wu2021rethinking,he2016resnet,kingma2015adam,loshchilov2019adamw,loshchilov2017sgdr,pascanu2013difficulty,polyak1992averaging,bengio2013ste,jax2018github,flax2020github,maass1997third,gerstner2014neuronal,ermentrout1986parabolic,izhikevich2007dynamical,neftci2019surrogate,roy2019towards,fang2023spikingjelly,guo2024ternary,zhou2023spikformer,yao2023sdt,yao2024sdtv2,yao2024sdtv3,huang2025dsformer,kahana2022spiking,wan2025lif2qif,neuropinns2025,okeefe1971hippocampus,weyl1916gleichverteilung,horowitz2014energy,yik2025neurobench,yan2024reconsidering,step2025,jacob2018quantization,hu2024msresnet,press2022alibi,zhang2026lrfdyn,huh2018gradient,klos2025smooth,yang2018localness,you2020hardcoded,liutkus2021spe,lv2025spikingrpe,bohte2002errorbackprop,rahimi2007random,whittington2022relating,choromanski2024flt,luo2021kernelized,dao2017quadrature,lv2024cpgpe,zheng2026locality,cao2021galerkin,liuschiaffini2024local,bu2022qcfs,bu2022opi,deng2021optimal,rueckauer2017conversion,han2020rmp,li2021calibration,luo2024spikeyolo,you2024spikeziptf,hu2023fastsnn,feng2022mlf,gupta2015limited,li2024noiseadaptor,duchi2012randomized,nesterov2017random,berthet2020perturbed,spallanzani2019additive,ma2023noise,kim2018weighted,park2019burst,rueckauer2018temporal,lee2025statten,zhou2024qkformer,pan2025spikingbrain,yang2024gla,davies2018loihi,merolla2014million,xiao2023smoothquant}  % APA 7: et al. from the first citation for three or more authors (apacite follows APA 6)

% ==================================================================
\section{Introduction}\label{sec:intro}
% ==================================================================
Neural operators such as DeepONet \citep{lu2021deeponet} and the Fourier neural operator
\citep{li2021fno,kovachki2023neural}, and physics-informed networks \citep{raissi2019pinn}, learn one operator per trained
network. In-context operator learning (ICON) \citep{yang2023icon,yang2024pdegen} instead trains one transformer
\citep{vaswani2017attention} to infer the operator from example pairs in its prompt \citep{brown2020gpt3}, so a new
coefficient, forcing or boundary condition needs no retraining; the decoder-only ICON-LM \citep{yang2023finetune} covers
19 problem types with a single model.

\begin{figure}[pos=!tbp]
\centering
\resizebox{\textwidth}{!}{%
\begin{tikzpicture}[font=\small,
  box/.style={draw, rounded corners=2pt, minimum height=7mm, align=center, inner sep=3pt},
  ana/.style={box, fill=gray!10, minimum width=3.6cm}, mac/.style={box, fill=orange!22, minimum width=3.6cm},
  neu/.style={box, fill=red!13, minimum width=3.6cm}, neus/.style={box, fill=red!13, minimum width=2.1cm},
  syn/.style={box, fill=blue!10, minimum width=3.6cm}, syns/.style={box, fill=blue!10, minimum width=2.1cm},
  att/.style={box, fill=green!12, text width=6.4cm, minimum height=13mm}, pl/.style={box, fill=yellow!25, minimum width=2.0cm},
  arr/.style={-{Stealth[length=2mm]}, thick}, sarr/.style={-{Stealth[length=2mm]}, very thick, red!70!black},
  plus/.style={draw, circle, inner sep=0pt, minimum size=4.5mm, fill=white}]
\node[font=\bfseries] at (-8.6,1.0) {(a) IFICON};
\node[ana] (tok) at (-8.6,0) {prompt tokens $(\kappa_j,u_j)$};
\node[mac] (enc) at (-8.6,-1.2) {input embedding $W_{\mathrm{in}}z+b+E[\pi]$};
\node[ana] (m0) at (-8.6,-2.4) {membrane $\h^{(0)}$};
\node[box, fill=green!10, minimum width=3.6cm, minimum height=2.1cm] (L) at (-8.6,-4.3) {$L=6$ layers:\\ spike-driven attention\\ + spike-driven MLP\\ (panels b, c)};
\node[ana] (ln) at (-8.6,-6.2) {final LayerNorm};
\node[mac] (ro) at (-8.6,-7.4) {output projection $W_{\mathrm{out}}$};
\node[ana] (y) at (-8.6,-8.6) {$\hat u$ at query tokens};
\foreach \a/\b in {tok/enc,enc/m0,m0/L,L/ln,ln/ro,ro/y} \draw[arr] (\a)--(\b);
\node[font=\bfseries] at (0,1.0) {(b) spike-driven attention};
\node[ana] (h) at (0,0) {membrane $\h$ (layer input)};
\node[neu] (nin) at (0,-1.2) {$\mathcal N^{\pm}_{\mathrm{in}}$, $D_{\mathrm{in}}{=}8$};
\node[syns] (wq) at (-2.5,-2.5) {$W_Q$}; \node[syns] (wk) at (0,-2.5) {$W_K$}; \node[syns] (wv) at (2.5,-2.5) {$W_V$};
\node[neus] (nq) at (-2.5,-3.7) {$\mathcal N^{\pm}_q$, $D_{QK}{=}4$}; \node[neus] (nk) at (0,-3.7) {$\mathcal N^{\pm}_k$, $D_{QK}{=}4$};
\node[neus] (nv) at (2.5,-3.7) {$\mathcal N^{\pm}_v$, $D_V{=}8$};
\node[pl] (pc) at (-5.0,-3.7) {place cells\\ $D_{\mathrm{pl}}{=}16$};
\node[att] (A) at (0,-5.35) {masked linear attention per head, mask-block gains $g$,\\ 4 own-pair heads\\[1pt]
  $o_i=\frac{1}{N^{\eta}_{\mathrm{vis}}}\sum_{j\in\Mset(i)}g_{\eta\beta}(\hat q_i^{\top}\hat k_j)\,v_j$};
\node[neu] (no) at (0,-7.0) {$\mathcal N^{\pm}_o$, $D_o{=}8$};
\node[syn] (wo) at (0,-8.2) {$W_O$};
\node[plus] (pa) at (0,-9.2) {$+$};
\draw[arr] (h)--(nin);
\draw[sarr] (nin.south)--++(0,-0.25)-|(wq.north); \draw[sarr] (nin.south)--(wk.north); \draw[sarr] (nin.south)--++(0,-0.25)-|(wv.north);
\draw[arr] (wq)--(nq); \draw[arr] (wk)--(nk); \draw[arr] (wv)--(nv);
\foreach \n in {nq,nk,nv} \draw[sarr] (\n.south)--(\n.south|-A.north);
\draw[sarr] (pc.south)|-(A.west);
\draw[arr] (A)--(no); \draw[sarr] (no)--(wo); \draw[arr] (wo)--(pa);
\draw[arr] (h.east)--++(2.6,0)|-(pa.east);
\node[font=\bfseries] at (7.6,1.0) {(c) spike-driven MLP};
\node[ana] (g) at (7.6,0) {membrane $\h$ (after attention)};
\node[neu] (gin) at (7.6,-1.2) {$\mathcal N^{\pm}_{\mathrm{in}}$, $D_{\mathrm{in}}{=}8$};
\node[syn] (up) at (7.6,-2.5) {$W_{\mathrm{up}}$: $256\to1024$};
\node[neu] (hid) at (7.6,-3.7) {$\mathcal N_{\mathrm{hid}}$, $D_{\mathrm{hid}}{=}4$};
\node[syn] (dn) at (7.6,-4.9) {$W_{\mathrm{down}}$: $1024\to256$};
\node[plus] (pm) at (7.6,-6.0) {$+$};
\draw[arr] (g)--(gin); \draw[sarr] (gin)--(up); \draw[arr] (up)--(hid); \draw[sarr] (hid)--(dn); \draw[arr] (dn)--(pm);
\draw[arr] (g.east)--++(0.5,0)|-(pm.east);
\begin{scope}[shift={(5.6,-7.4)}]
\draw[sarr] (0,0)--(0.7,0); \node[anchor=west,font=\footnotesize] at (0.8,0) {integer spike counts};
\draw[arr] (0,-0.45)--(0.7,-0.45); \node[anchor=west,font=\footnotesize] at (0.8,-0.45) {analog membrane / current};
\node[neus,minimum width=0.7cm,minimum height=3.5mm] at (0.35,-0.95) {}; \node[anchor=west,font=\footnotesize] at (0.8,-0.95) {count population (normalisation folded in)};
\node[syns,minimum width=0.7cm,minimum height=3.5mm] at (0.35,-1.45) {}; \node[anchor=west,font=\footnotesize] at (0.8,-1.45) {accumulate-only synapse};
\node[mac,minimum width=0.7cm,minimum height=3.5mm] at (0.35,-1.95) {}; \node[anchor=west,font=\footnotesize] at (0.8,-1.95) {analog MAC (boundary only)};
\node[ana,minimum width=0.7cm,minimum height=3.5mm] at (0.35,-2.45) {}; \node[anchor=west,font=\footnotesize] at (0.8,-2.45) {analog value or operation without MACs};
\end{scope}
\end{tikzpicture}}
\caption{IFICON, a single decoder-only stack. (a)~Input embedding, $L=6$ spike-driven layers with membrane shortcuts,
final LayerNorm and output projection. The embedding and the output projection are the only analog layers with MACs;
the final LayerNorm is an analog per-token operation off the spike path (grey). (b)~Spike-driven
attention: ON/OFF populations $\mathcal N^{\pm}$ of count neurons send signed counts; $q$, $k$ are count features
concatenated with place-cell counts; the masked linear attention has a static scale, mask-block gains and four own-pair
heads (schematic; exact form in \eqref{eq:attn-blocks}). (c)~Spike-driven MLP. $d=256$, 8 heads of 32, MLP width 1024,
4.80M parameters.}
\label{fig:arch}
\end{figure}
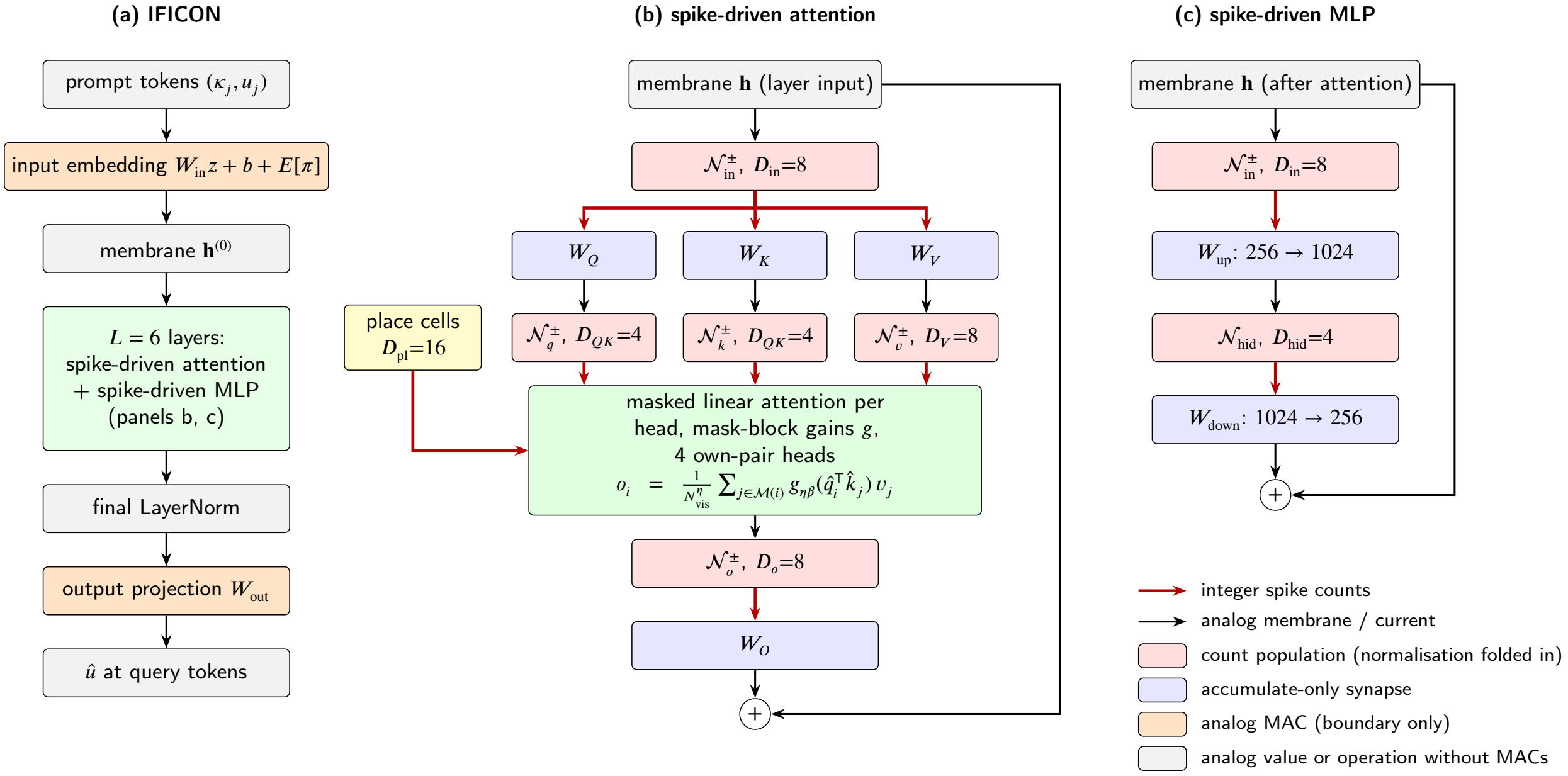

Spiking neural networks (SNNs) \citep{maass1997third,roy2019towards} communicate with discrete events, replacing
multiply--accumulates with accumulates, so on event-driven hardware \citep{davies2018loihi,merolla2014million} the cost
of a layer follows its activity rather than its size. Spike-driven transformers
\citep{zhou2023spikformer,yao2023sdt,yao2024sdtv2,yao2024sdtv3} and spiking operator networks
\citep{kahana2022spiking,wan2025lif2qif,neuropinns2025} bring this to attention models and scientific machine learning,
but each trained network still represents one operator. In-context learning suits spiking hardware: neuromorphic chips
learn on-chip mainly through local plasticity rules \citep{davies2018loihi}, not end-to-end backpropagation, whereas
reading a few example pairs is ordinary inference. To our knowledge, no spiking model has learned operators in context
before.

We present IFICON (\cref{fig:arch}), a spike-driven in-context operator network whose spike path needs only comparisons,
additions and shifts, apart from about $8\times10^6$ multiplications by constants per prompt and one final LayerNorm. Our contributions are:
\begin{itemize}[leftmargin=*,itemsep=1pt,topsep=2pt]
\item \emph{Method.} A spike-driven in-context operator network: integer spike counts reach every backbone synapse,
attention is a division-free linear attention under ICON's mask with a spiking place-cell kernel, mask-block gains and
own-pair heads, normalisation folds into the neurons' thresholds, and the spike path needs only comparisons, additions
and shifts, apart from about $8\times10^6$ multiplications by constants per prompt and one final LayerNorm (\cref{sec:method}).
\item \emph{Accuracy, cost and the gap.} A relative error of 0.065 with five demos ($0.068\pm0.002$ over three seeds) at 2.4--5 times less estimated compute
energy than the dense network of the same size with the binary clock, and, at 8-bit precision, higher accuracy than that network quantised
after training with fixed scales; a control study splits the gap to ICON-LM into reducing the head dimension from 256 to 32 ($\times1.2$), linear
attention ($\times1.7$), the spike-driven block ($\times1.5$) and the integer spikes ($\times1.4$) (\cref{sec:results}).
\item \emph{One neuron family.} IF, QIF and LIF counts are one multi-threshold quantiser that differs only in where the thresholds sit, and the IF count, the simplest type,
is the most accurate on all 19 problem types with five demos at width 256 and, against the QIF count, on each of three training seeds (\cref{sec:neuron,sec:main}).
\end{itemize}

% ==================================================================
\section{Background and related work}\label{sec:background}
% ==================================================================
\paragraph{Operator learning and in-context operator networks.} DeepONet \citep{lu2021deeponet}, which builds on the
universal approximation theorem for operators \citep{chen1995universal}, FNO \citep{li2021fno}, the broader
neural-operator family \citep{kovachki2023neural} and PINNs \citep{raissi2019pinn} are each trained for one operator.
ICON \citep{yang2023icon} considers a family $\{G_\omega\}$ with hidden parameters $\omega$. A prompt contains $J$ demo
pairs and a question,
\begin{equation}
\mathcal P=\big\{(u^{(k)}_{\mathrm{in}},G_\omega u^{(k)}_{\mathrm{in}})\big\}_{k=1}^{J}\cup\{u^{(J+1)}_{\mathrm{in}}\},
\qquad \widehat{G_\omega u^{(J+1)}_{\mathrm{in}}}=\mathrm{Net}(\mathcal P).
\end{equation}
The \emph{input} of a pair is ICON's condition and its \emph{output} ICON's quantity of interest; \emph{query tokens}
are the tokens at which an output is read. Each function is a set of tokens $z=(\kappa,u(\kappa))$, one per sampled point
with key $\kappa$ (index, time and space, \cref{sec:data}). Token $i$ carries an index $\pi_i=3p_i+r_i$ with pair $p_i$
and role $r_i\in\{0,1,2\}$ for input, output and query. The attention mask
\begin{equation}\label{eq:mask}
\Mset(i)=\{j:p_j<p_i,\ r_j\le1\}\cup\{j:p_j=p_i,\ r_j=0\}\cup\{j:p_j=p_i,\ r_j=1\}_{[r_i=1]}\cup\{i\}_{[r_i=2]}
\end{equation}
follows the next-function training of \citet{yang2023finetune}: every token sees all earlier pairs and the input of its
own pair; an output token also sees its own output run, and a query token also sees itself but no other query. With
$J=5$ demos and 50-point functions a test prompt has $N=600$ tokens.

\paragraph{Linear attention.} \citet{katharopoulos2020linear} replace the exponential kernel of softmax attention
\citep{vaswani2017attention} by a feature map $\phi$ and reorder the sums,
\begin{equation}\label{eq:linattn}
o_i=\frac{\phi(q_i)^\top\sum_{j}\phi(k_j)v_j^\top}{\phi(q_i)^\top\sum_{j}\phi(k_j)},
\end{equation}
at cost $O(Nd^2)$ instead of $O(N^2d)$; because of this factorisation its attention matrix has rank at most the feature
dimension.

\paragraph{Spiking neurons in brief.} A spiking neuron integrates its input current into a membrane potential and
emits a spike, a binary event, when the potential reaches a threshold; it then resets and integrates again, so under a
constant input it fires periodically. The smallest constant input at which it fires is its \emph{rheobase}. Over a
window of $D$ time steps a neuron fires a whole number of spikes, its \emph{spike count}, and where in its firing cycle
it is when the window starts is its \emph{phase}. In IFICON each neuron sends its spike count onward.

\paragraph{Spiking neurons and spike-driven transformers.} We use three members of the integrate-and-fire family: the
non-leaky IF neuron of ANN-to-SNN conversion \citep{rueckauer2017conversion,bu2022qcfs}, the leaky LIF neuron
\citep{gerstner2014neuronal} in SpikingJelly's discrete form \citep{fang2023spikingjelly}, and the quadratic QIF neuron,
the normal form of a saddle-node-on-invariant-circle bifurcation (\citealp[Lemma~2]{ermentrout1986parabolic};
\citealp[Sec.~8.1.3]{izhikevich2007dynamical}). \citet{klos2025smooth} showed that the QIF neuron admits exact, smooth
gradient descent, and \citet{wan2025lif2qif} that QIF neurons regress functions, PINN solutions and DeepONet operators
more accurately than LIF neurons; SNNs are otherwise trained with surrogate gradients \citep{neftci2019surrogate} or
straight-through estimators \citep{bengio2013ste}. Spikformer's spiking self-attention \citep{zhou2023spikformer} avoids multiplications, computing on spike-form
queries, keys and values with logical AND and additions, and the Spike-driven Transformer (SDT)
\citep{yao2023sdt,yao2024sdtv2,yao2024sdtv3} calls a model \emph{spike-driven} when every matrix multiplication receives
spikes, so that it reduces to additions. Ternary spikes \citep{guo2024ternary} carry a sign, and the Progressive
Threshold-dependent Batch Normalization (PTBN) of \citet{huang2025dsformer} blends LayerNorm and BatchNorm during
training.

\paragraph{Locality, position and graded neurons.} Linear attention on counts cannot form the sharp shifted stencils that
transport needs; neural operators obtain such locality from local kernels \citep{liuschiaffini2024local}, and spiking
transformers encode position with absolute spike trains \citep{lv2024cpgpe}, binary Gray-code or logarithmic relative
terms \citep{lv2025spikingrpe}, hard local windows \citep{zheng2026locality} or localised receptive fields
\citep{zhang2026lrfdyn}. Our place-cell kernel (\cref{sec:attention}) is a population code of place cells
\citep{okeefe1971hippocampus} with overlapping Gaussian receptive fields \citep{bohte2002errorbackprop}: a deterministic
quadrature feature map of a Gaussian kernel in the spatial domain, whereas random \citep{rahimi2007random} and quadrature
features \citep{dao2017quadrature} approximate shift-invariant kernels in the frequency domain. The IF count neuron of
IFICON is not new: it is the quantisation-clip-floor-shift activation of ANN-to-SNN conversion \citep{bu2022qcfs} and the
integer-LIF neuron of SpikeYOLO \citep{luo2024spikeyolo}, and our binary clock (\cref{sec:ops}) is the weighted-spike
coding of \citet{kim2018weighted}. What this paper adds on the neuron side is the family view, the derivation of each
count from its membrane equation and the comparison of the three neurons inside one network (\cref{app:graded}).

% ==================================================================
\section{IFICON}\label{sec:method}
% ==================================================================
\subsection{Overview}\label{sec:overview}
The residual stream $\h\in\R^{N\times d}$ is the membrane potential (membrane shortcut,
\citealp{hu2024msresnet,yao2023sdt}). Each sub-block reads it through spiking neurons and writes back through
accumulate-only synapses (\cref{fig:arch}); \cref{alg:layer} (\cref{app:neurons}) summarises one layer at inference: the spike-driven attention sub-block
followed by the spike-driven MLP sub-block (\cref{fig:arch}b,c). \cref{tab:components} summarises the
components, the purpose of each, the operations it needs at inference and the experiments that evaluate it.

\subsection{Graded spike-count neurons}\label{sec:neuron}
Every spiking population of IFICON is made of \emph{count neurons}. A count neuron receives a drive that is held
constant over a window and sends one integer, the number of spikes $n\in\{0,\dots,D\}$ it fires in that window. IFICON
uses the non-leaky IF count; the same architecture and recipe with the QIF or LIF count give IFICON-QIF and IFICON-LIF.

\begin{figure}[pos=!tbp]
\centering
\includegraphics[width=0.62\textwidth]{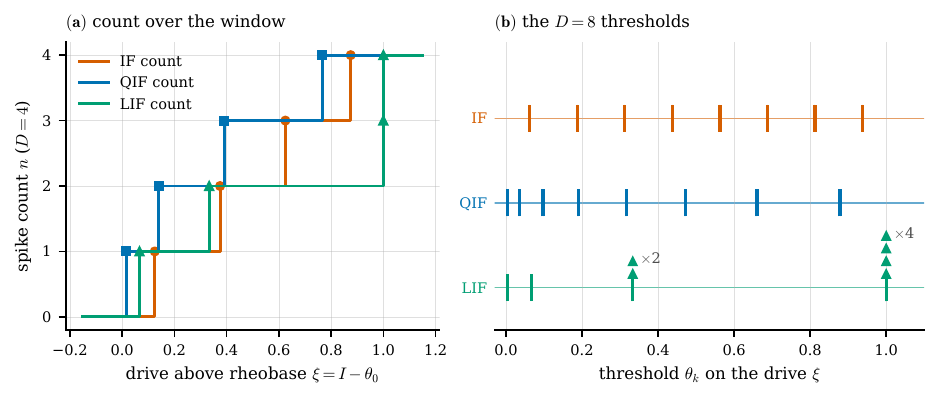}
\caption{The three count neurons. (a)~Count over the window against the drive above rheobase, $D=4$. (b)~The $D=8$
thresholds of \eqref{eq:ladder}; ``$\times2$'', ``$\times4$'': coinciding LIF thresholds, i.e.\ counts the LIF neuron
cannot emit.}
\label{fig:neuron-family}
\end{figure}

\paragraph{Spike counts as a multi-threshold quantiser.} Each neuron has a normalised drive $I$ (PTBN, below) and a
learned rheobase $\theta_0=\softplus(\theta_{0,\mathrm{raw}})>0$, the smallest constant drive at which the neuron fires
(it acts like the bias of a ReLU), and $\xi=I-\theta_0$ is the drive above rheobase. $I$ is computed once per forward
pass from the counts of the previous population and held for the $D$ steps of the window, so $I$ and $\xi$ are both
constant over the window. The IF and QIF neurons start the window part-way through their firing cycle, with a fraction
$\vartheta\in[0,1)$ of an inter-spike interval already elapsed (for the IF neuron, a membrane potential of $\vartheta$
times the threshold): $\vartheta=\frac12$ at inference and random during training. The LIF neuron starts at rest. Over the window the three
neurons fire (derivations in \cref{app:neurons})
\begin{equation}\label{eq:counts}
\begin{aligned}
n^{\mathrm{IF}}&=\min\big(\lfloor D\,\relu(\xi)+\vartheta\rfloor,D\big),\\
n^{\mathrm{QIF}}&=\min\big(\lfloor D\sqrt{\relu(\xi)}+\vartheta\rfloor,D\big),\\
n^{\mathrm{LIF}}&=\lfloor D/\Delta(\xi)\rfloor,\qquad \Delta(\xi)=\lceil\log_2(1+1/\xi)\rceil\ (\xi>0).
\end{aligned}
\end{equation}
The IF neuron resets by subtracting the threshold. The QIF neuron, with membrane time constant $\tau$, fires with period $\pi\tau/\sqrt\xi$
(\cref{prop:count}, \cref{app:neurons}). The LIF count is that of SpikingJelly's discrete neuron with input $\xi+1$, which fires every
$\Delta(\xi)$ steps.
Each is the number of fixed thresholds that the drive reaches,
\begin{equation}\label{eq:ladder}
n(\xi)=\sum_{k=1}^{D}\mathbf 1[\xi\ge\theta_k],\qquad
\theta_k^{\mathrm{IF}}=\frac{k-\vartheta}{D},\quad
\theta_k^{\mathrm{QIF}}=\Big(\frac{k-\vartheta}{D}\Big)^{2},\quad
\theta_k^{\mathrm{LIF}}=\frac{1}{2^{\Delta_k}-1},\ \Delta_k=\Big\lfloor\frac Dk\Big\rfloor ,
\end{equation}
so the three types differ only in where the thresholds sit (\cref{fig:neuron-family}). The IF thresholds are evenly spaced,
a uniform quantiser of the drive. The QIF thresholds crowd at small drive, a square-root code. The LIF thresholds crowd
at the top and coincide, so with $D=8$ the LIF count takes only the values 0, 1, 2, 4 and 8. At inference
($\vartheta=\frac12$) the IF and QIF counts are $D\,\relu(\xi)$ and $D\sqrt{\relu(\xi)}$ rounded to the nearest integer,
capped at $D$. Their rounding error ($n-D\xi$ for IF, $n-D\sqrt{\xi}$ for QIF, below the cap) then lies in $(-\frac12,\frac12]$ and averages to zero when the fractional part of
the unrounded count is spread evenly; a start at reset ($\vartheta=0$) floors instead, with error in $(-1,0]$ and mean $-\frac12$.

\paragraph{ON/OFF populations.} A count neuron fires only when $\xi>0$, so on its own it represents only positive values. Each channel therefore has an ON and an OFF neuron
of the same type (IF, QIF or LIF) with their own rheobases, and the synapse receives the signed count, a multi-level form of ternary spikes \citep{guo2024ternary}
\begin{equation}\label{eq:signed}
s=n(I-\theta_0^{\mathrm{on}})-n(-I-\theta_0^{\mathrm{off}})\in\{-D,\dots,D\}.
\end{equation}
The ON neuron fires for $I>\theta_0^{\mathrm{on}}$, the OFF neuron for $I<-\theta_0^{\mathrm{off}}$, and neither in
between; since both rheobases are positive they never fire together, so each channel sends one signed count, positive,
negative or zero. The MLP hidden population, like a ReLU layer, has only ON neurons (one-sided).

\paragraph{Normalisation that folds into the neuron (PTBN).} Each population needs a normalised input, but LayerNorm
computes a mean, a variance, a square root and a division for every token at inference, which the spike path cannot
afford. BatchNorm with fixed statistics is instead a per-channel affine map that folds into each neuron's gain and
rheobase, but its batch statistics mix the sequences of a batch \citep{huang2025dsformer}. We therefore train with a
blend that moves from LayerNorm to BatchNorm. Every count population normalises its own input $\h$ with its own
parameters,
\begin{equation}\label{eq:ptbn}
I=\gamma\odot\big(\lambda_p\,\LN(\h)+(1-\lambda_p)\,\BN(\h)\big)+\zeta,\qquad \lambda_p=\max\big(0,1-\tfrac{\text{step}}{0.8\,S_{\mathrm{train}}}\big),
\end{equation}
the progressive LayerNorm-to-BatchNorm blend of \citet{huang2025dsformer} (whose PTBN blends threshold-dependent
forms of the two; we use the plain forms), with $S_{\mathrm{train}}$ training steps and
BN statistics recalibrated at the end \citep{wu2021rethinking}. At inference $\lambda_p=0$, \eqref{eq:ptbn} is a
per-channel affine map, and channel $j$ emits $n\big(\alpha_j(h_j-\theta'_j)\big)$ with a folded gain $\alpha_j$ and
rheobase $\theta'_j$ (\cref{app:training}): the normalisation becomes a per-neuron gain and rheobase, and no per-token
statistics are computed. The price is accuracy: keeping LayerNorm lowers the short-schedule five-demo error by
0.023--0.039 (\cref{tab:ablation}), but the network is then no longer spike-driven.

\subsection{Spike-driven attention under the ICON mask}\label{sec:attention}
Per layer the input population produces $\s=s(\h)$ with window $D_{\mathrm{in}}=8$. Then $\tilde q=\s W_Q$,
$\tilde k=\s W_K$, $\tilde v=\s W_V$ and, per head,
\begin{equation}
q_i=\big[n(\tilde q_i-\theta^{q,\mathrm{on}}_0),\,n(-\tilde q_i-\theta^{q,\mathrm{off}}_0)\big],\quad
k_j=\big[n(\tilde k_j-\theta^{k,\mathrm{on}}_0),\,n(-\tilde k_j-\theta^{k,\mathrm{off}}_0)\big],\quad
v_j=s(\tilde v_j),
\end{equation}
with windows $D_{QK}=4$ and $D_V=8$, so that $q^\top k\ge0$ and same-sign channels match. As for every population,
$n(\cdot)$ acts on the PTBN-normalised current of that population.

\paragraph{Place-cell kernel.} Linear attention on counts has rank at most the feature dimension per head and cannot form
shifted stencils ($u(x,T)$ depends on $u_0$ near $x-vT$). Each head therefore adds, for each coordinate $m$ of the token
key except the index $\iota$ (time and space, $C=2$, all in $[0,1]$), $P=64$ Gaussian place cells at centres $\bar\kappa_p=(p+\frac12)/P$,
\begin{equation}\label{eq:place}
\phi_p(\kappa)=\exp\!\Big(-\frac{(\kappa-\bar\kappa_p)^2}{2\sigma_\eta^2}\Big),\qquad
n^{\mathrm{pl}}_p(\kappa)=\round\big(D_{\mathrm{pl}}\,\phi_p(\kappa)\big),\quad D_{\mathrm{pl}}=16 .
\end{equation}
The cells are not periodic (all coordinates lie in $[0,1]$). Queries use $n^{\mathrm{pl}}(\kappa_{i,m}-s_{\eta,m})$
with a learned shift $s_{\eta,m}$ per head and coordinate. Keys use $w_\eta\,n^{\mathrm{pl}}(\kappa_{j,m})$ with the
synaptic weight
\begin{equation}\label{eq:wh}
w_\eta=\frac{g_\eta}{C\,D_{\mathrm{pl}}^2\,P\sigma_\eta\sqrt\pi}.
\end{equation}
By quadrature of the Gaussian integral, $\sum_p\phi_p(a)\phi_p(b)\approx P\sigma_\eta\sqrt\pi\,\exp\big(-(a-b)^2/4\sigma_\eta^2\big)$, so
\begin{equation}\label{eq:kernel}
w_\eta\sum_m n^{\mathrm{pl}}(\kappa_{i,m}-s_{\eta,m})^\top n^{\mathrm{pl}}(\kappa_{j,m})\approx \frac{g_\eta}{C}\sum_m\exp\!\Big(-\frac{(\kappa_{i,m}-s_{\eta,m}-\kappa_{j,m})^2}{4\sigma_\eta^2}\Big),
\end{equation}
a positive, learnable, shifted local kernel. Per head the place cells have four learned parameters: the width $\sigma_\eta$ (initialised log-spaced in
$[\frac1{64},\frac14]$), the gain $g_\eta$ (initially 32, a value not varied in our runs) and the shifts $s_{\eta,t}$,
$s_{\eta,x}$. Because training uses the count kernel itself, not the Gaussian on the right, the learned gain and width are fitted to the kernel the network actually computes, including its quadrature and rounding errors
(\cref{app:training}).
The features entering attention are $\hat q_i=\big[q_i,\,n^{\mathrm{pl}}(\kappa_i-s_\eta)\big]$ and
$\hat k_j=\big[k_j,\,w_\eta n^{\mathrm{pl}}(\kappa_j)\big]$, the place parts concatenated over the coordinates.

\paragraph{Exact division-free masked linear attention.} The attention output is
\begin{equation}\label{eq:attn}
o_i=\frac{1}{N_{\mathrm{vis}}(\varrho(i))}\sum_{j\in\Mset(i)}\big(\hat q_i^\top\hat k_j\big)\,v_j ,
\end{equation}
where $\varrho(i)$ is the run (contiguous block of equal $\pi$) of token $i$ and $N_{\mathrm{vis}}(\varrho)$ the number
of keys the mask \eqref{eq:mask} shows to that run. Every run is counted at its full length of 50 tokens (padded keys
are zero). Like the Galerkin Transformer's attention \citep{cao2021galerkin}, \eqref{eq:attn} has no softmax, and
$N_{\mathrm{vis}}$ is a constant of the prompt layout, not of the data, so there is no data-dependent division; the constant
folds into the next neuron's threshold, as the second version of SDT (SDT-V2) folds its attention scale \citep{yao2024sdtv2}. Because the mask is constant on runs, \eqref{eq:attn} is computed exactly as
\begin{equation}\label{eq:runs}
S_\varrho=\sum_{j\in\varrho}\hat k_jv_j^\top,\qquad \bar S_\varrho=\sum_{\varrho'}\Lambda_{\varrho\varrho'}S_{\varrho'},\qquad
o_i=\frac{\hat q_i^\top\bar S_{\varrho(i)}+[r_i{=}2]\,(\hat q_i^\top\hat k_i)\,v_i}{N_{\mathrm{vis}}(\varrho(i))},
\end{equation}
with the static 0/1 run-visibility matrix $\Lambda$ and query runs excluded from $S$. With $2d_h$ spike features and
$CP$ place features per head, the cost is $O(NH(2d_h+CP)d_h)$, linear in $N$, instead of
$O(N^2H(2d_h+CP))$. The output passes an ON/OFF population with $D_o=8$ before $W_O$.

\paragraph{Mask-block gains and own-pair heads.} With a uniform scale, \eqref{eq:attn} weights every visible key the
same way, and the place kernel matches a query to keys at the same position in \emph{any} pair. When a question's input
and output are sampled at different coordinates (e.g.\ input at $t=0$, output at $t\in[\frac12,1]$), the demos' outputs
at the query's position can outweigh the question's own input, whose share of the scale falls as $1/(2J+1)$, from 1/3
with one demo to 1/11 with five. We therefore split the visible keys
of a run $\varrho$ into four mask blocks, $\beta\in\{$own input, own output, earlier inputs, earlier outputs$\}$, where
the own output is visible only to output runs. Each head gets a learned positive gain per block, separately for the
spike kernel and for each coordinate's place kernel:
\begin{equation}\label{eq:attn-blocks}
o_i=\frac{1}{N^{\eta}_{\mathrm{vis}}(\varrho)}\Big(\sum_{\beta}g^{\mathrm s}_{\eta\beta}\,q_i^\top\bar S^{\mathrm s}_{\varrho\beta}
+\sum_{\beta,m}g^{\mathrm{pl}}_{\eta\beta m}\,n^{\mathrm{pl}}(\kappa_{i,m}-s_{\eta,m})^\top\bar S^{\mathrm{pl}}_{\varrho\beta m}
+[r_i{=}2]\,g^{\circ}_\eta(\hat q_i^\top\hat k_i)\,v_i\Big).
\end{equation}
Here $\bar S_{\varrho\beta}$ is the sum of the run states of block $\beta$, split into the spike part
$\sum_jk_jv_j^\top$ and the place part per coordinate, $\sum_jw_\eta n^{\mathrm{pl}}(\kappa_{j,m})v_j^\top$. All gains
start at 1, where \eqref{eq:attn-blocks} equals \eqref{eq:attn} for every head except the four own-pair heads, which use their own static mask. The gain $g_\eta$ inside $w_\eta$ sets the overall
strength of a head's place kernel; the block gains only redistribute it across blocks and coordinates. In addition, four
of the eight heads (\emph{own-pair heads}) see only their own pair: the own input, the own output for output runs, and
the query itself, with $N^{\eta}_{\mathrm{vis}}$ the number of keys they see. Both changes are static: the gains
are constants applied once per run to an accumulated state, and the own-pair heads use a different static mask. They add
624 parameters, of which the 144 gains of the masked blocks of the own-pair heads are never used.
\Cref{sec:components} measures what each contributes.

\subsection{The layer: synapses, MLP, embedding and output}\label{sec:layer}
A synapse maps signed counts to currents, $\mathrm{SD}(\s)=\s W+b_{\mathrm{s}}$. Spikes are never added to spikes: the
residual update $\h\leftarrow\h+\mathrm{SD}(\cdot)$ acts on the membrane. The MLP reads $\h$ through an ON/OFF
population ($D_{\mathrm{in}}=8$), applies $W_{\mathrm{up}}\in\R^{256\times1024}$, a one-sided count population
($D_{\mathrm{hid}}=4$, initial rheobase 0.1), and $W_{\mathrm{down}}$. The input embedding
$\h^{(0)}_i=W_{\mathrm{in}}z_i+b_{\mathrm{in}}+E[\pi_i]$ and the output projection
$\hat u_i=W_{\mathrm{out}}\LN(\h^{(L)}_i)+b_{\mathrm{out}}$ are the only analog layers, as the first layer and the classification head are in SDT \citep{yao2023sdt}. As in
ICON-LM, a query token enters as $z_i=(\kappa_i,0)$ with its value set to zero; its role is known from $E[\pi_i]$.

\subsection{Training}\label{sec:training}
The forward pass always uses the integer count; gradients flow through the neuron's unrounded rate with the
straight-through estimator \citep{bengio2013ste} and a surrogate gradient \citep{neftci2019surrogate}, and the LIF count is
unrolled over its $D$ steps with SpikingJelly's ATan surrogate \citep{fang2023spikingjelly}. During the first 80\% of
training each IF and QIF neuron starts at a random phase $\vartheta\sim\mathcal U(0,1)$, which makes the forward count an
unbiased estimate of the rate; afterwards $\vartheta=\frac12$. Square roots, exponentials, normalisation statistics, random phases and all derivatives
exist only in training, which runs on a GPU with ordinary backpropagation (surrogates, phase sequence and
hyperparameters: \cref{app:training}).

\subsection{Inference on event-driven hardware}\label{sec:ops}
In our GPU implementation spikes are dense floating-point tensors, so GPU speed says nothing about spiking hardware.
Three identities show what a trained network needs instead.

\emph{(1) The neuron is a set of comparators.} With the normalisation folded in, channel $j$ emits
\begin{equation}\label{eq:ops-neuron}
n_j=\sum_{k=1}^{D}\mathbf 1\big[h_j\ge\Theta_{j,k}\big],\qquad \Theta_{j,k}=\theta'_j+\frac{\theta_k}{\alpha_j},
\end{equation}
with the thresholds $\theta_k$ of its type \eqref{eq:ladder}, computed once after training (for a negative gain
$\alpha_j$ the comparison is reversed). A neuron thus needs at most $D$
comparisons ($\lceil\log_2(D{+}1)\rceil$ with a binary search) and no square root, logarithm, statistics or division.

\emph{(2) A matrix product with counts is an accumulation.} Writing a signed count in unary form,
$s=\sum_{\ell=1}^{D}e_\ell$ with $e_\ell=\mathbf 1[s\ge \ell]-\mathbf 1[s\le-\ell]\in\{-1,0,1\}$,
\begin{equation}\label{eq:ops-syn}
\s W=\sum_{\ell=1}^{D}\mathbf e_\ell W,
\end{equation}
so each spike adds or subtracts one row of $W$ \citep{yao2023sdt,guo2024ternary}; the number of synaptic
operations \citep{zhou2023spikformer,yik2025neurobench} is $\mathrm{SOP}=\big(\sum_k|s_k|\big)d_{\mathrm{out}}$.

\emph{(3) Attention needs coincidence counts and accumulations.} Two spike signals meet only in the attention state
$S_\varrho=\sum_j\hat k_jv_j^\top$, whose entries are products of two small integers, $k_a\in\{0,\dots,D\}$ and
$v_b\in\{-D,\dots,D\}$. In unary form
\begin{equation}\label{eq:ops-and}
k_a\,v_b=\sum_{\ell=1}^{D}\sum_{\ell'=1}^{D}\chi_\ell\,e_{\ell'},\qquad \chi_\ell=\mathbf 1[k_a\ge \ell],
\end{equation}
with $e_{\ell'}$ the unary digits of $v_b$ as in \eqref{eq:ops-syn}: a count of coincidences of two spike trains, one
signed AND per pair of spikes, as spiking transformers use for binary $Q$, $K$ \citep{yao2023sdt}, here on multi-spike
counts. The read-out $\hat q_i^\top\bar S_\varrho$ has a count on one side and is again an accumulation \eqref{eq:ops-syn}.

Inside attention there is thus no product of two data-dependent real numbers and no data-dependent division. The
remaining multiplications are static: the key weight $w_\eta$, the mask-block gains and $1/N_{\mathrm{vis}}$ scale an
accumulated state once per run, block and head (an integer multiply followed by a shift in the integer version); they number about $8\times10^6$ per prompt, about 0.1\% of the accumulates (ACs) with unary counts and 0.3\% with the binary clock, and are charged as MACs in our energy estimate (\cref{sec:measures}). The real-valued multiply--accumulates (MACs) of the input embedding and the
output projection are the analog boundary.

\paragraph{Binary clock coding.} Every synapse computes $y=\sum_jW_jn_j+b$ from integer counts, so only the value $n_j$
matters downstream, not how its spikes are spread over the window. We therefore re-code each count with a clock. A
population with window $D$ uses $K=\lceil\log_2(D+1)\rceil$ slots: 3 for $D=4$ and 4 for $D=8$. A spike in slot $k$ is
worth $2^k$, and a neuron sends the binary digits $b_k$ of its count, $n=\sum_k2^kb_k$, i.e.\ $\mathrm{popcount}(n)$
spikes instead of $n$. The receiving neuron weights each slot,
\begin{equation}\label{eq:clock}
y=b+\sum_{k=0}^{K-1}2^k\sum_j W_j\,b_{jk}=b+\sum_j W_j n_j ,
\end{equation}
which is exactly the original synapse, so nothing is retrained; the scaling by $2^k$ is a shift once per neuron and
slot. The sender fires in slot $k$ when its remaining count is at least $2^k$, most significant slot first, so its
threshold halves from slot to slot. In attention, a product of two clock-coded counts
becomes a sum over their pairs of set bits, each a shifted accumulate, so its cost can only fall.

\paragraph{Integer arithmetic and latency.} Every spike-path quantity can be an integer: 8-bit weights with a per-matrix
power-of-two scale and Q12 states (24-bit fixed point with 12 fractional bits). On hardware the populations of a layer fire in sequence, so the six layers span 216
time steps with unary counts and 114 slots with the clock (\cref{sec:hw-fpga}).

\begin{table}[pos=!tbp]
\centering\small\renewcommand{\arraystretch}{1.25}
\caption{Components of IFICON: purpose, operations at inference (\cref{sec:ops}) and the experiments that evaluate them.}
\label{tab:components}
\begin{adjustbox}{max width=\textwidth}
\begin{tabular}{>{\raggedright\arraybackslash}p{3.3cm}>{\raggedright\arraybackslash}p{4.4cm}>{\raggedright\arraybackslash}p{4.6cm}>{\raggedright\arraybackslash}p{3.0cm}}
\toprule
Component & Purpose & Operations at inference & Evaluated in\\
\midrule
Count neurons (IF, QIF, LIF), \eqref{eq:counts} & integer activations transmitted as spikes & at most $D$ comparisons with fixed thresholds \eqref{eq:ops-neuron} & \cref{tab:dsweep}\\
ON/OFF populations, \eqref{eq:signed} & signed activations from neurons that fire only for positive drive & two count neurons per channel & \cref{sec:components}, \cref{tab:ablation}\\
Half-phase start ($\vartheta=\frac12$) & round-to-nearest counts with zero-mean error & none & \cref{tab:ablation}\\
PTBN, \eqref{eq:ptbn} & normalisation without per-token statistics at inference & none (folded into gain and rheobase) & \cref{tab:ablation}\\
Linear attention on counts, \eqref{eq:attn} & attention without exponentials or data-dependent division & coincidence counts \eqref{eq:ops-and} and accumulations \eqref{eq:ops-syn} & \cref{sec:gap}\\
Constant scale $1/N_{\mathrm{vis}}$ & attention normalisation without division & none (folded into the next threshold) & --\\
Place-cell kernel, \eqref{eq:place} & shifted local stencils & table lookup; one scalar multiply per run & \cref{tab:ablation}\\
Mask-block gains and own-pair heads, \eqref{eq:attn-blocks} & weighting of the question's own pair against the demos & one multiply and shift per run and block; static mask & \cref{sec:components}, \cref{tab:controls,tab:ablation}\\
Membrane shortcut & residual update without adding spikes to spikes & one addition per channel & --\\
Input embedding, output projection & analog interface to the data & real multiply--accumulates; one LayerNorm per token & --\\
\bottomrule
\end{tabular}
\end{adjustbox}
\end{table}

% ==================================================================
\section{Experimental setup}\label{sec:experiments}
% ==================================================================
All data, prompts and the evaluation are those of the original ICON code \citep{yang2023icon,yang2023finetune},
run unmodified, and so is the loss apart from a negligible firing-rate penalty for the spiking models (\cref{app:training}); only the model differs.

\paragraph{Problems and data.}\label{sec:data} ICON's benchmark has nine equation families (\cref{tab:types} in
\cref{app:pertype}): the damped oscillator, three ODEs, the Poisson equation, linear and nonlinear reaction--diffusion and
two mean-field-control (MFC) families, each in forward and inverse form (the MFC families in three and two forms), 19
problem types in total. An \emph{operator} is one setting of the hidden parameters $\omega$, with 100 input--output
function pairs each. Training uses 1{,}000 operators per family; testing uses 100 held-out operators per family, each posed in every form of its family, with five
questions each, i.e.\ 500 test prompts per type and 9{,}500 in total. Each function is given at 41--50 points of a grid
of 50--100 (shorter ones padded and masked). A token is $z=(\iota,t,x,u)$: an index $\iota$ (which of several input
functions), time $t$, space $x$ and the value $u$, unused coordinates 0, all in $[0,1]$.

\paragraph{Models compared.}\label{sec:models} ICON \citep{yang2023icon} is the encoder--decoder and ICON-LM
\citep{yang2023finetune} the decoder-only transformer, both with softmax attention; we report their published accuracy
and our own run of ICON-LM with its released code (sizes in \cref{tab:main}). IFICON keeps the head dimension 32: at
ICON-LM's head dimension of 256 the linear-attention states, one accumulated $(2d_h+CP)\times d_h$ state per querying
run and head, would together exceed the softmax score matrix of a 600-token prompt. IFICON is therefore the smaller model (4.8M instead of 15.8M parameters), and the
following controls separate head dimension from spikes. \emph{ICON-LM with head dimension 32} (4.74M parameters) separates attention type from model
size and is trained with ICON-LM's published recipe (peak learning rate $10^{-4}$), as is our run of ICON-LM.
\emph{ICON-linear} is ICON's post-LayerNorm transformer with GELU MLP and IFICON's sizes, with softmax attention replaced
by the row-normalised linear attention \eqref{eq:linattn} (feature map $\mathrm{elu}+1$) plus real-valued place-cell features under the same mask, without mask-block gains or own-pair heads, trained with IFICON's recipe. Its \emph{8-bit version} is post-training quantised with
SmoothQuant scaling \citep{xiao2023smoothquant}, with the activation scales either computed for each prompt
(\emph{per-prompt scales}) or fixed after calibration on training prompts (\emph{fixed scales}; \cref{app:blocks}). The
\emph{twin} of a count neuron is the same network with each count replaced by its unrounded rate: $D\min(\xi^+,1)$ for
IF, $D\min(\sqrt{\xi^+},1)$ for QIF and $\min(D/\log_2(1+1/\xi^+),D)$ for LIF, with $\xi^+=\relu(\xi)$; it is a clean control for IF only
(\cref{app:blocks}). We also place four spiking attention designs with released code in the same network and data, trained with IFICON's recipe except for the peak learning rate of STAtten-ICON, QKFormer-ICON and SpikingBrain-ICON ($10^{-4}$, as for ICON-LM, instead of $2\times10^{-4}$): SDT-ICON \citep{yao2023sdt}, STAtten-ICON \citep{lee2025statten} and QKFormer-ICON \citep{zhou2024qkformer},
which use one-sided LIF neurons over four time steps (STAtten-ICON and QKFormer-ICON compute attention on
their binary spikes, within blocks of two steps or step by step, SDT-ICON on their four-step counts), and SpikingBrain-ICON, the spike coding of
\citet{pan2025spikingbrain} applied to ICON-linear. We convert the IF and QIF twins without retraining
\citep{rueckauer2017conversion}: every rate $r$ becomes a spike count over a window $R$ times longer,
$\lfloor Rr+\delta\rfloor$, and the receiving synapse divides by $R$ ($\delta=\frac12$, the calibrated shift of
\citealp{bu2022qcfs}). Finally, against per-operator training, we train spiking DeepONets \citep{lu2021deeponet}
(56{,}321 parameters, IF counts with $D=8$), each for a single operator of ODE~1 forward (\cref{app:blocks}).

\paragraph{Training and validation.}\label{sec:protocol} Every model is trained like ICON-LM \citep{yang2023finetune}:
prompts of five demos and a question (800 tokens: the outputs of the last four demos and of the question are predicted, so 250 query tokens are added to the 550 tokens of conditions and outputs; a test prompt predicts only the question and has 600 tokens), every pair's output after the first demo predicted from the preceding
pairs with the mean squared error, and ICON-LM's optimiser, schedule, batch (24 prompts) and number of steps ($10^6$).
IFICON differs in the peak learning rate ($2\times10^{-4}$ instead of $10^{-4}$, also used for ICON-linear, SDT-ICON and every other IFICON variant except IFICON without OFF neurons, which keeps $10^{-4}$ like ICON-LM at head dimension 32, STAtten-ICON, QKFormer-ICON and SpikingBrain-ICON) and in what a spiking network needs: the
LN$\to$BN blend and random spike phases over the first 80\% of training, and a precise-BN recalibration at the end
(\cref{app:training}). Every model is trained on one NVIDIA L40S and scored with its final weights; IFICON and IFICON-QIF are trained with three
seeds (the seed sets the initial weights, the spike phases and the batch stream; the data are fixed), every other model
once, and all results except the three-seed rows of \cref{tab:main} are from the first seed;
IFICON trains in 21.5\,h against 43.7\,h for ICON-LM. The attention components and the learning rate were chosen in
\emph{short-schedule runs} ($10^5$ steps, otherwise unchanged) and re-scored on a validation set drawn from the training
distribution with ICON's generator and new seeds (50 operators per family with five questions each), so that the
selection does not depend on the test set (\cref{app:validation}). Our run of ICON-LM comes within 7\% of the published error
at every number of demos (\cref{tab:main}; 5.2--6.7\% from unrounded errors, with the published values read off their figure to about $\pm0.0005$).

\paragraph{Measures.}\label{sec:measures} We use the analysis protocol of ICON's released code
\citep{yang2023icon,yang2023finetune} (every test prompt once, in file order, 1--5 demos, no captions) and its relative
error for each problem type,
\begin{equation}\label{eq:relerr}
\varepsilon_{\text{type}}=\frac{\sum_{n,i}\mathbf 1_{ni}\,|\hat u_{ni}-u_{ni}|}{\sum_{n,i}\mathbf 1_{ni}\,|u_{ni}|},
\end{equation}
over the test prompts $n$ of the type and their valid question points $i$ (indicator $\mathbf 1_{ni}$); lower is better.
We report its mean and median over the 19 types. Published ICON and ICON-LM give the 19-type mean only in a figure
(Fig.~4 of \citealp{yang2023finetune}, mean of three runs), which we read off (about $\pm0.0005$) and mark; per-type
comparisons use our run of ICON-LM. Intervals are 95\% bootstrap intervals over the test prompts, resampled within each
type (2{,}000 resamples); they cover the sampling of the test set, not the variation between training runs, which the three-seed rows of \cref{tab:main} give as mean $\pm$ standard deviation. Firing is a
share of \emph{spike capacity}: all spikes of the count neurons divided by $\sum D$ over them (the place-cell counts, which depend only on token positions, are not included), an ON/OFF
pair counting as two neurons of window $D$. For \emph{compute energy} we count the operations of one test prompt (five
demos, 600 tokens) and price them at 45\,nm \citep{horowitz2014energy}, in the compute-only convention of spike-driven
transformers \citep{yao2023sdt,yao2024sdtv2}. With \emph{float32 prices} an AC costs 0.9\,pJ and a MAC 4.6\,pJ. With
\emph{integer prices} an 8-bit MAC costs 0.23\,pJ (multiply 0.2, add 0.03) and a 32-bit addition 0.1\,pJ. The dense
models are charged their dense MACs (for ICON-linear without the products of its place features, which would add about 8\%; for ICON-LM including the masked entries of its $600\times600$ attention, as a dense implementation computes them). IFICON is charged one AC per synaptic operation, attention coincidence and read-out (including the place-cell
features) and residual addition, and four operations per membrane update, charged as MACs ($0.059\times10^9$ per prompt), per static scaling of
the attention states ($8\times10^6$) and per operation of the analog input and output layers ($0.8\times10^6$); only the
place-cell lookup, the final LayerNorm and the lookup $E[\pi]$, which depend on positions or act once per token, are
not charged. These figures exclude memory traffic and are not a
hardware measurement \citep{yan2024reconsidering,step2025}; \cref{sec:hardware} gives measured GPU energy.

% ==================================================================
\section{Results}\label{sec:results}
% ==================================================================
\subsection{Accuracy}\label{sec:main}
IFICON reaches a mean relative error of 0.065 with five demos and 0.127 with one (\cref{tab:main}), 4.3 times ICON-LM's
published error with 3.3 times fewer parameters. Over three training seeds it reaches $0.068\pm0.002$ with five demos and
$0.127\pm0.0005$ with one (mean $\pm$ sample standard deviation), and IFICON-QIF $0.078\pm0.004$ and $0.148\pm0.003$; the first
seed, reported throughout, is the best of the three for both neurons with five demos. With five demos IFICON's error is 11\% lower than
IFICON-QIF's (13\% over three seeds) and 27\% lower than IFICON-LIF's; the 95\% intervals over test prompts are about
$\pm0.001$, far smaller than these differences. The IF count beats the QIF count on every seed, by 0.008--0.011 with five
demos and 0.019--0.025 with one (differences of the unrounded errors), and the worst IF seed (0.069) is more accurate than the best QIF seed (0.073). The mean error ranks the three neurons IF before QIF before LIF with every number of demos and at both widths, and per type on all 19 types with five demos (\cref{tab:pertype}); outside the training ranges IF is the most accurate on every set (\cref{sec:ood}); for LIF and the wide networks, trained once, it is this consistency that supports the ranking. Widening the network to $d=384$ and 12 heads lowers the five-demo error of every neuron by
11--12\% (from unrounded errors); IFICON-wide reaches 0.058.

\begin{table}[pos=!tbp]
\centering\small
\caption{Relative error \eqref{eq:relerr}, mean over the 19 problem types (9{,}500 test prompts), final weights, one training run (first seed) except the three-seed rows;
95\% bootstrap interval over test prompts at five demos; median over types at five demos.}
\label{tab:main}
\begin{adjustbox}{max width=\textwidth}
\begin{tabular}{lrrrrrrcr}
\toprule
Model & Parameters & 1 demo & 2 & 3 & 4 & 5 demos & 95\% interval & Median \\
\midrule
ICON (encoder--decoder)$^*$ & 31.6M & 0.033 & 0.022 & 0.019 & 0.017 & 0.017 & -- & -- \\
ICON-LM$^*$ & 15.79M & 0.026 & 0.019 & 0.016 & 0.015 & 0.015 & -- & -- \\
ICON-LM, our run & 15.79M & 0.028 & 0.019 & 0.017 & 0.016 & 0.016 & 0.0156--0.0162 & 0.013 \\
ICON-linear & 4.74M & 0.040 & 0.032 & 0.030 & 0.029 & 0.031 & 0.0305--0.0315 & 0.024 \\
\midrule
\textbf{IFICON} & 4.80M & 0.127 & 0.084 & 0.071 & 0.066 & \textbf{0.065} & 0.0643--0.0664 & 0.053 \\
IFICON-QIF & 4.80M & 0.146 & 0.096 & 0.082 & 0.076 & 0.073 & 0.0723--0.0747 & 0.057 \\
IFICON-LIF & 4.80M & 0.159 & 0.113 & 0.096 & 0.091 & 0.089 & 0.0876--0.0903 & 0.078 \\
\midrule
IFICON, 3 seeds$^\dagger$ & 4.80M & 0.127\,\textpm\,0.0005 & 0.086\,\textpm\,0.002 & 0.074\,\textpm\,0.002 & 0.070\,\textpm\,0.003 & \textbf{0.068\,\textpm\,0.002} & -- & 0.058\,\textpm\,0.004 \\
IFICON-QIF, 3 seeds$^\dagger$ & 4.80M & 0.148\,\textpm\,0.003 & 0.100\,\textpm\,0.003 & 0.085\,\textpm\,0.003 & 0.080\,\textpm\,0.004 & 0.078\,\textpm\,0.004 & -- & 0.064\,\textpm\,0.007 \\
\midrule
IFICON-wide & 10.73M & 0.114 & 0.075 & 0.063 & 0.059 & 0.058 & 0.0566--0.0586 & 0.046 \\
IFICON-QIF-wide & 10.73M & 0.129 & 0.083 & 0.070 & 0.066 & 0.065 & 0.0640--0.0662 & 0.052 \\
IFICON-LIF-wide & 10.73M & 0.146 & 0.100 & 0.086 & 0.081 & 0.079 & 0.0777--0.0802 & 0.067 \\
\bottomrule
\end{tabular}
\end{adjustbox}
\par\smallskip{\footnotesize\raggedright $^*$Read off Fig.~4 of \citet{yang2023finetune} (mean of three runs); parameter counts from the released configurations. --: not available (the published values are the mean over types only). $^\dagger$Mean $\pm$ standard deviation over three
training seeds (seed 1 is the IFICON and IFICON-QIF row above); five-demo errors per seed 0.0653, 0.0692, 0.0694 (IFICON) and
0.0734, 0.0800, 0.0806 (IFICON-QIF).\par}
\end{table}

\begin{table}[pos=!tbp]
\centering\small
\caption{Relative error per problem type, 500 test prompts per type: ICON-LM (our run, 15.8M parameters) and ICON-linear
(4.7M) with five demos, the three count neurons (4.8M each) with 1 and 5 demos. Last column: how much lower IFICON's five-demo error is than IFICON-QIF's (\%, from unrounded errors). Equal printed values are ordered by the unrounded errors (nonlinear reaction--diffusion, forward: IFICON 0.0599, IFICON-QIF 0.0603).}
\label{tab:pertype}
\begin{adjustbox}{max width=\textwidth}\begin{tabular}{lrrrrrrrrr}
\toprule
 & ICON-LM & ICON-linear & \multicolumn{2}{c}{IFICON} & \multicolumn{2}{c}{IFICON-QIF} & \multicolumn{2}{c}{IFICON-LIF} & IF vs QIF \\
\cmidrule(lr){4-5} \cmidrule(lr){6-7} \cmidrule(lr){8-9}
Problem type & 5 demos & 5 demos & 1 demo & 5 demos & 1 demo & 5 demos & 1 demo & 5 demos & 5 demos (\%) \\
\midrule
Damped oscillator, fwd & 0.044 & 0.102 & 0.129 & 0.128 & 0.163 & 0.153 & 0.182 & 0.173 & 16 \\
Damped oscillator, inv & 0.033 & 0.060 & 0.154 & 0.136 & 0.177 & 0.160 & 0.208 & 0.183 & 15 \\
ODE 1, fwd & 0.011 & 0.020 & 0.154 & 0.042 & 0.191 & 0.053 & 0.234 & 0.071 & 20 \\
ODE 1, inv & 0.011 & 0.028 & 0.178 & 0.065 & 0.187 & 0.070 & 0.215 & 0.092 & 8 \\
ODE 2, fwd & 0.015 & 0.024 & 0.113 & 0.049 & 0.113 & 0.057 & 0.119 & 0.068 & 15 \\
ODE 2, inv & 0.020 & 0.045 & 0.336 & 0.142 & 0.417 & 0.159 & 0.422 & 0.180 & 11 \\
ODE 3, fwd & 0.013 & 0.024 & 0.224 & 0.045 & 0.256 & 0.057 & 0.289 & 0.078 & 21 \\
ODE 3, inv & 0.013 & 0.033 & 0.323 & 0.074 & 0.341 & 0.079 & 0.317 & 0.101 & 6 \\
Poisson, fwd & 0.015 & 0.023 & 0.092 & 0.053 & 0.099 & 0.056 & 0.122 & 0.073 & 4 \\
Poisson, inv & 0.012 & 0.019 & 0.112 & 0.096 & 0.118 & 0.097 & 0.138 & 0.122 & 1 \\
Linear reaction--diffusion, fwd & 0.010 & 0.017 & 0.061 & 0.035 & 0.078 & 0.038 & 0.079 & 0.048 & 9 \\
Linear reaction--diffusion, inv & 0.019 & 0.031 & 0.102 & 0.071 & 0.126 & 0.076 & 0.126 & 0.093 & 7 \\
Nonlinear reaction--diffusion, fwd & 0.026 & 0.038 & 0.087 & 0.060 & 0.097 & 0.060 & 0.118 & 0.079 & 1 \\
Nonlinear reaction--diffusion, inv & 0.020 & 0.040 & 0.129 & 0.080 & 0.146 & 0.089 & 0.155 & 0.109 & 10 \\
MFC $g$, 1D$\to$1D & 0.006 & 0.011 & 0.039 & 0.028 & 0.046 & 0.032 & 0.059 & 0.042 & 13 \\
MFC $g$, 1D$\to$2D & 0.007 & 0.014 & 0.042 & 0.030 & 0.050 & 0.034 & 0.058 & 0.041 & 12 \\
MFC $g$, 2D$\to$2D & 0.008 & 0.014 & 0.044 & 0.031 & 0.051 & 0.036 & 0.058 & 0.042 & 14 \\
MFC $\rho_0$, 1D$\to$1D & 0.010 & 0.023 & 0.048 & 0.040 & 0.058 & 0.048 & 0.063 & 0.051 & 16 \\
MFC $\rho_0$, 1D$\to$2D & 0.009 & 0.022 & 0.044 & 0.035 & 0.052 & 0.041 & 0.057 & 0.044 & 15 \\
\midrule
Mean over 19 types & 0.016 & 0.031 & 0.127 & 0.065 & 0.146 & 0.073 & 0.159 & 0.089 & 11 \\
\bottomrule
\end{tabular}
\end{adjustbox}
\end{table}

\begin{figure}[pos=!tbp]
\centering
\includegraphics[width=0.93\textwidth]{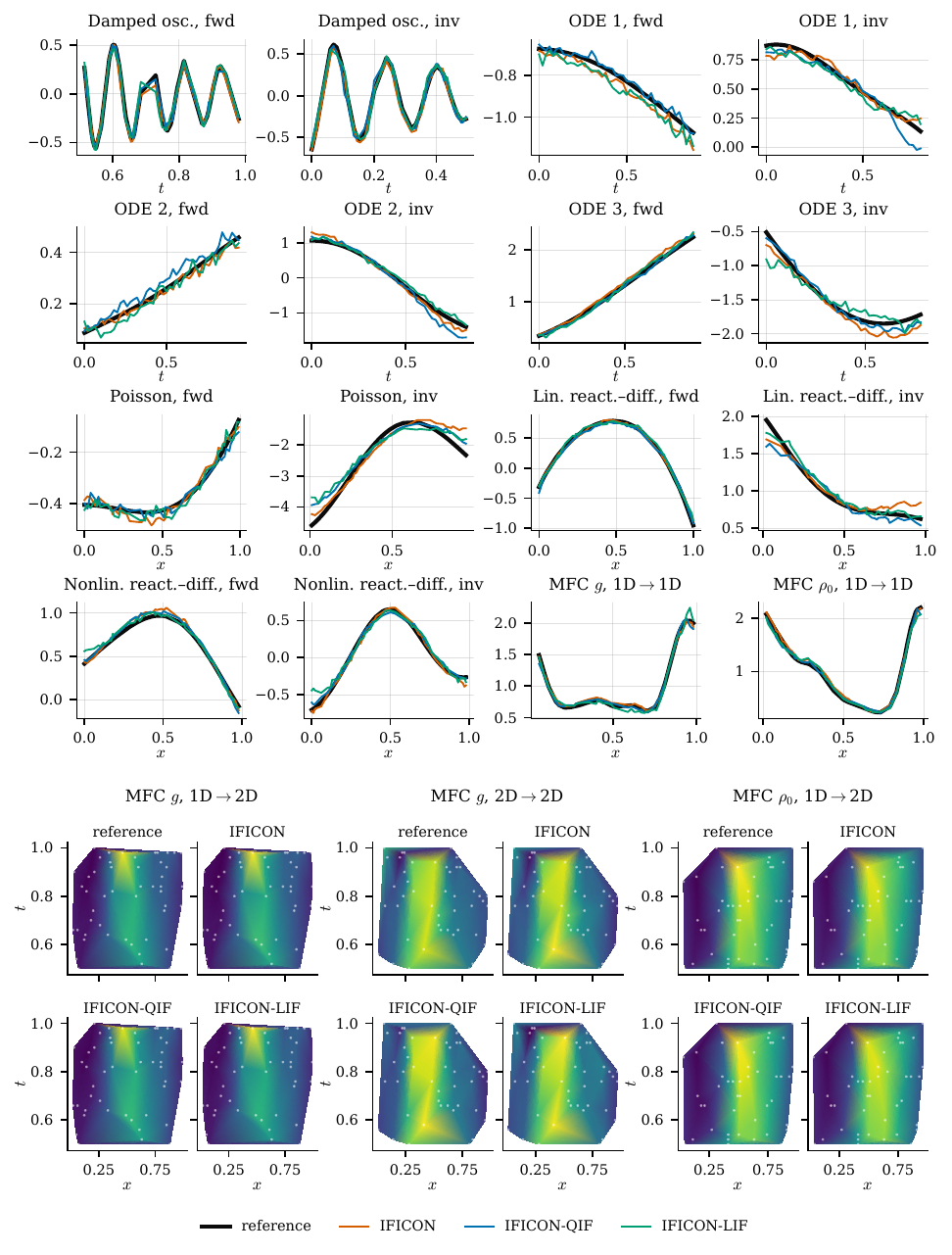}
\caption{Predictions of IFICON (vermilion), IFICON-QIF (blue) and IFICON-LIF (green) and the reference (black) on
IFICON's median test prompt of each of the 19 problem types (five demos). Bottom two rows: the three mean-field-control
types with an output over $(t,x)$, reference and the three predictions on one colour scale per type, each marker a
query point.}
\label{fig:examples}
\end{figure}

The errors are uneven across types (\cref{tab:pertype}), so the median over types (0.053) is lower than the mean. The
easiest types for IFICON are the MFC $g$-parameter maps (0.028--0.031). The hardest are the inverse ODE~2 (0.142) and the
damped oscillator (0.128 forward, 0.136 inverse), whose predictions still follow the true amplitude and phase
(\cref{fig:osc}). Five demos lower the error against one demo by up to five times, most on the ODEs, where the hidden
coefficients must be inferred from the demos. Given the demos of another operator of the same type, IFICON's error rises
to 0.74 over all types and ICON-LM's to 0.72, so both models infer the operator from the demos (\cref{app:pertype}).
ICON-LM and ICON-linear find the same types hard (rank correlation with IFICON over the 19 types, from unrounded errors, 0.87 and 0.85). The gap
to ICON-LM is present on every type, 2.3 to 7.7 times, and is largest on four inverse problems (Poisson 7.7, ODE~2 7.0,
ODE~1 5.9, ODE~3 5.5 times; from unrounded errors). In \cref{fig:examples}, for most types, the shape and amplitude are right and the
error is mostly a small ripple and a slight offset: enough for a surrogate that is refined or checked, not for one that
replaces a solver.

\subsection{Decomposition of the gap to ICON-LM}\label{sec:gap}
\begin{figure}[pos=!htbp]
\centering
\includegraphics[width=0.42\textwidth]{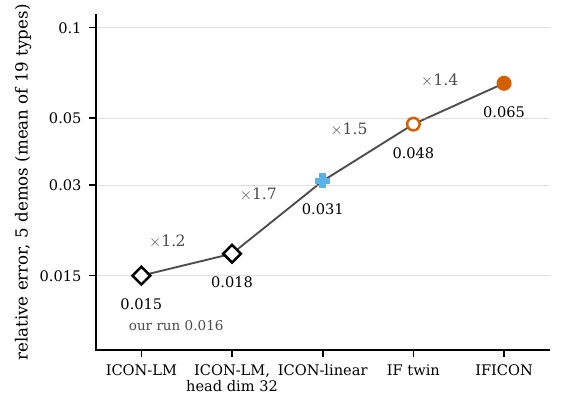}
\caption{The gap to ICON-LM in four steps (five demos, log scale): head dimension 256$\to$32 (softmax ICON-LM at head
dimension 32), linear attention (ICON-linear), the spike-driven
block on real-valued rates (IF twin) and integer spike counts (IFICON), with the factor of each step. The twin step is
shown for the IF count only.}
\label{fig:gap}
\end{figure}
The controls split the gap between ICON-LM and IFICON into four steps, whose product is the whole gap of 4.3
(\cref{fig:gap}); we measure from the published ICON-LM (against our own run, 0.016, the first factor is 1.1 instead of
1.2). First, softmax ICON-LM at IFICON's size (head dimension 32) reaches 0.018 (95\% interval 0.017--0.018): reducing the head dimension from 256 to 32
costs a factor 1.2. Second, ICON-linear, the dense network of the same size with linear attention and the same
place kernel, costs a factor 1.7 (0.031; this step also raises the peak learning rate from $10^{-4}$ to $2\times10^{-4}$); at one demo these two factors are 1.2 and 1.3 (0.026, 0.031, 0.040). Third,
the spike-driven block evaluated on real-valued rates (the IF twin) costs a factor 1.5 (0.048); it differs from ICON-linear in the static scale $1/N_{\mathrm{vis}}$ instead of row normalisation, PTBN instead of
LayerNorm, ON/OFF IF rates instead of GELU, count-style $q$, $k$ features, and the mask-block gains and own-pair heads,
which ICON-linear lacks. Fourth, integer spike counts ($D_{QK}=D_{\mathrm{hid}}=4$, the
input, V and output windows 8, the place-cell window 16) cost a factor 1.4 (IFICON, 0.065). On a log scale linear attention is the largest single step (38\% of
the gap), then the spike-driven block (30\%), the integer counts (21\%) and the head dimension (11\%), shares computed from unrounded errors. With one run for most models we read the factors to one decimal and do not distinguish 1.4 from 1.5 (with IFICON's three-seed mean, 0.068, the last factor is still 1.4); the last factor holds for the IF count (for QIF the
twin is less accurate than the spiking network, \cref{tab:controls}).

\subsection{Contribution of each component}\label{sec:components}
Both attention components matter for every neuron at full scale (\cref{tab:controls} in \cref{app:validation}).
Removing the own-pair heads raises the five-demo error by about 20\% (IFICON 0.065 to 0.078), and removing the mask-block
gains by about 6\% (to 0.069), at about the same energy; these differences are 2--13 times the half-width of the
test-sampling interval, which does not include the variation between training runs. The ablations are single runs; across three seeds the full IFICON scores 0.065--0.069, so the 20\% effect of the own-pair heads is clear, while the 6\% effect of the gains lies within the seed range and is not established. The own-pair heads also remove a failure: without them, five demos are worse than one on the forward damped oscillator for all three neurons (IFICON 0.170
to 0.189). Without OFF neurons IFICON (0.073, 3.7\,mJ, one run, trained with peak learning rate $10^{-4}$) is as accurate as the first IFICON-QIF seed (0.073, 8.2\,mJ; $0.078\pm0.004$ over three seeds) at less than half the energy.
The short-schedule runs, which remove one component at a time (\cref{tab:ablation}), point the same way, but two repeats of the reference
configuration differ by up to 0.016, so only some single-component effects are clear; scored on the validation set, they
select the same design and learning rate (\cref{app:validation}). At full scale the spike window matters little beyond
$D_{QK}=4$ (\cref{sec:dsweep}).

\subsection{Out-of-distribution coefficients}\label{sec:ood}
ICON tests generalisation on operators whose coefficients lie outside the training ranges, with the same input functions
and equation forms. We generate its out-of-distribution sets with its own generator for the five types it covers: ODE 1,
2 and 3 and the linear reaction--diffusion problem on a $9\times10$ grid of two coefficients, and the damped oscillator on
a grid of its decay (73{,}800 prompts; \cref{app:ood}). Every model degrades outside the range (\cref{tab:ood}). In
relative terms the spiking networks degrade less, by a factor of 3.2--4.2 on the two-coefficient types against 6.7--17.8
for ICON-LM, partly because their error inside the range is higher; in absolute terms they lose more on every type, and
ICON-LM remains the most accurate everywhere. Among the count neurons the IF count has the lowest error outside the range
on all five types.

\subsection{Spikes, compute energy and measured hardware}\label{sec:energy}
Over the test prompts with one to five demos IFICON fires at 16.0\% of its spike capacity (15.9\% with five demos;
15.2--16.5\% across the 19 types), IFICON-QIF at 20.0\% and IFICON-LIF at 20.8\%, with no dominant layer
(\cref{app:spikes}). With float32 prices IFICON needs $6.9\times10^9$ ACs and 6.5\,mJ per prompt, most of it (5.6\,mJ) in
the synaptic accumulates (\cref{tab:efficiency}). The binary clock keeps the outputs identical (to within float32
summation order when run slot by slot on the full test set) and removes 57\% of IFICON's spikes, 59\% of IFICON-QIF's
and 70\% of IFICON-LIF's, whose counts 0, 1, 2, 4, 8 are all single bits. It divides the synaptic accumulates by 2.5--3.7
and the attention accumulates by 5.6--7.7, while the 0.27\,mJ of membrane updates, charged as MACs, stay. With the clock
the networks fire at 6.3--8.1\% of capacity, and IFICON needs $2.6\times10^9$ accumulates and 2.7\,mJ.

The fair comparison is with the dense network of the same size and attention type, ICON-linear (\cref{tab:precision}):
with float32 prices it needs 13.3\,mJ per prompt and is twice as accurate (0.031), and IFICON with the clock needs 2.7\,mJ, five times less. The two perform about as many operations ($2.62\times10^9$ ACs against $2.89\times10^9$ MACs), so this saving comes from pricing an accumulate (0.9\,pJ) below a multiply--accumulate (4.6\,pJ), not from fewer operations. Most of the 31-fold saving against ICON-LM's 84\,mJ therefore comes from the smaller
linear-attention model (6.3 times), not from the spikes, and most of that from the head dimension alone: softmax attention at
head dimension 32 needs 18.1\,mJ at nearly ICON-LM's accuracy (0.018), 4.6 times less than ICON-LM.

\begin{figure}[pos=!tbp]
\centering
\includegraphics[width=0.495\textwidth]{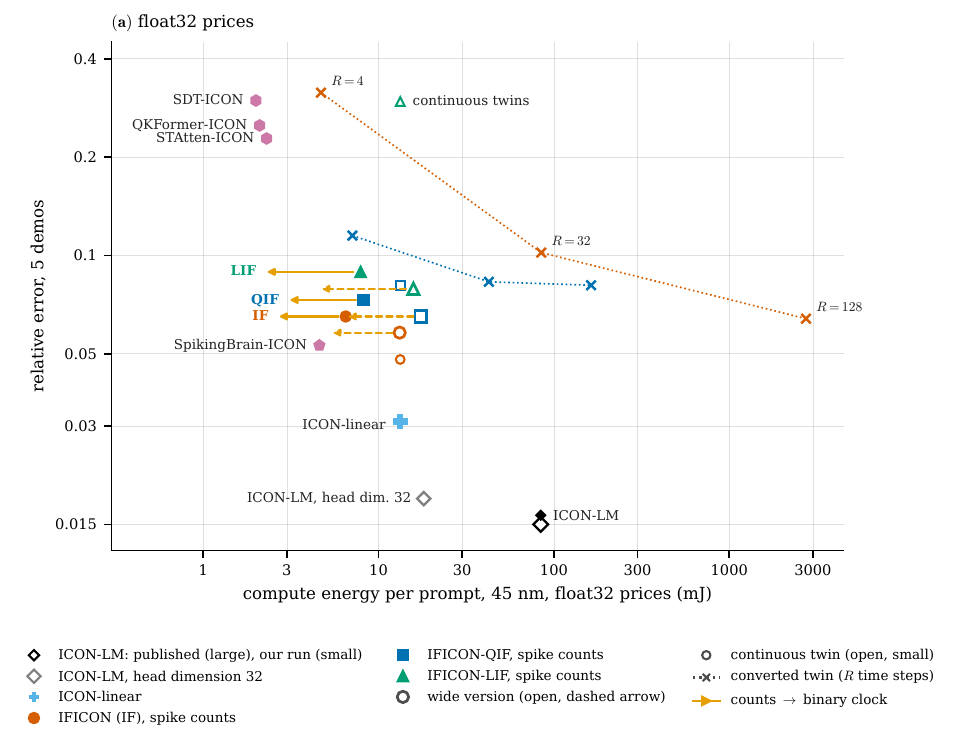}\hfill
\includegraphics[width=0.495\textwidth]{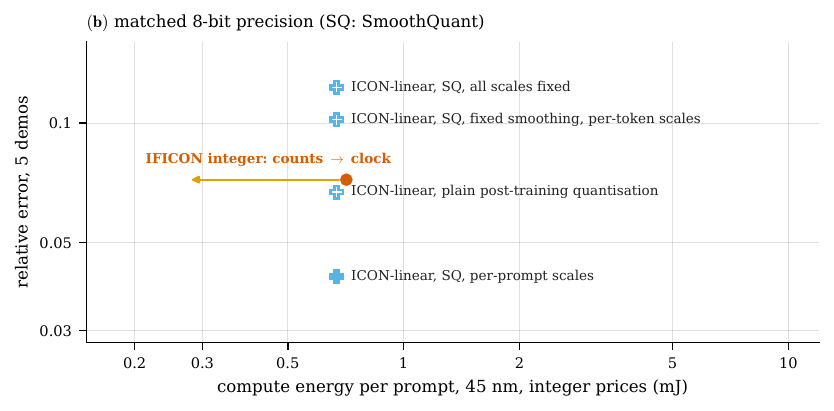}
\caption{Accuracy against 45\,nm compute energy per prompt (five demos, log--log). (a)~Float32 prices, all models.
(b)~Integer prices (8-bit MAC 0.23\,pJ, 32-bit addition 0.1\,pJ): 8-bit ICON-linear with per-prompt or fixed activation
scales and the integer IFICON.
Arrows: from unary counts to the binary clock (same error).}
\label{fig:acc-energy}\label{fig:acc-energy-int}
\end{figure}

A dense network does not need float32 either (\cref{fig:acc-energy}b). With 8-bit weights and activations, ICON-linear's
compute energy falls to 0.67\,mJ, and its error depends on how the activation scales are set: 0.041 with per-prompt
scales, 0.067 with plain post-training quantisation, and, with fixed scales calibrated on training prompts as a deployed
integer network would use and as IFICON's thresholds are, 0.12--0.16 with one fixed scale per layer and 0.102 with
per-token activation scales (\cref{app:blocks}). IFICON's integer version (8-bit weights, Q12 states) has an error of
0.072 and needs 0.71\,mJ with unary counts and 0.28\,mJ with the clock. At matched 8-bit precision the dense network is
therefore 1.8 times as accurate with per-prompt scales, whose reductions and divisions we do not charge (about $2.6$--$3.3\times10^7$ comparisons and divisions per prompt, depending on whether the shared input of $Q$, $K$ and $V$ is scaled once or three times, about 1\% of its MACs), and less accurate than IFICON when its activation scales are fixed after calibration. Clock-coded IFICON needs 2.4 times less compute
energy, a conservative factor that charges the dense network an 8-bit addition per MAC (3.1 with the 32-bit accumulation
of usual int8 hardware); with unary counts there is no saving.

\label{sec:hardware}On a GPU the spikes save nothing. With the board's energy counter on one L40S, the three IFICON
networks use 205--239\,mJ per prompt (ranges over batch sizes 1 and 100) (IFICON itself 205--210\,mJ) and ICON-LM 373--477\,mJ; this gain of 1.6--2.3 times (across models and batch sizes)
comes from the smaller linear-attention model: the dense ICON-linear uses 178--202\,mJ, slightly less than IFICON, because a GPU computes
spike counts as dense tensors.

\subsection{Against other spiking designs, conversion and per-operator training}\label{sec:blocks}
Spike-driven attention designs from image and language models do much worse on operators (\cref{fig:acc-energy},
\cref{tab:blocks}). SDT-ICON is 4.6 times less accurate than IFICON (0.298), and STAtten-ICON and QKFormer-ICON reach
0.228 and 0.250; they need 2.0--2.3\,mJ per prompt, because they send binary spikes with half IFICON's input window.
SpikingBrain-ICON is more accurate than IFICON (0.053) but only partly spiking: every output is rescaled by a per-token
threshold, and attention, LayerNorm and GELU run in floating point; against its own ANN (ICON-linear, trained with the higher peak learning rate $2\times10^{-4}$), its spike coding raises the error
by 70\%. Among the fully spiking networks, IFICON and its wide version with the binary clock lie on the low-error, low-energy front. Training with
spikes also beats converting a trained ANN: the calibrated conversion of the IF twin is 4.8 times less accurate than
IFICON at four time steps (0.315) and needs 128 time steps, 32 times IFICON's hidden window ($D=4$), to match it (0.064), at 2.7\,J per
prompt; the QIF twin converts faster but comes within 0.001 of its ANN's error (0.081) from 32 time steps on, and the LIF twin cannot be
converted this way (\cref{app:blocks}). On the 50 forward questions of ODE~1, IFICON with five demos has an error of
0.044 in context (0.042 on all 500 questions of the type), whereas a spiking DeepONet trained for each operator alone reaches 0.92 with five training pairs and
needs 500 pairs and its own training run to do better (0.030). This covers one type and small DeepONets (56{,}321
parameters, one run each) against a 4.8M network trained on all 19 types, and illustrates the trade-off rather than
ranking the two approaches.

% ==================================================================
\section{Discussion}\label{sec:discussion}
% ==================================================================
Among the three count neurons the simplest, a uniform quantiser of the drive, is the best here: most accurate on all 19 types with five demos at width 256 and on 18 of 19 at width 384 (on Poisson inverse IFICON-QIF-wide is lower, 0.0937 against 0.0940), and on every set outside the training ranges, and the sparsest with unary counts. The QIF count spends its
thresholds at small drives and the LIF count cannot emit counts 3, 5, 6 and 7; we conjecture, untested, that PTBN scales
the drives into the range a uniform quantiser resolves.

At the level of values, IFICON is an activation-quantised network, a transformer with 2--3-bit activations: a drive held
over a window and mapped to $\{0,\dots,D\}$ is a quantiser with $\log_2(D+1)$ bits, with no state carried between windows
and no spike-timing code, and the matched-precision comparison treats IFICON in exactly this way. Three things remain
specific: no backbone synapse multiplies a weight by an activation, since every synapse adds rows of $W$; the cost follows the activity (6.9\% of
capacity with the clock), not the layer size; and each count has an exact realisation as a neuron integrated in time
(\cref{app:neurons}), so the network runs unchanged on event-driven hardware that implements IF neurons. The saving can appear only on such hardware, not on a GPU or in memory-bound regimes \citep{yan2024reconsidering}. With the clock the
three networks fire at 6.3--8.1\%, at or above the 5.7--5.8\% break-even that \citet{yan2024reconsidering} derive for $T=5$
time steps and 4-bit weights once data movement is counted, so by that estimate the spikes would not save energy on such hardware; we have not re-derived that break-even for three- and
four-slot codes and use it only as an order of magnitude.

Because every attention weight is a non-negative sum of count products, the attention maps follow exactly from the spike
counts (\cref{sec:attn-maps}): for all three neurons the question tokens' attention shifts toward the demos' outputs with
depth (25--33\% in layer 1, 46--64\% in the last), so the network first relates conditions, then reads out the demos'
answers. Linear attention is the largest step of the gap (a factor 1.7 at equal size), so better linear attention for
operators, e.g.\ larger head dimensions with low-rank states, would help spiking and dense models alike. The
integer-spike step shrinks with a larger window, which the clock makes cheap: with $D=8$ and the clock, IFICON is more accurate (0.062) at 3.3\,mJ (\cref{sec:dsweep}).
% ==================================================================
\section{Limitations}\label{sec:limitations}
% ==================================================================
(i)~IFICON remains 4.3 times (4.5 with its three-seed mean) less accurate than the published ICON-LM with five demos and twice as inaccurate as the
dense network of the same size in float32. (ii)~Only IFICON and IFICON-QIF are trained with three seeds; the other models, ablations and controls are
trained once, and their bootstrap intervals cover test-set sampling only. The difference between IFICON and IFICON-QIF holds on every seed
(0.008--0.011 with five demos), but the effect of the mask-block gains (0.003--0.005) lies within IFICON's seed range
(0.065--0.069), and the short runs' repeat variation (up to 0.016) exceeds several single-component effects; for the
single-run comparisons we rely on consistency across widths, demo counts, types and out-of-distribution tests. (iii)~Published ICON numbers are read off a figure; per-type comparisons
use our run of ICON-LM. (iv)~The energy figures are compute-only estimates; the measured GPU energy does not exploit
spikes, so we make no measured energy claim for spikes. The 8-bit
dense network is post-training quantised; its accuracy lead needs per-prompt scales, whose cost we do not charge, and
quantisation-aware training could make it more accurate with fixed scales as well. (v)~The evidence is one benchmark of one-dimensional problems,
generalisation is tested only in coefficient range, and the per-operator comparison covers one type. (vi)~Training uses a GPU with surrogate gradients; on-chip learning is not addressed.

% ==================================================================
\section{Conclusion}\label{sec:conclusion}
% ==================================================================
IFICON learns all 19 problem types of ICON with one set of weights, inferring each operator from its demos with integer
spike counts, division-free linear attention and normalisation folded into the neurons, and reaches an error of 0.065 with five demos (first seed; $0.068\pm0.002$ across seeds). Its gap to ICON-LM splits into reducing the head dimension from 256 to 32 ($\times1.2$), linear attention ($\times1.7$), the
spike-driven block ($\times1.5$) and the integer spikes ($\times1.4$). Against the dense network of the same size, IFICON trades twice the error for five times less compute in float32; at
matched 8-bit precision the dense network, quantised after training, is 1.8 times as accurate with per-prompt scales and
less accurate with fixed scales, and clock-coded IFICON needs 2.4 times less compute.

% ------------------------------------------------------------------ declarations (Neural Networks)
\section*{CRediT authorship contribution statement}

\textbf{Sanjith Thirunavukkarasu:} Conceptualization, Methodology, Software, Investigation, Visualization, Writing -- original draft.
\textbf{Eric C. Cyr:} Methodology, Writing -- review and editing.
\textbf{George Em Karniadakis:} Conceptualization, Supervision, Writing -- review and editing.

\section*{Declaration of competing interest}
The authors declare no known competing financial interests or personal relationships that could have appeared to
influence the work reported in this paper.

\section*{Data availability}
All data are generated with ICON's public code \citep{yang2023icon,yang2023finetune} (commit \texttt{b994edd}). The
code to train and evaluate IFICON, its run configurations and the evaluation outputs of the three training seeds are
available at \url{https://github.com/sanjith-brown/IFICON}.

\section*{Acknowledgements}
This research was conducted using computational resources and services at the Center for Computation and
Visualization, Brown University. This work was supported by the Vannevar Bush Faculty Fellowship award (GEK) from ONR
(N00014-22-1-2795). The work of GEK is partially supported by the U.S. Department of Energy, Office of Science, Advanced
Scientific Computing Research program under the Scalable, Efficient and Accelerated Causal Reasoning Operators, Graphs
and Spikes for Earth and Embedded Systems (SEA-CROGS) project (Project No. 80278). Pacific Northwest National Laboratory
is a multi-program national laboratory operated for the U.S. Department of Energy by Battelle Memorial Institute under
Contract No. DE-AC05-76RL01830. The work of ECC was supported by SEA-CROGS project funded through Sandia National Laboratories.   Sandia National Laboratories is a multimission laboratory managed and operated by National Technology \& Engineering Solutions of Sandia, LLC, a wholly owned subsidiary of Honeywell International Inc., for the U.S. Department of Energy's National Nuclear Security Administration under contract DE-NA0003525.  This paper describes objective technical results and analysis. Any subjective views or opinions that might be expressed in the paper do not necessarily represent the views of the U.S. Department of Energy or the United States Government.

\section*{Declaration of generative AI and AI-assisted technologies in the manuscript preparation process}
During the preparation of this work the authors used Claude (Anthropic) to assist with code, analysis and editing of
the manuscript. After using this tool, the authors reviewed and edited the content as needed and take full
responsibility for the content of the published article.

\bibliographystyle{apacite7}
\bibliography{refs}

@article{
yang2023icon,
author = {Liu Yang  and Siting Liu  and Tingwei Meng  and Stanley J. Osher },
title = {In-context operator learning with data prompts for differential equation problems},
journal = {Proceedings of the National Academy of Sciences},
volume = {120},
number = {39},
pages = {e2310142120},
year = {2023},
doi = {10.1073/pnas.2310142120},
eprint = {https://www.pnas.org/doi/pdf/10.1073/pnas.2310142120}}

@article{yang2024pdegen,
title = {{PDE} generalization of in-context operator networks: A study on {1D} scalar nonlinear conservation laws},
journal = {Journal of Computational Physics},
volume = {519},
pages = {113379},
year = {2024},
issn = {0021-9991},
doi = {10.1016/j.jcp.2024.113379},
author = {Liu Yang and Stanley J. Osher}
}

@article{yang2023finetune,
title = {Fine-tune language models as multi-modal differential equation solvers},
journal = {Neural Networks},
volume = {188},
pages = {107455},
year = {2025},
issn = {0893-6080},
doi = {10.1016/j.neunet.2025.107455},
author = {Liu Yang and Siting Liu and Stanley J. Osher}
}

@ARTICLE{chen1995universal,
  author={Tianping Chen and Hong Chen},
  journal={IEEE Transactions on Neural Networks}, 
  title={Universal approximation to nonlinear operators by neural networks with arbitrary activation functions and its application to dynamical systems}, 
  year={1995},
  volume={6},
  number={4},
  pages={911--917},
  doi={10.1109/72.392253}}

@article{lu2021deeponet,
  author = {Lu, Lu and Jin, Pengzhan and Pang, Guofei and Zhang, Zhongqiang and Karniadakis, George Em},
  title = {Learning nonlinear operators via {DeepONet} based on the universal approximation theorem of operators},
  journal = {Nature Machine Intelligence},
  year = {2021},
  volume = {3},
  number = {3},
  pages = {218--229},
  doi = {10.1038/s42256-021-00302-5},
  isbn = {2522-5839}
}

@inproceedings{li2021fno,
  author       = {Zongyi Li and
                  Nikola Borislavov Kovachki and
                  Kamyar Azizzadenesheli and
                  Burigede Liu and
                  Kaushik Bhattacharya and
                  Andrew M. Stuart and
                  Anima Anandkumar},
  title        = {Fourier Neural Operator for Parametric Partial Differential Equations},
  booktitle    = {{9th International Conference on Learning Representations, {ICLR} 2021,
                  Virtual Event, Austria, May 3-7, 2021}},
  publisher    = {OpenReview.net},
  year         = {2021},
  url          = {https://openreview.net/forum?id=c8P9NQVtmnO},
  bibsource    = {dblp computer science bibliography, https://dblp.org}
}

@article{kovachki2023neural,
  author  = {Nikola Kovachki and Zongyi Li and Burigede Liu and Kamyar Azizzadenesheli and Kaushik Bhattacharya and Andrew Stuart and Anima Anandkumar},
  title   = {Neural Operator: Learning Maps Between Function Spaces With Applications to {PDEs}},
  journal = {Journal of Machine Learning Research},
  year    = {2023},
  volume  = {24},
  number  = {89},
  pages   = {1--97},
  url     = {http://jmlr.org/papers/v24/21-1524.html}
}

@article{raissi2019pinn,
title = {Physics-informed neural networks: A deep learning framework for solving forward and inverse problems involving nonlinear partial differential equations},
journal = {Journal of Computational Physics},
volume = {378},
pages = {686--707},
year = {2019},
issn = {0021-9991},
doi = {10.1016/j.jcp.2018.10.045},
author = {M. Raissi and P. Perdikaris and G. E. Karniadakis}
}

@inproceedings{brown2020gpt3,
 author = {Brown, Tom and Mann, Benjamin and Ryder, Nick and Subbiah, Melanie and Kaplan, Jared D and Dhariwal, Prafulla and Neelakantan, Arvind and Shyam, Pranav and Sastry, Girish and Askell, Amanda and Agarwal, Sandhini and Herbert-Voss, Ariel and Krueger, Gretchen and Henighan, Tom and Child, Rewon and Ramesh, Aditya and Ziegler, Daniel and Wu, Jeffrey and Winter, Clemens and Hesse, Chris and Chen, Mark and Sigler, Eric and Litwin, Mateusz and Gray, Scott and Chess, Benjamin and Clark, Jack and Berner, Christopher and McCandlish, Sam and Radford, Alec and Sutskever, Ilya and Amodei, Dario},
 booktitle = {{Advances in Neural Information Processing Systems}},
 editor = {H. Larochelle and M. Ranzato and R. Hadsell and M.F. Balcan and H. Lin},
 pages = {1877--1901},
 publisher = {Curran Associates, Inc.},
 title = {Language Models are Few-Shot Learners},
 url = {https://proceedings.neurips.cc/paper_files/paper/2020/file/1457c0d6bfcb4967418bfb8ac142f64a-Paper.pdf},
 volume = {33},
 year = {2020}
}

@inproceedings{vaswani2017attention,
 author = {Vaswani, Ashish and Shazeer, Noam and Parmar, Niki and Uszkoreit, Jakob and Jones, Llion and Gomez, Aidan N and Kaiser, {\L}ukasz and Polosukhin, Illia},
 booktitle = {{Advances in Neural Information Processing Systems}},
 editor = {I. Guyon and U. Von Luxburg and S. Bengio and H. Wallach and R. Fergus and S. Vishwanathan and R. Garnett},
 pages = {},
 publisher = {Curran Associates, Inc.},
 title = {Attention is All you Need},
 url = {https://proceedings.neurips.cc/paper_files/paper/2017/file/3f5ee243547dee91fbd053c1c4a845aa-Paper.pdf},
 volume = {30},
 year = {2017}
}

@inproceedings{katharopoulos2020linear,
author = {Katharopoulos, Angelos and Vyas, Apoorv and Pappas, Nikolaos and Fleuret, Fran{\c c}ois},
title = {Transformers are {RNNs}: {F}ast autoregressive transformers with linear attention},
year = {2020},
publisher = {PMLR},
series = {Proceedings of Machine Learning Research},
volume = {119},
pages = {5156--5165},
booktitle = {{Proceedings of the 37th International Conference on Machine Learning}},
url = {https://proceedings.mlr.press/v119/katharopoulos20a.html},
}

@misc{ba2016layernorm,
  title   = {Layer normalization},
  author  = {Ba, Jimmy Lei and Kiros, Jamie Ryan and Hinton, Geoffrey E.},
  howpublished = {arXiv}, year = {2016},
  doi = {10.48550/arXiv.1607.06450}
}

@InProceedings{ioffe2015batchnorm,
  title = 	 {Batch Normalization: Accelerating Deep Network Training by Reducing Internal Covariate Shift},
  author = 	 {Ioffe, Sergey and Szegedy, Christian},
  booktitle = 	 {{Proceedings of the 32nd International Conference on Machine Learning}},
  pages = 	 {448--456},
  year = 	 {2015},
  editor = 	 {Bach, Francis and Blei, David},
  volume = 	 {37},
  series = 	 {Proceedings of Machine Learning Research},
  address = 	 {Lille, France},
  publisher =    {PMLR},
  url = 	 {https://proceedings.mlr.press/v37/ioffe15.html}
}

@misc{wu2021rethinking,
  title   = {Rethinking ``batch'' in {BatchNorm}},
  author  = {Wu, Yuxin and Johnson, Justin},
  howpublished = {arXiv}, year = {2021},
  doi = {10.48550/arXiv.2105.07576}
}

@INPROCEEDINGS{he2016resnet,
  author={He, Kaiming and Zhang, Xiangyu and Ren, Shaoqing and Sun, Jian},
  booktitle={{2016 IEEE Conference on Computer Vision and Pattern Recognition (CVPR)}}, 
  title={Deep Residual Learning for Image Recognition}, 
  year={2016},
  volume={},
  number={},
  pages={770--778},
  doi={10.1109/CVPR.2016.90}}

@inproceedings{kingma2015adam,
  author       = {Diederik P. Kingma and
                  Jimmy Ba},
  editor       = {Yoshua Bengio and
                  Yann LeCun},
  title        = {Adam: {A} Method for Stochastic Optimization},
  booktitle    = {{3rd International Conference on Learning Representations, {ICLR} 2015,
                  San Diego, CA, USA, May 7-9, 2015, Conference Track Proceedings}},
  year         = {2015},
  doi          = {10.48550/ARXIV.1412.6980},
  bibsource    = {dblp computer science bibliography, https://dblp.org}
}

@inproceedings{loshchilov2019adamw,
  author       = {Ilya Loshchilov and
                  Frank Hutter},
  title        = {Decoupled Weight Decay Regularization},
  booktitle    = {{7th International Conference on Learning Representations, {ICLR} 2019,
                  New Orleans, LA, USA, May 6-9, 2019}},
  publisher    = {OpenReview.net},
  year         = {2019},
  url          = {https://openreview.net/forum?id=Bkg6RiCqY7},
  bibsource    = {dblp computer science bibliography, https://dblp.org}
}

@inproceedings{loshchilov2017sgdr,
  author       = {Ilya Loshchilov and
                  Frank Hutter},
  title        = {{SGDR:} {S}tochastic Gradient Descent with Warm Restarts},
  booktitle    = {{5th International Conference on Learning Representations, {ICLR} 2017,
                  Toulon, France, April 24-26, 2017, Conference Track Proceedings}},
  publisher    = {OpenReview.net},
  year         = {2017},
  url          = {https://openreview.net/forum?id=Skq89Scxx},
  bibsource    = {dblp computer science bibliography, https://dblp.org}
}

@InProceedings{pascanu2013difficulty,
  title = 	 {On the difficulty of training recurrent neural networks},
  author = 	 {Pascanu, Razvan and Mikolov, Tomas and Bengio, Yoshua},
  booktitle = 	 {{Proceedings of the 30th International Conference on Machine Learning}},
  pages = 	 {1310--1318},
  year = 	 {2013},
  editor = 	 {Dasgupta, Sanjoy and McAllester, David},
  volume = 	 {28},
  number =       {3},
  series = 	 {Proceedings of Machine Learning Research},
  address = 	 {Atlanta, Georgia, USA},
  publisher =    {PMLR},
  url = 	 {https://proceedings.mlr.press/v28/pascanu13.html}
}

@article{polyak1992averaging,
author = {Polyak, B. T. and Juditsky, A. B.},
title = {Acceleration of Stochastic Approximation by Averaging},
journal = {SIAM Journal on Control and Optimization},
volume = {30},
number = {4},
pages = {838--855},
year = {1992},
doi = {10.1137/0330046},

eprint = { 
    
        https://doi.org/10.1137/0330046
    
    

}
}

@misc{bengio2013ste,
  title   = {Estimating or propagating gradients through stochastic neurons for conditional computation},
  author  = {Bengio, Yoshua and L{\'e}onard, Nicholas and Courville, Aaron},
  howpublished = {arXiv}, year = {2013},
  doi = {10.48550/arXiv.1308.3432}
}

@software{jax2018github,
    author      = {James Bradbury and Roy Frostig and Peter Hawkins and Matthew James Johnson and Chris Leary and Dougal Maclaurin and George Necula and Adam Paszke and Jake Vander{P}las and Skye Wanderman-{M}ilne and Qiao Zhang},
    title       = {{JAX}: composable transformations of {P}ython+{N}um{P}y programs},
    url         = {http://github.com/google/jax},
    version     = {0.4.30},
    year        = {2018}
}

@software{flax2020github,
  author = {Jonathan Heek and Anselm Levskaya and Avital Oliver and Marvin Ritter and Bertrand Rondepierre and Andreas Steiner and Marc van {Z}ee},
  title = {{F}lax: A neural network library and ecosystem for {JAX}},
  url = {http://github.com/google/flax},
  version = {0.10.4},
  year = {2026},
}

@article{maass1997third,
title = {Networks of spiking neurons: The third generation of neural network models},
journal = {Neural Networks},
volume = {10},
number = {9},
pages = {1659--1671},
year = {1997},
issn = {0893-6080},
doi = {10.1016/S0893-6080(97)00011-7},
author = {Wolfgang Maass}
}

@book{gerstner2014neuronal,
  title     = {Neuronal Dynamics: From Single Neurons to Networks and Models of Cognition},
  author    = {Gerstner, Wulfram and Kistler, Werner M. and Naud, Richard and Paninski, Liam},
  publisher = {Cambridge University Press}, year = {2014},
  doi       = {10.1017/CBO9781107447615}
}

@article{ermentrout1986parabolic,
author = {Ermentrout, G. B. and Kopell, N.},
title = {Parabolic Bursting in an Excitable System Coupled with a Slow Oscillation},
journal = {SIAM Journal on Applied Mathematics},
volume = {46},
number = {2},
pages = {233--253},
year = {1986},
doi = {10.1137/0146017},

eprint = { 
    
        https://doi.org/10.1137/0146017
    
    

}
}

@book{izhikevich2007dynamical,
    author = {Izhikevich, Eugene M.},
    title = {Dynamical Systems in Neuroscience: The Geometry of Excitability and Bursting},
    publisher = {The MIT Press},
    year = {2006},
    isbn = {9780262276078},
    doi = {10.7551/mitpress/2526.001.0001},
}

@ARTICLE{neftci2019surrogate,
  author={Neftci, Emre O. and Mostafa, Hesham and Zenke, Friedemann},
  journal={IEEE Signal Processing Magazine}, 
  title={Surrogate Gradient Learning in Spiking Neural Networks: Bringing the Power of Gradient-Based Optimization to Spiking Neural Networks}, 
  year={2019},
  volume={36},
  number={6},
  pages={51--63},
  doi={10.1109/MSP.2019.2931595}}

@article{roy2019towards,
  title   = {Towards spike-based machine intelligence with neuromorphic computing},
  author  = {Roy, Kaushik and Jaiswal, Akhilesh and Panda, Priyadarshini},
  journal = {Nature}, volume = {575}, pages = {607--617}, year = {2019},
  doi     = {10.1038/s41586-019-1677-2},
  number = {7784}
}

@article{
fang2023spikingjelly,
author = {Wei Fang  and Yanqi Chen  and Jianhao Ding  and Zhaofei Yu  and Timothée Masquelier  and Ding Chen  and Liwei Huang  and Huihui Zhou  and Guoqi Li  and Yonghong Tian },
title = {{SpikingJelly}: An open-source machine learning infrastructure platform for spike-based intelligence},
journal = {Science Advances},
volume = {9},
number = {40},
pages = {eadi1480},
year = {2023},
doi = {10.1126/sciadv.adi1480},
eprint = {https://www.science.org/doi/pdf/10.1126/sciadv.adi1480}}

@inproceedings{guo2024ternary,
author = {Guo, Yufei and Chen, Yuanpei and Liu, Xiaode and Peng, Weihang and Zhang, Yuhan and Huang, Xuhui and Ma, Zhe},
title = {Ternary spike: {L}earning ternary spikes for spiking neural networks},
year = {2024},
doi = {10.1609/aaai.v38i11.29114},
booktitle = {{Proceedings of the AAAI Conference on Artificial Intelligence}},
volume = {38},
number = {11},
pages = {12244--12252},
}

@inproceedings{zhou2023spikformer,
  url = {https://openreview.net/forum?id=frE4fUwz_h},
  title     = {Spikformer: When spiking neural network meets transformer},
  author    = {Zhou, Zhaokun and Zhu, Yuesheng and He, Chao and Wang, Yaowei and Yan, Shuicheng and Tian, Yonghong and Yuan, Li},
  booktitle = {{International Conference on Learning Representations (ICLR)}}, year = {2023}
}

@inproceedings{yao2023sdt,
 author = {Yao, Man and Hu, JiaKui and Zhou, Zhaokun and Yuan, Li and Tian, Yonghong and Xu, Bo and Li, Guoqi},
 booktitle = {{Advances in Neural Information Processing Systems}},
 doi = {10.52202/075280-2798},
 editor = {A. Oh and T. Naumann and A. Globerson and K. Saenko and M. Hardt and S. Levine},
 pages = {64043--64058},
 publisher = {Curran Associates, Inc.},
 title = {Spike-driven Transformer},
 volume = {36},
 year = {2023}
}

@inproceedings{yao2024sdtv2,
  url = {https://proceedings.iclr.cc/paper_files/paper/2024/hash/e9882f7f7c44a10acc01132302bac9d8-Abstract-Conference.html},
  title     = {Spike-driven transformer {V2}: Meta spiking neural network architecture inspiring the design of next-generation neuromorphic chips},
  author = {Yao, Man and Hu, Jiakui and Hu, Tianxiang and Xu, Yifan and Zhou, Zhaokun and Tian, Yonghong and Xu, Bo and Li, Guoqi},
  booktitle = {{International Conference on Learning Representations (ICLR)}}, year = {2024}
}

@article{yao2024sdtv3,
author = {Yao, Man and Qiu, Xuerui and Hu, Tianxiang and Hu, Jiakui and Chou, Yuhong and Tian, Keyu and Liao, Jianxing and Leng, Luziwei and Xu, Bo and Li, Guoqi},
title = {Scaling Spike-Driven Transformer With Efficient Spike Firing Approximation Training},
year = {2025},
issue_date = {April 2025},
publisher = {IEEE Computer Society},
address = {USA},
volume = {47},
number = {4},
issn = {0162-8828},
doi = {10.1109/TPAMI.2025.3530246},
journal = {IEEE Transactions on Pattern Analysis and Machine Intelligence},
pages = {2973--2990},
}

@inproceedings{huang2025dsformer,
  title     = {Decision {SpikeFormer}: Spike-driven transformer for decision making},
  author    = {Huang, Wei and Gu, Qinying and Ye, Nanyang},
  booktitle = {{IEEE/CVF Conference on Computer Vision and Pattern Recognition (CVPR)}}, year = {2025},
  pages = {19241--19250},
  doi = {10.1109/cvpr52734.2025.01792}
}

@article{kahana2022spiking,
  author = {Kahana, Adar and Zhang, Qian and Gleyzer, Leonard and Karniadakis, George Em.},
  title = {Spiking Neural Operators for Scientific Machine Learning},
  journal = {Communications in Computational Physics},
  year = {2026},
  volume = {40},
  number = {3},
  pages = {573--596},
  doi = {10.4208/cicp.OA-2023-0134},

}

@article{wan2025lif2qif,
  title   = {From {LIF} to {QIF}: Toward differentiable spiking neurons for scientific machine learning},
  author  = {Wan, Ruyin and Karniadakis, George Em and Stinis, Panos},
  journal = {npj Artificial Intelligence}, volume = {2}, pages = {82}, year = {2026},
  doi     = {10.1038/s44387-026-00121-2}
}

@article{neuropinns2025,
  title   = {{NeuroPINNs}: Neuroscience-inspired physics-informed neural networks},
  author  = {Garg, Shailesh and Chakraborty, Souvik},
  journal = {Journal of Computational Physics}, volume = {564}, pages = {115161}, year = {2026},
  doi     = {10.1016/j.jcp.2026.115161}
}

@article{okeefe1971hippocampus,
title = {The hippocampus as a spatial map. {Preliminary} evidence from unit activity in the freely-moving rat},
journal = {Brain Research},
volume = {34},
number = {1},
pages = {171--175},
year = {1971},
issn = {0006-8993},
doi = {10.1016/0006-8993(71)90358-1},
author = {J. O'Keefe and J. Dostrovsky}
}

@article{weyl1916gleichverteilung,
  title   = {{\"U}ber die {Gleichverteilung} von {Zahlen} mod. {Eins}},
  author  = {Weyl, Hermann},
  journal = {Mathematische Annalen}, volume = {77}, number = {3}, pages = {313--352}, year = {1916},
  doi     = {10.1007/BF01475864}
}

@inproceedings{horowitz2014energy,
  title     = {Computing's energy problem (and what we can do about it)},
  author    = {Horowitz, Mark},
  booktitle = {{IEEE International Solid-State Circuits Conference (ISSCC)}}, pages = {10--14}, year = {2014},
  doi       = {10.1109/ISSCC.2014.6757323}
}

@article{yik2025neurobench,
  author = {Yik, Jason and Van den Berghe, Korneel and den Blanken, Douwe and Bouhadjar, Younes and Fabre, Maxime and Hueber, Paul and Ke, Weijie and Khoei, Mina A. and Kleyko, Denis and Pacik-Nelson, Noah and Pierro, Alessandro and Stratmann, Philipp and Sun, Pao-Sheng Vincent and Tang, Guangzhi and Wang, Shenqi and Zhou, Biyan and Ahmed, Soikat Hasan and Vathakkattil Joseph, George and Leto, Benedetto and Micheli, Aurora and Mishra, Anurag Kumar and Lenz, Gregor and Sun, Tao and Ahmed, Zergham and Akl, Mahmoud and Anderson, Brian and Andreou, Andreas G. and Bartolozzi, Chiara and Basu, Arindam and Bogdan, Petrut and Bohte, Sander and Buckley, Sonia and Cauwenberghs, Gert and Chicca, Elisabetta and Corradi, Federico and de Croon, Guido and Danielescu, Andreea and Daram, Anurag and Davies, Mike and Demirag, Yigit and Eshraghian, Jason and Fischer, Tobias and Forest, Jeremy and Fra, Vittorio and Furber, Steve and Furlong, P. Michael and Gilpin, William and Gilra, Aditya and Gonzalez, Hector A. and Indiveri, Giacomo and Joshi, Siddharth and Karia, Vedant and Khacef, Lyes and Knight, James C. and Kriener, Laura and Kubendran, Rajkumar and Kudithipudi, Dhireesha and Liu, Shih-Chii and Liu, Yao-Hong and Ma, Haoyuan and Manohar, Rajit and Margarit-Taulé, Josep Maria and Mayr, Christian and Michmizos, Konstantinos and Muir, Dylan R. and Neftci, Emre and Nowotny, Thomas and Ottati, Fabrizio and Ozcelikkale, Ayca and Panda, Priyadarshini and Park, Jongkil and Payvand, Melika and Pehle, Christian and Petrovici, Mihai A. and Posch, Christoph and Renner, Alpha and Sandamirskaya, Yulia and Schaefer, Clemens J. S. and van Schaik, André and Schemmel, Johannes and Schmidgall, Samuel and Schuman, Catherine and Seo, Jae-sun and Sheik, Sadique and Shrestha, Sumit Bam and Sifalakis, Manolis and Sironi, Amos and Stewart, Kenneth and Stewart, Matthew and Stewart, Terrence C. and Timcheck, Jonathan and Tömen, Nergis and Urgese, Gianvito and Verhelst, Marian and Vineyard, Craig M. and Vogginger, Bernhard and Yousefzadeh, Amirreza and Zohora, Fatima Tuz and Frenkel, Charlotte and Reddi, Vijay Janapa},
  title = {The {NeuroBench} framework for benchmarking neuromorphic computing algorithms and systems},
  journal = {Nature Communications},
  year = {2025},
  volume = {16},
  number = {1},
  pages = {1545},
  doi = {10.1038/s41467-025-56739-4},
  isbn = {2041-1723}
}

@ARTICLE{yan2024reconsidering,
  author={Yan, Zhanglu and Bai, Zhenyu and Tang, Kaiwen and Wong, Weng-Fai},
  journal={IEEE Transactions on Computer-Aided Design of Integrated Circuits and Systems{\upshape. Advance online publication}}, 
  title={Reconsidering the Energy Efficiency of Spiking Neural Networks Inference from Analytical Perspectives}, 
  year={2026},
  volume={},
  number={},
  doi={10.1109/TCAD.2026.3718799}}

@inproceedings{step2025,
  doi = {10.52202/085713-5334},
  title     = {{STEP}: A unified spiking transformer evaluation platform for fair and reproducible benchmarking},
  author    = {Shen, Sicheng and Zhao, Dongcheng and Feng, Linghao and Yue, Zeyang and Li, Jindong and Li, Tenglong and Shen, Guobin and Zeng, Yi},
  booktitle = {{Advances in Neural Information Processing Systems (NeurIPS)}}, year = {2025}
}

@INPROCEEDINGS {jacob2018quantization,
author = { Jacob, Benoit and Kligys, Skirmantas and Chen, Bo and Zhu, Menglong and Tang, Matthew and Howard, Andrew and Adam, Hartwig and Kalenichenko, Dmitry },
booktitle = {{ 2018 IEEE/CVF Conference on Computer Vision and Pattern Recognition (CVPR) }},
title = {{ Quantization and Training of Neural Networks for Efficient Integer-Arithmetic-Only Inference }},
year = {2018},
volume = {},
ISSN = {},
pages = {2704--2713},
doi = {10.1109/CVPR.2018.00286},
publisher = {IEEE Computer Society},
address = {Los Alamitos, CA, USA},
month =Jun}

@ARTICLE{hu2024msresnet,
  author={Hu, Yifan and Deng, Lei and Wu, Yujie and Yao, Man and Li, Guoqi},
  journal={IEEE Transactions on Neural Networks and Learning Systems}, 
  title={Advancing Spiking Neural Networks Toward Deep Residual Learning}, 
  year={2025},
  volume={36},
  number={2},
  pages={2353--2367},
  doi={10.1109/TNNLS.2024.3355393}}

@article{press2022alibi,
  title={Train Short, Test Long: Attention with Linear Biases Enables Input Length Extrapolation},
  author={Ofir Press and Noah A. Smith and Mike Lewis},
  journal={ArXiv},
  year={2021},
  volume={abs/2108.12409},
  url={https://api.semanticscholar.org/CorpusID:237347130}
}

@inproceedings{zhang2026lrfdyn,
  url = {https://proceedings.iclr.cc/paper_files/paper/2026/hash/5fc6b31407972f3226464a9178e93da7-Abstract-Conference.html},
  title     = {Neural dynamics self-attention for spiking transformers},
  author = {Zhang, Dehao and Guo, Fukai and Wang, Shuai and Wang, Jingya and Zhang, Jieyuan and Shan, Yimeng and Zhang, Malu and Yang, Yang and Li, Haizhou},
  booktitle = {{International Conference on Learning Representations (ICLR)}}, year = {2026}
}

@inproceedings{huh2018gradient,
 author = {Huh, Dongsung and Sejnowski, Terrence},
 booktitle = {{Advances in Neural Information Processing Systems}},
 editor = {S. Bengio and H. Wallach and H. Larochelle and K. Grauman and N. Cesa-Bianchi and R. Garnett},
 pages = {},
 publisher = {Curran Associates, Inc.},
 title = {Gradient Descent for Spiking Neural Networks},
 url = {https://proceedings.neurips.cc/paper_files/paper/2018/file/185e65bc40581880c4f2c82958de8cfe-Paper.pdf},
 volume = {31},
 year = {2018}
}

@article{klos2025smooth,
  title = {Smooth Exact Gradient Descent Learning in Spiking Neural Networks},
  author = {Klos, Christian and Memmesheimer, Raoul-Martin},
  journal = {Physical Review Letters},
  volume = {134},
  issue = {2},
  pages = {027301},
  numpages = {8},
  year = {2025},
  publisher = {American Physical Society},
  doi = {10.1103/PhysRevLett.134.027301},

}

@inproceedings{yang2018localness,
    title = "Modeling Localness for Self-Attention Networks",
    author = "Yang, Baosong  and
      Tu, Zhaopeng  and
      Wong, Derek F.  and
      Meng, Fandong  and
      Chao, Lidia S.  and
      Zhang, Tong",
    editor = "Riloff, Ellen  and
      Chiang, David  and
      Hockenmaier, Julia  and
      Tsujii, Jun{'}ichi",
    booktitle = "Proceedings of the 2018 Conference on Empirical Methods in Natural Language Processing",
    month = oct # "-" # nov,
    year = "2018",
    address = "Brussels, Belgium",
    publisher = "Association for Computational Linguistics",
    doi = "10.18653/v1/D18-1475",
    pages = "4449--4458"
}

@inproceedings{you2020hardcoded,
    title = "Hard-Coded {G}aussian Attention for Neural Machine Translation",
    author = "You, Weiqiu  and
      Sun, Simeng  and
      Iyyer, Mohit",
    editor = "Jurafsky, Dan  and
      Chai, Joyce  and
      Schluter, Natalie  and
      Tetreault, Joel",
    booktitle = "Proceedings of the 58th Annual Meeting of the {A}ssociation for {C}omputational {L}inguistics",
    year = "2020",
    address = "Online",
    publisher = "Association for Computational Linguistics",
    doi = "10.18653/v1/2020.acl-main.687",
    pages = "7689--7700"
}

@InProceedings{liutkus2021spe,
  title = 	 {Relative Positional Encoding for Transformers with Linear Complexity},
  author =       {Liutkus, Antoine and C\'{\i}fka, Ond{\v{r}}ej and Wu, Shih-Lun and Simsekli, Umut and Yang, Yi-Hsuan and Richard, Gael},
  booktitle = 	 {{Proceedings of the 38th International Conference on Machine Learning}},
  pages = 	 {7067--7079},
  year = 	 {2021},
  editor = 	 {Meila, Marina and Zhang, Tong},
  volume = 	 {139},
  series = 	 {Proceedings of Machine Learning Research},
  publisher =    {PMLR},
  url = 	 {https://proceedings.mlr.press/v139/liutkus21a.html}
}

@inproceedings{lv2025spikingrpe,
  doi = {10.52202/085713-2601},
  title     = {Toward relative positional encoding in spiking transformers},
  author    = {Lv, Changze and Wang, Yansen and Han, Dongqi and Shen, Yifei and Zheng, Xiaoqing and Huang, Xuanjing and Li, Dongsheng},
  booktitle = {{Advances in Neural Information Processing Systems (NeurIPS)}},
  year      = {2025}
}

@article{bohte2002errorbackprop,
title = {Error-backpropagation in temporally encoded networks of spiking neurons},
journal = {Neurocomputing},
volume = {48},
number = {1--4},
pages = {17--37},
year = {2002},
issn = {0925-2312},
doi = {10.1016/S0925-2312(01)00658-0},
author = {Sander M. Bohte and Joost N. Kok and Han {La Poutré}}
}

@inproceedings{rahimi2007random,
 author = {Rahimi, Ali and Recht, Benjamin},
 booktitle = {{Advances in Neural Information Processing Systems}},
 editor = {J. Platt and D. Koller and Y. Singer and S. Roweis},
 pages = {},
 publisher = {Curran Associates, Inc.},
 title = {Random Features for Large-Scale Kernel Machines},
 url = {https://proceedings.neurips.cc/paper_files/paper/2007/file/013a006f03dbc5392effeb8f18fda755-Paper.pdf},
 volume = {20},
 year = {2007}
}

@inproceedings{
whittington2022relating,
title={Relating transformers to models and neural representations of the hippocampal formation},
author={James C. R. Whittington and Joseph Warren and Tim E.J. Behrens},
booktitle={{International Conference on Learning Representations}},
year={2022},
url={https://openreview.net/forum?id=B8DVo9B1YE0}
}

@InProceedings{choromanski2024flt,
  title = 	 {Learning a {F}ourier Transform for Linear Relative Positional Encodings in Transformers},
  author =       {Choromanski, Krzysztof and Li, Shanda and Likhosherstov, Valerii and Avinava Dubey, Kumar and Luo, Shengjie and He, Di and Yang, Yiming and Sarlos, Tamas and Weingarten, Thomas and Weller, Adrian},
  booktitle = 	 {{Proceedings of The 27th International Conference on Artificial Intelligence and Statistics}},
  pages = 	 {2278--2286},
  year = 	 {2024},
  editor = 	 {Dasgupta, Sanjoy and Mandt, Stephan and Li, Yingzhen},
  volume = 	 {238},
  series = 	 {Proceedings of Machine Learning Research},
  publisher =    {PMLR},
  url = 	 {https://proceedings.mlr.press/v238/choromanski24a.html}
}

@inproceedings{luo2021kernelized,
author = {Luo, Shengjie and Li, Shanda and Cai, Tianle and He, Di and Peng, Dinglan and Zheng, Shuxin and Ke, Guolin and Wang, Liwei and Liu, Tie-Yan},
title = {Stable, fast and accurate: kernelized attention with relative positional encoding},
year = {2021},
isbn = {9781713845393},
publisher = {Curran Associates Inc.},
address = {Red Hook, NY, USA},
booktitle = {{Proceedings of the 35th International Conference on Neural Information Processing Systems}},
articleno = {1746},
numpages = {13},
series = {NIPS '21}
}

@inproceedings{dao2017quadrature,
 author = {Dao, Tri and De Sa, Christopher and R\'{e}, Christopher},
 booktitle = {{Advances in Neural Information Processing Systems}},
 editor = {I. Guyon and U. von Luxburg and S. Bengio and H. Wallach and R. Fergus and S. Vishwanathan and R. Garnett},
 publisher = {Curran Associates, Inc.},
 title = {Gaussian Quadrature for Kernel Features},
 url = {https://proceedings.neurips.cc/paper_files/paper/2017/file/62f91ce9b820a491ee78c108636db089-Paper.pdf},
 volume = {30},
 year = {2017}
}

@inproceedings{lv2024cpgpe,
 author = {Lv, Changze and Han, Dongqi and Wang, Yansen and Zheng, Xiaoqing and Huang, Xuanjing and Li, Dongsheng},
 booktitle = {{Advances in Neural Information Processing Systems}},
 doi = {10.52202/079017-0845},
 editor = {A. Globerson and L. Mackey and D. Belgrave and A. Fan and U. Paquet and J. Tomczak and C. Zhang},
 pages = {26915--26940},
 publisher = {Curran Associates, Inc.},
 title = {Advancing Spiking Neural Networks for Sequential Modeling with Central Pattern Generators},
 volume = {37},
 year = {2024}
}

@misc{zheng2026locality,
  title   = {Rethinking attention locality in spiking transformers},
  author  = {Zheng, Zeqi and Zhu, Zizheng and Yan, Yuping and Pan, Wenxuan and Yu, Zhaofei and Jin, Yaochu},
  howpublished = {arXiv}, year = {2026},
  doi = {10.48550/arXiv.2608.08541}
}

@inproceedings{cao2021galerkin,
  title     = {Choose a transformer: {F}ourier or {G}alerkin},
  pages     = {24924--24940},
  url       = {https://proceedings.neurips.cc/paper_files/paper/2021/hash/d0921d442ee91b896ad95059d13df618-Abstract.html},
  author    = {Cao, Shuhao},
  booktitle = {{Advances in Neural Information Processing Systems (NeurIPS)}},
  volume    = {34}, year = {2021}
}

@InProceedings{liuschiaffini2024local,
  title = 	 {Neural Operators with Localized Integral and Differential Kernels},
  author =       {Liu-Schiaffini, Miguel and Berner, Julius and Bonev, Boris and Kurth, Thorsten and Azizzadenesheli, Kamyar and Anandkumar, Anima},
  booktitle = 	 {{Proceedings of the 41st International Conference on Machine Learning}},
  pages = 	 {32576--32594},
  year = 	 {2024},
  editor = 	 {Salakhutdinov, Ruslan and Kolter, Zico and Heller, Katherine and Weller, Adrian and Oliver, Nuria and Scarlett, Jonathan and Berkenkamp, Felix},
  volume = 	 {235},
  series = 	 {Proceedings of Machine Learning Research},
  publisher =    {PMLR},
  url = 	 {https://proceedings.mlr.press/v235/liu-schiaffini24a.html}
}

@inproceedings{bu2022qcfs,
  url = {https://openreview.net/forum?id=7B3IJMM1k_M},
  title={Optimal {ANN-SNN} Conversion for High-accuracy and Ultra-low-latency Spiking Neural Networks},
  author={Bu, Tong and Fang, Wei and Ding, Jianhao and Dai, PengLin and Yu, Zhaofei and Huang, Tiejun},
  booktitle={{International Conference on Learning Representations}},
  year={2022}
}

@inproceedings{bu2022opi,
  title={Optimized Potential Initialization for Low-latency Spiking Neural Networks},
  author={Bu, Tong and Ding, Jianhao and Yu, Zhaofei and Huang, Tiejun},
  booktitle={{Proceedings of the AAAI Conference on Artificial Intelligence}},
  year={2022},
  volume = {36}, pages = {11--20}, doi = {10.1609/aaai.v36i1.19874}
}

@inproceedings{
deng2021optimal,
title={Optimal Conversion of Conventional Artificial Neural Networks to Spiking Neural Networks},
author={Shikuang Deng and Shi Gu},
booktitle={{International Conference on Learning Representations}},
year={2021},
url={https://openreview.net/forum?id=FZ1oTwcXchK}
}

@article{rueckauer2017conversion,
  title={Conversion of Continuous-Valued Deep Networks to Efficient Event-Driven Networks for Image Classification},
  author={Rueckauer, Bodo and Lungu, Iulia-Alexandra and Hu, Yuhuang and Pfeiffer, Michael and Liu, Shih-Chii},
  journal={Frontiers in Neuroscience}, volume={11}, pages={682}, year={2017}, doi={10.3389/fnins.2017.00682}
}

@INPROCEEDINGS{han2020rmp,
  author={Han, Bing and Srinivasan, Gopalakrishnan and Roy, Kaushik},
  booktitle={{2020 IEEE/CVF Conference on Computer Vision and Pattern Recognition (CVPR)}}, 
  title={{RMP-SNN}: Residual Membrane Potential Neuron for Enabling Deeper High-Accuracy and Low-Latency Spiking Neural Network}, 
  year={2020},
  volume={},
  number={},
  pages={13555--13564},
  doi={10.1109/CVPR42600.2020.01357}}

@InProceedings{li2021calibration,
  title = 	 {A Free Lunch From {ANN}: Towards Efficient, Accurate Spiking Neural Networks Calibration},
  author =       {Li, Yuhang and Deng, Shikuang and Dong, Xin and Gong, Ruihao and Gu, Shi},
  booktitle = 	 {{Proceedings of the 38th International Conference on Machine Learning}},
  pages = 	 {6316--6325},
  year = 	 {2021},
  editor = 	 {Meila, Marina and Zhang, Tong},
  volume = 	 {139},
  series = 	 {Proceedings of Machine Learning Research},
  publisher =    {PMLR},
  url = 	 {https://proceedings.mlr.press/v139/li21d.html}
}

@inproceedings{luo2024spikeyolo,
  title={Integer-Valued Training and Spike-Driven Inference Spiking Neural Network for High-performance and Energy-efficient Object Detection},
  author={Luo, Xinhao and Yao, Man and Chou, Yuhong and Xu, Bo and Li, Guoqi},
  booktitle={{European Conference on Computer Vision}},
  year={2024},
  series = {LNCS}, pages = {253--272}, doi = {10.1007/978-3-031-73411-3_15}
}

@InProceedings{you2024spikeziptf,
  title = 	 {{S}pike{ZIP}-{TF}: Conversion is All You Need for Transformer-based {SNN}},
  author =       {You, Kang and Xu, Zekai and Nie, Chen and Deng, Zhijie and Guo, Qinghai and Wang, Xiang and He, Zhezhi},
  booktitle = 	 {{Proceedings of the 41st International Conference on Machine Learning}},
  pages = 	 {57367--57383},
  year = 	 {2024},
  editor = 	 {Salakhutdinov, Ruslan and Kolter, Zico and Heller, Katherine and Weller, Adrian and Oliver, Nuria and Scarlett, Jonathan and Berkenkamp, Felix},
  volume = 	 {235},
  series = 	 {Proceedings of Machine Learning Research},
  publisher =    {PMLR},
  url = 	 {https://proceedings.mlr.press/v235/you24b.html}
}

@article{hu2023fastsnn,
  title={{Fast-SNN}: Fast Spiking Neural Network by Converting Quantized {ANN}},
  author={Hu, Yangfan and Zheng, Qian and Jiang, Xudong and Pan, Gang},
  journal={IEEE Transactions on Pattern Analysis and Machine Intelligence},
  year={2023},
  volume = {45}, number = {12}, pages = {14546--14562}, doi = {10.1109/TPAMI.2023.3275769}
}

@inproceedings{feng2022mlf,
  title     = {Multi-Level Firing with Spiking {DS-ResNet}: Enabling Better and Deeper Directly-Trained Spiking Neural Networks},
  author    = {Feng, Lang and Liu, Qianhui and Tang, Huajin and Ma, De and Pan, Gang},
  booktitle = {{Proceedings of the Thirty-First International Joint Conference on
               Artificial Intelligence, {IJCAI-22}}},
  publisher = {International Joint Conferences on Artificial Intelligence Organization},
  editor    = {De Raedt, Luc},
  pages     = {2471--2477},
  year      = {2022},
  doi       = {10.24963/ijcai.2022/343},
}

@InProceedings{gupta2015limited,
  title = 	 {Deep Learning with Limited Numerical Precision},
  author = 	 {Gupta, Suyog and Agrawal, Ankur and Gopalakrishnan, Kailash and Narayanan, Pritish},
  booktitle = 	 {{Proceedings of the 32nd International Conference on Machine Learning}},
  pages = 	 {1737--1746},
  year = 	 {2015},
  editor = 	 {Bach, Francis and Blei, David},
  volume = 	 {37},
  series = 	 {Proceedings of Machine Learning Research},
  address = 	 {Lille, France},
  publisher =    {PMLR},
  url = 	 {https://proceedings.mlr.press/v37/gupta15.html}
}

@misc{li2024noiseadaptor,
  title={Noise Adaptor: Enhancing Low-Latency Spiking Neural Networks through Noise-Injected Low-Bit {ANN} Conversion},
  author={Li, Chen and Rajendran, Bipin},
  howpublished = {arXiv},
  year={2024},
  doi = {10.48550/arXiv.2411.17431}
}

@article{duchi2012randomized,
author = {Duchi, John C. and Bartlett, Peter L. and Wainwright, Martin J.},
title = {Randomized Smoothing for Stochastic Optimization},
journal = {SIAM Journal on Optimization},
volume = {22},
number = {2},
pages = {674--701},
year = {2012},
doi = {10.1137/110831659},

eprint = { 
    
        https://doi.org/10.1137/110831659
    
    

}
}

@article{nesterov2017random,
author = {Nesterov, Yurii and Spokoiny, Vladimir},
title = {Random Gradient-Free Minimization of Convex Functions},
year = {2017},
issue_date = {April     2017},
publisher = {Springer-Verlag},
address = {Berlin, Heidelberg},
volume = {17},
number = {2},
issn = {1615-3375},
doi = {10.1007/s10208-015-9296-2},
journal = {Found. Comput. Math.},
pages = {527--566},
numpages = {40}
}

@inproceedings{berthet2020perturbed,
 author = {Berthet, Quentin and Blondel, Mathieu and Teboul, Olivier and Cuturi, Marco and Vert, Jean-Philippe and Bach, Francis},
 booktitle = {{Advances in Neural Information Processing Systems}},
 editor = {H. Larochelle and M. Ranzato and R. Hadsell and M.F. Balcan and H. Lin},
 pages = {9508--9519},
 publisher = {Curran Associates, Inc.},
 title = {Learning with Differentiable Pertubed Optimizers},
 url = {https://proceedings.neurips.cc/paper_files/paper/2020/file/6bb56208f672af0dd65451f869fedfd9-Paper.pdf},
 volume = {33},
 year = {2020}
}

@article{spallanzani2019additive,
  title={Additive Noise Annealing and Approximation Properties of Quantized Neural Networks},
  author={Matteo Spallanzani and Lukas Cavigelli and Gian Paolo Leonardi and Marko Bertogna and Luca Benini},
  journal={ArXiv},
  year={2019},
  volume={abs/1905.10452},
  url={https://api.semanticscholar.org/CorpusID:166228536}
}

@article{ma2023noise,
title = {Exploiting noise as a resource for computation and learning in spiking neural networks},
journal = {Patterns},
volume = {4},
number = {10},
pages = {100831},
year = {2023},
issn = {2666-3899},
doi = {10.1016/j.patter.2023.100831},
author = {Gehua Ma and Rui Yan and Huajin Tang}
}

@article{kim2018weighted,
title = {Deep neural networks with weighted spikes},
journal = {Neurocomputing},
volume = {311},
pages = {373--386},
year = {2018},
issn = {0925-2312},
doi = {10.1016/j.neucom.2018.05.087},
author = {Jaehyun Kim and Heesu Kim and Subin Huh and Jinho Lee and Kiyoung Choi}
}

@inproceedings{park2019burst,
  title     = {Fast and Efficient Information Transmission with Burst Spikes in Deep Spiking Neural Networks},
  author    = {Park, Seongsik and Kim, Seijoon and Choe, Hyeokjun and Yoon, Sungroh},
  booktitle = {{Proceedings of the 56th Annual Design Automation Conference (DAC)}},
  pages     = {1--6},
  year      = {2019}, doi = {10.1145/3316781.3317822}
}

@INPROCEEDINGS{rueckauer2018temporal,
  author={Rueckauer, Bodo and Liu, Shih-Chii},
  booktitle={{2018 IEEE International Symposium on Circuits and Systems (ISCAS)}}, 
  title={Conversion of analog to spiking neural networks using sparse temporal coding}, 
  year={2018},
  volume={},
  number={},
  pages={1--5},
  doi={10.1109/ISCAS.2018.8351295}}

@inproceedings{lee2025statten,
title={Spiking transformer with spatial-temporal attention},
author={Lee, Donghyun and Li, Yuhang and Kim, Youngeun and Xiao, Shiting and Panda, Priyadarshini},
booktitle={{Proceedings of the Computer Vision and Pattern Recognition Conference}},
pages={13948--13958},
doi={10.1109/CVPR52734.2025.01302},
year={2025}
}

@inproceedings{zhou2024qkformer,
 author = {Zhou, Chenlin and Zhang, Han and Zhou, Zhaokun and Yu, Liutao and Huang, Liwei and Fan, Xiaopeng and Yuan, Li and Ma, Zhengyu and Zhou, Huihui and Tian, Yonghong},
 booktitle = {{Advances in Neural Information Processing Systems}},
 doi = {10.52202/079017-0416},
 editor = {A. Globerson and L. Mackey and D. Belgrave and A. Fan and U. Paquet and J. Tomczak and C. Zhang},
 pages = {13074--13098},
 publisher = {Curran Associates, Inc.},
 title = {{QKFormer}: Hierarchical Spiking Transformer using {Q-K} Attention},
 volume = {37},
 year = {2024}
}

@misc{pan2025spikingbrain,
  title   = {{SpikingBrain}: Spiking brain-inspired large models},
  author  = {Pan, Yuqi and Feng, Yupeng and Zhuang, Jinghao and Ding, Siyu and Xu, Han and Liu, Zehao and Sun, Bohan and Chou, Yuhong and Qiu, Xuerui and Deng, Anlin and Hu, Anjie and Wang, Shurong and Zhou, Peng and Yao, Man and Wu, Jibin and Yang, Jian and Sun, Guoliang and Xu, Bo and Li, Guoqi},
  howpublished = {arXiv}, year = {2025},
  doi = {10.48550/arXiv.2509.05276}
}

@InProceedings{yang2024gla,
  title = 	 {Gated Linear Attention Transformers with Hardware-Efficient Training},
  author =       {Yang, Songlin and Wang, Bailin and Shen, Yikang and Panda, Rameswar and Kim, Yoon},
  booktitle = 	 {{Proceedings of the 41st International Conference on Machine Learning}},
  pages = 	 {56501--56523},
  year = 	 {2024},
  editor = 	 {Salakhutdinov, Ruslan and Kolter, Zico and Heller, Katherine and Weller, Adrian and Oliver, Nuria and Scarlett, Jonathan and Berkenkamp, Felix},
  volume = 	 {235},
  series = 	 {Proceedings of Machine Learning Research},
  publisher =    {PMLR},
  url = 	 {https://proceedings.mlr.press/v235/yang24ab.html}
}

@ARTICLE{davies2018loihi,
  author={Davies, Mike and Srinivasa, Narayan and Lin, Tsung-Han and Chinya, Gautham and Cao, Yongqiang and Choday, Sri Harsha and Dimou, Georgios and Joshi, Prasad and Imam, Nabil and Jain, Shweta and Liao, Yuyun and Lin, Chit-Kwan and Lines, Andrew and Liu, Ruokun and Mathaikutty, Deepak and McCoy, Steven and Paul, Arnab and Tse, Jonathan and Venkataramanan, Guruguhanathan and Weng, Yi-Hsin and Wild, Andreas and Yang, Yoonseok and Wang, Hong},
  journal={IEEE Micro}, 
  title={Loihi: A Neuromorphic Manycore Processor with On-Chip Learning}, 
  year={2018},
  volume={38},
  number={1},
  pages={82--99},
  doi={10.1109/MM.2018.112130359}}

@article{
merolla2014million,
author = {Paul A. Merolla  and John V. Arthur  and Rodrigo Alvarez-Icaza  and Andrew S. Cassidy  and Jun Sawada  and Filipp Akopyan  and Bryan L. Jackson  and Nabil Imam  and Chen Guo  and Yutaka Nakamura  and Bernard Brezzo  and Ivan Vo  and Steven K. Esser  and Rathinakumar Appuswamy  and Brian Taba  and Arnon Amir  and Myron D. Flickner  and William P. Risk  and Rajit Manohar  and Dharmendra S. Modha },
title = {A million spiking-neuron integrated circuit with a scalable communication network and interface},
journal = {Science},
volume = {345},
number = {6197},
pages = {668--673},
year = {2014},
doi = {10.1126/science.1254642},
eprint = {https://www.science.org/doi/pdf/10.1126/science.1254642}}

@InProceedings{xiao2023smoothquant,
  title = 	 {{S}mooth{Q}uant: Accurate and Efficient Post-Training Quantization for Large Language Models},
  author =       {Xiao, Guangxuan and Lin, Ji and Seznec, Mickael and Wu, Hao and Demouth, Julien and Han, Song},
  booktitle = 	 {{Proceedings of the 40th International Conference on Machine Learning}},
  pages = 	 {38087--38099},
  year = 	 {2023},
  editor = 	 {Krause, Andreas and Brunskill, Emma and Cho, Kyunghyun and Engelhardt, Barbara and Sabato, Sivan and Scarlett, Jonathan},
  volume = 	 {202},
  series = 	 {Proceedings of Machine Learning Research},
  publisher =    {PMLR},
  url = 	 {https://proceedings.mlr.press/v202/xiao23c.html}
}

\clearpage
\appendix
\counterwithin*{figure}{section}\counterwithin*{table}{section}\counterwithin*{equation}{section}
\setcounter{algorithm}{0}\renewcommand{\thealgorithm}{\Alph{section}.\arabic{algorithm}}
\crefalias{section}{appendix}\crefalias{subsection}{appendix}
% ==================================================================
\FloatBarrier
\section{The count neurons: derivations and related neurons}\label{app:neurons}
% ==================================================================
This appendix gives the layer algorithm (\cref{alg:layer}), derives the three counts of \cref{sec:neuron} from their
membrane equations, and relates the count neurons to earlier graded neurons and to the theta neuron. In each case the
drive above rheobase $\xi=I-\theta_0$ is held constant over the window and the count is the number of spikes in the
window, capped at $D$.

\begin{algorithm}[!htbp]
\caption{One IFICON layer at inference (prompt of $N$ tokens; all neuron populations ON/OFF except the MLP hidden one; $n_\cdot$ and $s_\cdot$ are the count and signed count of the named population, and the gains are per part and coordinate as in \eqref{eq:attn-blocks}). The
symbols are defined in \cref{sec:neuron,sec:attention,sec:ops}.}
\label{alg:layer}
\begin{algorithmic}[1]
\Require membrane $\h\in\R^{N\times d}$, token keys $\kappa$, run layout $\varrho(\cdot)$, visibility $\Lambda$
\State $\s\gets s_{\mathrm{in}}(\h)$ \Comment{signed counts, $\le D_{\mathrm{in}}$ comparisons per ON or OFF neuron, \eqref{eq:ops-neuron}}
\State $q\gets n_q(\s W_Q)$, $k\gets n_k(\s W_K)$, $v\gets s_v(\s W_V)$ \Comment{row additions \eqref{eq:ops-syn}, then counts}
\State $\hat q\gets[q,\,n^{\mathrm{pl}}(\kappa-s_\eta)]$, $\hat k\gets[k,\,w_\eta n^{\mathrm{pl}}(\kappa)]$ \Comment{place cells: table lookup}
\State $S_\varrho\gets\sum_{j\in\varrho}\hat k_jv_j^\top$ per run and mask block \Comment{coincidence counts \eqref{eq:ops-and}}
\State $\tilde S_{\varrho}\gets\sum_\beta g_{\eta\beta}\sum_{\varrho'}\Lambda^\beta_{\varrho\varrho'}S_{\varrho'}$ \Comment{static gains, once per run}
\State $o_i\gets\big(\hat q_i^\top\tilde S_{\varrho(i)}+[r_i{=}2]\,g^\circ_\eta(\hat q_i^\top\hat k_i)v_i\big)/N_{\mathrm{vis}}(\varrho(i))$ \Comment{additions; constant folded}
\State $\h\gets\h+s_o(o)W_O$ \Comment{attention output, residual}
\State $\h\gets\h+n_{\mathrm{hid}}\big(s_{\mathrm{in}}'(\h)W_{\mathrm{up}}\big)W_{\mathrm{down}}$ \Comment{spike-driven MLP}
\end{algorithmic}
\end{algorithm}

\subsection{IF count}\label{app:neuron-if}
The non-leaky IF neuron integrates $V_t=V_{t-1}+\xi$ and, when $V_t\ge1$, emits a spike and subtracts 1 (soft reset).
Started at $V_0=\vartheta\in[0,1)$, its membrane after $t$ steps is $\vartheta+t\xi$ minus the number of spikes so far,
so for $0\le\xi\le1$ (at most one spike per step) the number of spikes after $D$ steps is the number of integers crossed
by $\vartheta+t\xi$, $t=1,\dots,D$:
\begin{equation}\label{eq:count-if}
n^{\mathrm{IF}}_\vartheta(\xi)=\min\big(\lfloor D\,\relu(\xi)+\vartheta\rfloor,\,D\big).
\end{equation}
For $\xi\le0$ the membrane never reaches 1, and for $\xi>1$ the count is capped at $D$. With $\vartheta=\frac12$ it is the
rounding $\round(D\,\relu(\xi))$. The count is the quantisation-clip-floor-shift activation of ANN-to-SNN
conversion \citep{bu2022qcfs}, with the shift equal to the start phase; it reaches $k$ at $\xi\ge(k-\vartheta)/D$, the IF
thresholds of \eqref{eq:ladder}.

\subsection{QIF count}\label{app:neuron-qif}
The QIF count follows in closed form from the QIF equation; the neuron is never integrated in time. Each neuron obeys the
QIF equation $\tau\dot V=V(V-1)+I_{\mathrm{QIF}}$ of \citet{klos2025smooth}, with an input
$I_{\mathrm{QIF}}=\frac14-\theta_0+I$ held constant over a window:
\begin{equation}\label{eq:qif}
\tau\dot V=V(V-1)+\tfrac14-\theta_0+I,\qquad \theta_0=\softplus(\theta_{0,\mathrm{raw}})>0 .
\end{equation}
Here $I$ is the neuron's normalised drive and $\theta_0$ its learned rheobase; a spike is $V\to+\infty$, followed by a
reset to $V=-\infty$ (\citealp[Lemma~2]{ermentrout1986parabolic}; \citealp[Sec.~8.1.3 and Ch.~8,
Ex.~6]{izhikevich2007dynamical}). With $y=V-\frac12$,
\begin{equation}\label{eq:qif-w}
\tau\dot y=y^2+\xi .
\end{equation}
For $\xi\le0$, $y$ relaxes to the stable root $y_-=-\sqrt{-\xi}$ and never spikes, so the count is $0$. For $\xi>0$,
$\dot y>0$ everywhere and $y$ runs from the reset $-\infty$ to the spike $+\infty$; separating variables and substituting
$y=\sqrt\xi\,s$, the time from $y=a$ to the next spike is
\begin{equation}\label{eq:qif-travel}
T(a)=\tau\int_a^{\infty}\frac{\mathrm dy}{y^2+\xi}=\frac{\tau}{\sqrt \xi}\int_{a/\sqrt \xi}^{\infty}\frac{\mathrm ds}{1+s^2}.
\end{equation}
Over the whole line the last integral is $\pi$, which gives the inter-spike interval and firing rate
\begin{equation}\label{eq:qif-period}
T_{\mathrm{isi}}=T(-\infty)=\frac{\pi\tau}{\sqrt{\xi}},\qquad f=\frac{1}{T_{\mathrm{isi}}}=\frac{\sqrt{\xi}}{\pi\tau},
\end{equation}
the square-root frequency--current curve of a type-I neuron. If the window starts with a fraction $\vartheta\in[0,1)$ of
the period already elapsed, the first spike comes after $(1-\vartheta)T_{\mathrm{isi}}$ and the next ones every
$T_{\mathrm{isi}}$:
\begin{equation}\label{eq:qif-tk}
t_k=(k-\vartheta)\,\frac{\pi\tau}{\sqrt{\xi}},\qquad k=1,2,\dots
\end{equation}
$\vartheta=\frac12$ is the start $V(0)=\frac12$ ($y=0$, first spike after $T(0)=\frac12T_{\mathrm{isi}}$, the integral
over the half line being $\frac\pi2$), and $\vartheta=0$ the start at the reset $V(0)=-\infty$.

\begin{proposition}[Exact spike count]\label{prop:count}
Hold $I$ constant over the window $T_w=D\pi\tau$ and start at phase $\vartheta$ (the window scales with $\tau$, so
the count does not depend on $\tau$). The number of spikes in $[0,T_w]$,
capped at $D$, is
\begin{equation}\label{eq:count-theta}
n^{\mathrm{QIF}}_\vartheta(\xi)=\min\big(\lfloor D\sqrt{\relu(\xi)}+\vartheta\rfloor,\,D\big),
\end{equation}
and for the half-phase start $\vartheta=\frac12$ used at inference the rounding $\min(\round(D\sqrt{\relu(\xi)}),D)$.
\end{proposition}
\begin{proof}
By \eqref{eq:qif-tk}, $t_k\le T_w$ is $k\le D\sqrt{\xi}+\vartheta$, which has $\lfloor D\sqrt{\xi}+\vartheta\rfloor$
positive integer solutions ($\vartheta<1$); for $\xi\le0$ there is no spike (see above). Without a cap the count can exceed
$D$; we cap it at $D$, a design choice that bounds the payload and is not a property of \eqref{eq:qif}.
\end{proof}

By \eqref{eq:qif-tk}, the $k$-th spike falls in the window exactly when $\xi\ge\big((k-\vartheta)/D\big)^2$: the count is
the number of fixed thresholds the drive reaches, the QIF thresholds of \eqref{eq:ladder}, and needs only comparisons
\eqref{eq:ops-neuron}.

\subsection{LIF count}\label{app:neuron-lif}
SpikingJelly's discrete LIF neuron \citep{fang2023spikingjelly} is
\begin{equation}\label{eq:lif}
H_t=V_{t-1}+\tfrac1\tau\big(X_t-(V_{t-1}-V_{\mathrm{reset}})\big),\quad S_t=\mathbf 1[H_t\ge V_{\mathrm{th}}],\quad
V_t=H_t(1-S_t)+V_{\mathrm{reset}}S_t .
\end{equation}
With $\tau=2$, $V_{\mathrm{reset}}=0$, $V_{\mathrm{th}}=1$ and a constant input $X$ it computes $H_t=(V_{t-1}+X)/2$;
here $\tau$ is SpikingJelly's decay constant in steps, not the QIF time constant of \cref{app:neuron-qif}.
Started at $V_0=0$, it reaches $H_m=X(1-2^{-m})$ after $m$ steps without a spike, so it spikes at the smallest $m$ with
$X(1-2^{-m})\ge1$, resets to 0 and repeats: it fires every $\Delta=m$ steps, $\lfloor D/\Delta\rfloor$ times in $D$ steps. With
$X=\xi+1$ (so that it fires if and only if $\xi>0$, the role of the rheobase) the condition is $2^{-m}\le\xi/(\xi+1)$, i.e.
\begin{equation}\label{eq:count-lif}
n^{\mathrm{LIF}}(\xi)=\Big\lfloor\frac{D}{\Delta(\xi)}\Big\rfloor,\qquad \Delta(\xi)=\Big\lceil\log_2\Big(1+\frac1\xi\Big)\Big\rceil\quad(\xi>0),
\end{equation}
and $n^{\mathrm{LIF}}=0$ for $\xi\le0$. The count reaches $k$ when $\Delta(\xi)\le\lfloor D/k\rfloor$, i.e.\ at the
thresholds $\theta_k^{\mathrm{LIF}}$ of \eqref{eq:ladder}. Since $\lfloor D/\Delta\rfloor$ takes only the values
$D,\lfloor D/2\rfloor,\lfloor D/3\rfloor,\dots$, the LIF count skips counts: 3 for $D=4$, and 3, 5, 6 and 7 for $D=8$.
It has the coarsest thresholds of the three counts, and the one whose spikes the binary clock reduces most. The LIF neuron has no
start phase.

\subsection{Relation to earlier graded neurons and to the theta neuron}\label{app:graded}\label{sec:theta}
The IF count neuron of IFICON (\cref{sec:neuron}) is not new: it is the quantisation-clip-floor-shift activation used to
train ANNs for conversion to SNNs \citep{bu2022qcfs} (see also
\citealp{rueckauer2017conversion,han2020rmp,deng2021optimal,li2021calibration,bu2022opi}) and, trained with integer values
and unrolled to binary spikes at inference, the integer-LIF neuron of SpikeYOLO \citep{luo2024spikeyolo} and the
spike-firing approximation of SDT-V3 \citep{yao2024sdtv3}. Multi-level and signed spikes also appear in earlier work
\citep{feng2022mlf,guo2024ternary,you2024spikeziptf,hu2023fastsnn}. Our random start phase (\cref{sec:training}) is
stochastic rounding \citep{gupta2015limited}; \citet{li2024noiseadaptor} study training with injected noise for
low-latency SNNs. Burst coding \citep{park2019burst} and temporal coding \citep{rueckauer2018temporal} are related to the
binary clock. We did not find the square-root thresholds of the QIF count or the LIF thresholds used as a trained activation.

\citet{klos2025smooth} and \citet{wan2025lif2qif} train the QIF neuron in its phase form, the theta neuron, with exact
gradients of an event simulation (the \texttt{spikegd} library): with delta-pulse inputs and a fixed phase threshold, a
neuron codes its input in the \emph{time} of one spike, which depends on the order of all its inputs, and is evaluated by
a sequential event loop with a $\tan$ and an $\arctan$ per event. IFICON's QIF count neuron \eqref{eq:qif} uses the same
equation with a constant drive, so that its inter-spike interval $\pi\tau/\sqrt\xi$ depends on the input, and codes the
\emph{number} of spikes in the window (\cref{prop:count}), a pointwise function of the summed input with no ordering. On
one L40S (forward+backward timing as defined by \citealp{wan2025lif2qif}), a transformer block with theta neurons was
107--219$\times$ slower than with LIF, QIF-count or ANN neurons at width 32 for 1--8 blocks and 646--713$\times$ at width
128, and two blocks of width 256 (MLP 1024) on 128 tokens took 0.6\,s per step for a single sequence. Theta neurons are
therefore usable in a transformer, but at this cost, which is why IFICON keeps the QIF equation but evaluates its count in
closed form.

% ==================================================================
\FloatBarrier
\section{Training and implementation details}\label{app:training}
% ==================================================================
\Cref{tab:hyper} collects IFICON's training settings and hyperparameters; ICON-LM's recipe \citep{yang2023finetune} is
the same except where marked.

\begin{table}[pos=!htbp]
\centering\small
\caption{IFICON training settings and hyperparameters on the 19 problem types (ICON-LM: as published and in its released
code).}\label{tab:hyper}
\begin{tabularx}{\textwidth}{>{\raggedright\arraybackslash}p{3.4cm}X}
\toprule
Item & Value\\
\midrule
architecture & $L=6$, $d=256$, $H\times d_h=8\times32$, MLP 1024; 4 own-pair heads; mask-block gains; 4{,}795{,}185
parameters (IFICON-wide: $d=384$, $12\times32$, MLP 1536, 10{,}731{,}721)\\
spike windows & $D_{QK}=D_{\mathrm{hid}}=4$, $D_{\mathrm{in}}=D_V=D_o=8$, $D_{\mathrm{pl}}=16$\\
place cells per head & $P=64$ per coordinate ($t$, $x$), non-periodic, widths $[\frac1{64},\frac14]$, gain 32\\
initial rheobase / gain & synaptic inputs (attention and MLP input, V, O) 0.05 / 0.4; Q, K 0.5 / 1; MLP hidden 0.1 / 1\\
data and loss & ICON's data provider, 19 types mixed, 5 demos + 1 question, 41--50 points per function; MSE on every
output after the first demo, $+\,10^{-4}\relu(\bar f-0.1)$ rate penalty on the mean firing rate $\bar f$ (adds less than
$2\times10^{-5}$ to the loss)\\
normalisation & PTBN, LN$\to$BN over 80\% of training, BN momentum 0.99 and offset $10^{-5}$, precise BN on 200 batches
at the end (ICON-LM: LayerNorm)\\
surrogate & \eqref{eq:surr-if}, \eqref{eq:surr}, $\epsilon=4\times10^{-3}$, $\lambda_{\mathrm s}=0.1$, $\tau_s=0.25$;
LIF: ATan, $\alpha=2$\\
random phase & first 80\% of training, then $\vartheta=\frac12$\\
optimiser & AdamW \citep{kingma2015adam,loshchilov2019adamw}, weight decay $10^{-4}$, gradient clip 1
\citep{pascanu2013difficulty}; peak $2\times10^{-4}$ (ICON-LM $10^{-4}$), 10\% linear warm-up, cosine decay to 0
\citep{loshchilov2017sgdr}\\
batch / steps & 24 prompts of 800 tokens / $10^6$ (as ICON-LM)\\
weight average & EMA, an exponential form of iterate averaging \citep{polyak1992averaging}, decay 0.9995 per step, applied every 10 steps as $0.9995^{10}$
(reported: final weights; EMA identical within 0.001)\\
hardware, time & one NVIDIA L40S: 21.5\,h (ICON-LM: 43.7\,h measured on the L40S, 37.5\,h on an RTX 4090 published)\\
\bottomrule
\end{tabularx}
\end{table}

\paragraph{Surrogates.} Gradients flow through a surrogate $p(I)$ with the straight-through
estimator \citep{bengio2013ste} and a surrogate gradient \citep{neftci2019surrogate}
\begin{equation}\label{eq:ste}
\hat n=\sg(n)+p(I)-\sg\big(p(I)\big),
\end{equation}
which equals $n$ exactly in the forward pass. For the IF and QIF counts the surrogate is the neuron's unrounded rate,
with exponential tails so that silent and saturated neurons keep a gradient ($\xi=I-\theta_0$, $\lambda_{\mathrm s}=0.1$, $\tau_s=0.25$):
\begin{equation}\label{eq:surr-if}
p^{\mathrm{IF}}(I)=\begin{cases}\lambda_{\mathrm s} D\tau_s\big(\exp(\xi/\tau_s)-1\big), & \xi<0,\\[2pt]
D\min(\xi,1)+\lambda_{\mathrm s} D\tau_s\big(1-\exp(-(\xi-1)_+/\tau_s)\big), & \xi\ge0,\end{cases}
\end{equation}
\begin{equation}\label{eq:surr}
p^{\mathrm{QIF}}(I)=\begin{cases}\lambda_{\mathrm s} D\tau_s\big(\exp(\xi/\tau_s)-1\big), & \xi<0,\\[2pt]
D\big(\sqrt{\min(\xi,\xi_s)+\epsilon}-\sqrt\epsilon\big)+\lambda_{\mathrm s} D\tau_s\big(1-\exp(-(\xi-\xi_s)_+/\tau_s)\big), & \xi\ge0,\end{cases}
\end{equation}
where the QIF rate's slope is capped by $\epsilon=4\times10^{-3}$ and $\xi_s=(1+\sqrt\epsilon)^2-\epsilon$. The LIF count
is trained as in SpikingJelly \citep{fang2023spikingjelly}, through its $D$ unrolled steps with the ATan surrogate of the
threshold (SpikingJelly's default $\alpha=2$) and the reset detached.

\paragraph{Random start phase.} During the first 80\% of training each IF and QIF neuron starts its window at a random
phase $\vartheta$. With $r(\xi)$ the unrounded count ($D\,\relu(\xi)$ or $D\sqrt{\relu(\xi)}$) below saturation,
$\lfloor r+\vartheta\rfloor=\lfloor r\rfloor+\mathbf 1[\vartheta\ge1-\{r\}]$, so
\begin{equation}\label{eq:dither}
\vartheta\sim\mathcal U(0,1)\ \Rightarrow\ \mathbb E_\vartheta[n_\vartheta(\xi)]=r(\xi):
\end{equation}
the forward count is an unbiased estimate of the rate. The phases of a population are a Weyl
sequence \citep{weyl1916gleichverteilung}, $\vartheta_i=\mathrm{frac}(\nu+i\gamma_W)$ over the flattened neuron index
$i$ (32-bit integer arithmetic, 24-bit resolution), with one $\nu\sim\mathcal U(0,1)$ per population and forward pass
and $\gamma_W=(\sqrt5-1)/2$; the ON and OFF neurons of a channel share their phase. For the last 20\% of the steps and at
inference $\vartheta=\frac12$.

\paragraph{PTBN.} $\LN$ is taken over channels \citep{ba2016layernorm}, $\BN$ over all tokens and prompts of the batch
with gradients through the statistics \citep{ioffe2015batchnorm}. From 80\% of training on, $\lambda_p=0$, and
inference uses running statistics recalibrated on 200 training batches (precise BN, \citealp{wu2021rethinking}). At inference
\eqref{eq:ptbn} is the per-channel affine map $I_j=\alpha_jh_j+\zeta'_j$ with $\alpha_j=\gamma_j/(\bar\sigma_j^2+10^{-5})^{1/2}$
and $\zeta'_j=\zeta_j-\alpha_j\bar\mu_j$, where $\bar\mu_j$ and $\bar\sigma_j^2$ are the recalibrated BN mean and variance, so
channel $j$ emits $n\big(\alpha_j(h_j-\theta'_j)\big)$ with $\theta'_j=(\theta_{0,j}-\zeta'_j)/\alpha_j$.

\paragraph{Place-cell kernel.} The quadrature behind \eqref{eq:kernel} is accurate when the Gaussians overlap: for an
interior point and equally spaced centres, Poisson summation bounds its relative ripple by $2\exp(-\pi^2\sigma_\eta^2P^2)$,
below $10^{-3}$ for $\sigma_\eta\ge0.9/P$ and about $10^{-4}$ at the narrowest initial width $\sigma_\eta=1/P$. The cells are not
periodic, so within a few widths of $0$ and $1$ the sum covers only part of the Gaussian and the kernel is weaker; heads
that training narrows below $1/P$ have a kernel that ripples with position. The network is trained on the actual count
kernel, so the learned gain and width are fitted to the kernel the network actually computes, including both effects and the rounding of the counts.
The split of four own-pair heads (\cref{sec:attention}) was set once and not tuned; the wide model keeps four of its
twelve heads as own-pair heads.

\subsection{Integer arithmetic and latency}\label{sec:hw-fpga}
\paragraph{Integer specification.} Synaptic weights become an 8-bit mantissa
times one power of two per weight matrix. Membranes, biases, normalisation parameters and thresholds become 24-bit
fixed point with 12 fractional bits (Q12), and the static attention scalings become an integer multiply followed by a
shift. For hardware we size the run states $S_\varrho$ at 24 bits, the gain-weighted visible state $\tilde S_\varrho$ (the gain-weighted sum of the block states $\bar S_{\varrho\beta}$, \cref{alg:layer}) at 64
bits and the synapse accumulators at 32 bits, which bounds every sum of count products without saturation; our integer
evaluation applies the 8-bit weights and Q12 states and computes these sums in floating point. With the clock evaluated slot by slot on this integer network, the synaptic outputs equal the count-based ones
exactly, and every per-spike operation is a shift and an addition. Three small parts stay off the spike path: the final
per-token LayerNorm, the input embedding with the output projection, and the place-cell counts, which depend only on
token positions and are tabulated once.

\paragraph{Time and latency.} No time is simulated in the model: each population is evaluated once per layer, and the
window $D$ only matters on hardware. There, populations of one layer fire in sequence (input, then $q$, $k$, $v$ in
parallel, then the attention output, the MLP input and the hidden population). With unary counts a layer spans
$8+8+8+8+4=36$ time steps and the six layers 216; with the clock it spans $4+4+4+4+3=19$ slots and the six layers 114.
Tokens of one run are processed in parallel; the run states make attention causal over runs.

% ==================================================================
\FloatBarrier
\section{Problem types and per-type results}\label{app:pertype}
\begin{figure}[pos=!htbp]
\centering
\includegraphics[width=0.7\textwidth]{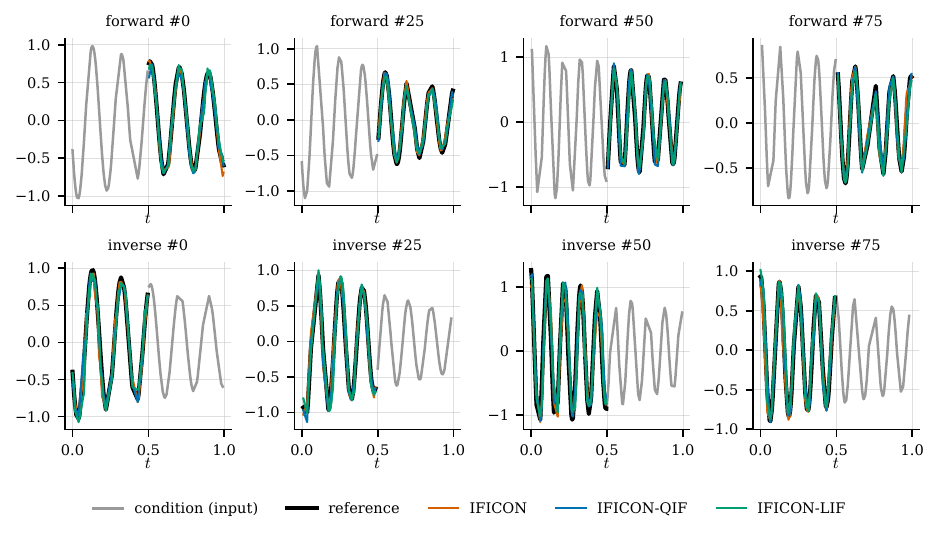}
\caption{Damped oscillator: forward (top, continue the signal from $t\in[0,\frac12]$ to $[\frac12,1]$) and inverse
(bottom), four test prompts each, five demos. Grey: the question's input; black: truth; vermilion: IFICON; blue:
IFICON-QIF; green: IFICON-LIF. Over all 500 test prompts per direction the predicted amplitude is 97--99\% of the
true one and the correlation with the truth 0.98--0.99 for all three neurons.}
\label{fig:osc}
\end{figure}

% ==================================================================
\Cref{tab:types} defines the 19 problem types of \cref{sec:data}, and \cref{fig:osc} shows the hardest family, the damped
oscillator.

\begin{table}[pos=!htbp]
\centering\small
\caption{The 19 problem types of ICON \citep{yang2023icon,yang2023finetune}: forward maps the input to the solution,
inverse the solution back to the input. $c$: control or source term; coefficients are drawn per operator. MFC:
$\inf_{\rho,j}\int_0^1\!\int_0^1 20\,\frac{j^2}{2\rho}\,dx\,dt+\int_0^1g(x)\rho(1,x)\,dx$ subject to
$\partial_t\rho+\partial_xj=0.02\,\partial_{xx}\rho$ (periodic in $x$).}
\label{tab:types}
\begin{tabularx}{\textwidth}{>{\raggedright\arraybackslash}p{3.2cm}>{\raggedright\arraybackslash}X>{\raggedright\arraybackslash}p{4.4cm}}
\toprule
Family & Equation (hidden $\omega$) & Forward / inverse map \\
\midrule
Damped oscillator & $u(t)=A\sin(2\pi t/T+\varphi_0)\,\exp(-\lambda_d t)$ (decay $\lambda_d$) & $u|_{[0,\frac12]}\mapsto u|_{[\frac12,1]}$ / reverse \\
ODE 1 & $u'=a\,c(t)+b$ & $(u_0,c)\mapsto u$ / $u\mapsto c$ \\
ODE 2 & $u'=a\,c(t)\,u+b$ & $(u_0,c)\mapsto u$ / $u\mapsto c$ \\
ODE 3 & $u'=a_1u+a_2c(t)+a_3$ & $(u_0,c)\mapsto u$ / $u\mapsto c$ \\
Poisson & $u_{xx}=c(x)$, Dirichlet data & $c\mapsto u$ / $u\mapsto c$ \\
Linear reaction--diffusion & $-a\,u_{xx}+r(x)\,u=c$ ($a$, $c$ constant) & $r\mapsto u$ / $u\mapsto r$ \\
Nonlinear reaction--diffusion & $-a\,u_{xx}+r\,u^3=c(x)$ & $c\mapsto u$ / $u\mapsto c$ \\
MFC, $g$-parameter & mean-field control, terminal cost $g$ & $\rho_0\mapsto\rho(\cdot,1)$ (1D$\to$1D), $\rho_0\mapsto\rho(t,x)|_{t\ge\frac12}$ (1D$\to$2D), $\rho|_{t<\frac12}\mapsto\rho|_{t\ge\frac12}$ (2D$\to$2D) \\
MFC, $\rho_0$-parameter & mean-field control, initial density $\rho_0$ & $g\mapsto\rho(\cdot,1)$ (1D$\to$1D), $g\mapsto\rho(t,x)|_{t\ge\frac12}$ (1D$\to$2D) \\
\bottomrule
\end{tabularx}
\end{table}

\paragraph{Demo-swap control.} To test whether the models use their demos (\cref{sec:main}), we give every test question
the demos of another operator of the same type: within each evaluation batch the prompts of each type are shifted cyclically by half their number, so every question
receives the demos of a prompt of the same type that belongs to another operator; all 9{,}500 prompts are scored this way. IFICON's error on the forward oscillator then rises to 0.295, and over all types to 0.74. ICON-LM behaves
the same way (0.72 over all types), so both models infer the operator from the demos.

% ==================================================================
% (no \FloatBarrier here: let the appendix text fill the page after the previous floats)
\section{Controls, ablations and other spiking blocks}\label{app:blocks}
% ==================================================================
\paragraph{Dense controls: 8-bit quantisation.} The 8-bit version of ICON-linear quantises the weights of every dense
layer per output channel to 8 bits (symmetric, post-training, no retraining) and uses SmoothQuant scaling
\citep{xiao2023smoothquant} ($\alpha=0.8$) to move activation outliers into the weights. With per-prompt scales, the
SmoothQuant factors are computed from each test prompt's own activations and the inputs of every layer are quantised per
token; both need a maximum over the prompt or token and a division at inference, which our energy estimate does not
charge. With fixed scales, the SmoothQuant factors and one activation scale per layer are calibrated once on 100 training
prompts (maximum of $|x|$, or its 99.99\% or 99.9\% quantile; $\alpha$ and the clipping selected on the validation set of
\cref{app:validation}) and then held fixed, as IFICON's thresholds are. Two further settings separate these steps: plain post-training quantisation uses no SmoothQuant scaling (weights per
output channel, activations per token, scales from the prompt itself), and a mixed setting fixes the SmoothQuant factors
after calibration but keeps per-token activation scales computed at inference. As in IFICON, the input embedding and the output
projection stay in floating point, and so do the elu$+1$ features and the attention state; we nevertheless charge every
MAC of the 8-bit versions at the 8-bit price. The attention-state MACs are 2.1\% of all MACs ($0.06$ of
$2.89\times10^9$), and charging them at float32 prices would raise the 0.67\,mJ to 0.93\,mJ (with 1.8 million elu evaluations not charged), so this
accounting favours the dense network.

\begin{table}[pos=!htbp]
\centering\small
\caption{Matched-precision comparison (five demos): operations, error and 45\,nm compute energy per prompt of each network in
float32 and in 8-bit integer arithmetic, priced at float32 and at integer prices (\cref{sec:measures}). Dense networks perform no
accumulates (0 ACs). ICON-linear 8-bit: post-training quantisation, weights per output channel, embedding and output
projection in float; activation scales per prompt and token, or fixed after calibration on 100 training prompts (see text).
IFICON 8-bit: 8-bit weights with a power-of-two scale, Q12 states. An 8-bit ICON-LM was not run.}
\label{tab:precision}
\begin{adjustbox}{max width=\textwidth}\begin{tabular}{lrrrrlrr}
\toprule
 & \multicolumn{2}{c}{Operations ($10^9$)} & \multicolumn{2}{c}{float32} & \multicolumn{3}{c}{8-bit integer}\\
\cmidrule(lr){2-3}\cmidrule(lr){4-5}\cmidrule(lr){6-8}
Model & ACs & MACs & Error & Energy (mJ) & Setting & Error & Energy (mJ)\\
\midrule
ICON-LM (our run) & 0 & 18.28 & 0.016 & 84.1 & not run & & \\
\midrule
\multirow{4}{*}{ICON-linear} & \multirow{4}{*}{0} & \multirow{4}{*}{2.89} & \multirow{4}{*}{0.031} & \multirow{4}{*}{13.3} & plain post-training quantisation & 0.067 & 0.67\\
 & & & & & SmoothQuant ($\alpha=0.8$), per-prompt scales & 0.041 & 0.67\\
 & & & & & SmoothQuant ($\alpha=0.8$), fixed smoothing, per-token activations & 0.102 & 0.67\\
 & & & & & SmoothQuant ($\alpha=0.5$, 99.99\% clip), all scales fixed & 0.123 & 0.67\\
\midrule
IFICON, unary counts & 6.90 & 0.07 & 0.065 & 6.5 & 8-bit weights, Q12 states & 0.072 & 0.71\\
IFICON, clock coding & 2.62 & 0.07 & 0.065 & 2.7 & 8-bit weights, Q12 states & 0.072 & 0.28\\
\bottomrule
\end{tabular}
\end{adjustbox}
\end{table}

Plain post-training quantisation gives 0.067, and almost all of that loss comes from one layer, the MLP up-projection
(0.062 with only that layer in 8 bits, at most 0.039 for any other layer); SmoothQuant scaling recovers most of it. Of
the fixed-scale calibrations, the one selected on the validation set out of five settings ($\alpha=0.5$ with activation scales clipped at the 99.99\% quantile) gives 0.123, and the five settings give 0.123--0.161. IFICON, trained with its integer counts, is in effect
quantisation-aware, and the dense network is not (\cref{sec:limitations}).

\paragraph{Continuous twins.} For IF the twin is a clean control: its rate has bounded slope, and its gradient is the IF count's own surrogate.
For QIF and LIF it is not.
Their rates have unbounded slope at threshold, $\mathrm d\sqrt\xi/\mathrm d\xi\to\infty$ and similarly for the LIF rate
as $\xi\to0^+$. The QIF count's surrogate caps this slope and the LIF count trains through a bounded ATan surrogate,
but the twins' forward passes keep the steep rates. The LIF twin's backward pass is its own rate, uncapped. We therefore
read the twin step of the gap for IF only.

\paragraph{Other spiking blocks.} All four designs run inside IFICON's network and data with IFICON's recipe, except that STAtten-ICON, QKFormer-ICON and SpikingBrain-ICON use the peak learning rate $10^{-4}$, and with the same analog input
embedding and output projection. SDT-ICON replaces IFICON's attention by the spike-driven self-attention (SDSA) of
\citet{yao2023sdt} and its neurons by one-sided LIF neurons over four time steps, without place cells, mask-block gains or own-pair heads; as the rest of our network
passes spike counts, SDSA is evaluated on the four-step spike counts of these neurons (products of counts), not step by
step on binary spikes as in the original SDT. STAtten-ICON \citep{lee2025statten} computes Spikformer's attention $Q(K^\top V)$ on chunks of two time steps.
QKFormer-ICON \citep{zhou2024qkformer} uses Q-K token attention in the first two layers and Spikformer's attention in the
other four, since its Q-K attention does not mix tokens. These three (none with place cells, mask-block gains or own-pair heads) run under ICON's mask with the static scale
$1/N_{\mathrm{vis}}$ and use SpikingJelly's discrete LIF neurons ($\tau=2$, threshold 1, hard reset to 0, ATan surrogate
with $\alpha=2$) over four time steps. SpikingBrain-ICON applies the spike coding of \citet{pan2025spikingbrain} to
ICON-linear, the closest ANN to their gated linear attention \citep{yang2024gla}: the input of every linear projection
becomes an integer count with a per-token adaptive threshold, $n=\round(x/V_{\mathrm{th}})$,
$V_{\mathrm{th}}=\mathrm{mean}(|x|)/3$, while attention, normalisations and the feed-forward nonlinearity stay in
floating point, trained from the start with the spike coding and 32-bit weights; of its 4.6\,mJ per prompt, 1.8\,mJ are these floating-point operations, charged as MACs.
\Cref{tab:blocks} gives the errors and energies behind \cref{fig:acc-energy}.

\begin{table}[pos=!htbp]
\centering\small
\caption{Other spiking blocks and converted twins: mean relative error over the 19 types and 45\,nm compute energy per
prompt (five demos, float32 prices). Time steps: spike window of the hidden and Q/K neurons, or the conversion window.}
\label{tab:blocks}
\begin{adjustbox}{max width=\textwidth}\begin{tabular}{lrrrrr}
\toprule
Model & Time steps ($D$ or $R$) & Parameters (M) & 1 demo & 5 demos & Energy (mJ)\\
\midrule
SDT-ICON & 4 & 4.79 & 0.398 & 0.298 & 2.0\\
STAtten-ICON & 4 & 4.79 & 0.299 & 0.228 & 2.3\\
QKFormer-ICON & 4 & 4.79 & 0.329 & 0.250 & 2.1\\
SpikingBrain-ICON & -- & 4.74 & 0.073 & 0.053 & 4.6\\
\midrule
IF twin, converted (calibrated) & 4 & 4.80 & 0.407 & 0.315 & 4.7\\
 & 32 & 4.80 & 0.158 & 0.102 & 84.7\\
 & 128 & 4.80 & 0.123 & 0.064 & 2739.7\\
QIF twin, converted (calibrated) & 4 & 4.80 & 0.198 & 0.115 & 7.1\\
 & 16 & 4.80 & 0.165 & 0.083 & 42.6\\
 & 32 & 4.80 & 0.164 & 0.081 & 163.0\\
\bottomrule
\end{tabular}
\end{adjustbox}
\par\smallskip{\footnotesize\raggedright --: not applicable (SpikingBrain-ICON has no spike window: its integer counts are not
bounded by a number of time steps). Blank model cell: the same converted twin at a longer conversion window. SpikingBrain-ICON's energy is for its counts sent as binary digits (9.4\,mJ as unary counts).\par}
\end{table}

\paragraph{Conversion.} The plain conversion ($\delta=0$) fails at short windows for both twins (errors of 3.6 and 3.4 at four time steps). The LIF twin cannot be
converted this way: a discrete LIF neuron fires only every whole number of steps, so its count does not approach the rate
as the window grows, and its calibrated conversion stays at an error of 1.14--1.82 for 4 to 128 time steps.

\paragraph{Per-operator spiking DeepONet.} The DeepONets \citep{lu2021deeponet}, each trained for a single operator of
ODE~1 forward, have a branch $50\to128\to128\to64$ and a trunk $1\to128\to128\to64$ (56{,}321 parameters). Their hidden
layers send IF counts with $D=8$ (straight-through gradient), and their first and last layers are analog, as in IFICON;
an ANN version uses tanh. For each of the first ten test operators, $N$ training pairs are drawn from ICON's generator
with that operator's coefficients fixed; each network is trained once for $2\times10^4$ Adam steps (learning rate
$10^{-3}$, cosine decay, mini-batches of $\min(256,N)$ pairs, mean squared error) and answers the operator's five test
questions, the same 50 questions that IFICON answers in context. Beyond the 5 and 500 training pairs of
\cref{sec:blocks}, the spiking DeepONet reaches 0.137 with 50 pairs and 0.023 with 5{,}000; the ANN DeepONet needs between
50 and 500 pairs to pass IFICON (0.065 with 50, 0.010 with 500).

\subsection{Ablations and selection on the validation set}\label{app:validation}
\Cref{tab:controls} gives the full-scale variants of \cref{sec:components} (the wide network, without own-pair heads, without mask-block gains, and the continuous twins) for each neuron. Without OFF
neurons, trained for the IF count only and with peak learning rate $10^{-4}$, IFICON reaches 0.143 with one demo and 0.073 with five at 3.7\,mJ with unary
counts.

\begin{table}[pos=!htbp]
\centering\small
\caption{IFICON variants at full scale: mean relative error over the 19 types with 1 and 5 demos and 45\,nm compute
energy per prompt (mJ, five demos, float32 prices) with unary counts and with the binary clock, for each neuron.}
\label{tab:controls}
\begin{adjustbox}{max width=\textwidth}\begin{tabular}{lrrrrrrrrrr}
\toprule
 & & \multicolumn{3}{c}{IFICON} & \multicolumn{3}{c}{IFICON-QIF} & \multicolumn{3}{c}{IFICON-LIF}\\
\cmidrule(lr){3-5}\cmidrule(lr){6-8}\cmidrule(lr){9-11}
Variant & Parameters (M) & 1 demo & 5 demos & mJ & 1 demo & 5 demos & mJ & 1 demo & 5 demos & mJ\\
 & & & & counts / clock & & & counts / clock & & & counts / clock\\
\midrule
reference & 4.80 & 0.127 & 0.065 & 6.5 / 2.7 & 0.146 & 0.073 & 8.2 / 3.1 & 0.159 & 0.089 & 7.9 / 2.3\\
wide ($d=384$, 12 heads) & 10.73 & 0.114 & 0.058 & 13.2 / 5.5 & 0.129 & 0.065 & 17.4 / 6.7 & 0.146 & 0.079 & 15.8 / 4.7\\
without mask-block gains & 4.79 & 0.130 & 0.069 & 6.5 / 2.6 & 0.149 & 0.076 & 8.2 / 3.1 & 0.166 & 0.094 & 7.8 / 2.2\\
without own-pair heads & 4.80 & 0.140 & 0.078 & 6.7 / 2.7 & 0.152 & 0.089 & 8.4 / 3.2 & 0.158 & 0.102 & 8.0 / 2.3\\
\midrule
continuous twin (ANN) & 4.80 & 0.105 & 0.048 & 13.3$^\ddagger$ & 0.162 & 0.081 & 13.3$^\ddagger$ & 0.440 & 0.296 & 13.3$^\ddagger$\\
\bottomrule
\end{tabular}
\end{adjustbox}
\par\smallskip{\footnotesize\raggedright $^\ddagger$Dense-MAC count of the twins, which are ANNs and so have no clock-coded energy.\par}
\end{table}

The short-schedule runs that chose the attention components and the learning rate were re-scored, without retraining,
on a validation set drawn from the training distribution with ICON's generator and new seeds (50 operators per family, each posed in every form of its family, five
questions each, 4{,}750 prompts). The validation errors are 0.003--0.008 above the test errors for the short runs and
within 0.002 for the full-scale models. Every selection step (the learning rate $2\times10^{-4}$, the mask-block gains and
the own-pair heads) lowers the error on the validation set as on the test set, and every removal raises it, so the
selected design does not depend on the test set (\cref{tab:validation}; the removals raise the validation error for
IFICON-QIF and IFICON-LIF as well, not tabulated). Two repeats of the reference configuration differ by up to 0.016: their
data order is not fixed and GPU arithmetic is non-deterministic, while the initial weights and the spike phases are
seeded. Starting the IF count at reset instead of half phase raises the five-demo error by 0.020 (to 0.222), only 0.004
above the IF repeat (0.218), and the QIF floor count is 0.011 better than its reference, so the short runs cannot tell the
two starts apart; the half-phase start is kept because its rounding error is zero-mean (\cref{sec:neuron}). The largest
gain among the spike-driven changes in the short runs, removing the OFF populations of the IF count, does not carry over
to full scale (0.073 against 0.065; that run was trained with peak learning rate $10^{-4}$ instead of $2\times10^{-4}$); \cref{tab:ablation} gives all short-schedule runs, one change at a time.

\begin{table}[pos=!htbp]
\centering\small
\caption{Short-schedule runs ($10^5$ steps), one change at a time, for the three count neurons; each column is relative
to its own reference run (first row); in brackets: change of the five-demo error, computed from unrounded errors (it can differ by 0.001 from the difference of the printed
cells). Removing the place cells removes their 192 parameters and, of the 384 place-part block gains (one per head, mask block and coordinate), those of one coordinate; the code keeps the other 192.}
\label{tab:ablation}
\begin{adjustbox}{max width=\textwidth}\begin{tabular}{lrrrrrrr}
\toprule
 & & \multicolumn{2}{c}{IFICON} & \multicolumn{2}{c}{IFICON-QIF} & \multicolumn{2}{c}{IFICON-LIF}\\
\cmidrule(lr){3-4}\cmidrule(lr){5-6}\cmidrule(lr){7-8}
Change & $\Delta$ parameters & 1 demo & 5 demos & 1 demo & 5 demos & 1 demo & 5 demos\\
\midrule
reference (full IFICON settings) & -- & 0.285 & 0.202 & 0.326 & 0.244 & 0.312 & 0.224\\
\midrule
no mask-block gains & $-$624 & 0.296 & 0.217\,{\scriptsize(+0.015)} & 0.335 & 0.252\,{\scriptsize(+0.008)} & 0.323 & 0.240\,{\scriptsize(+0.016)}\\
no own-pair heads & 0 & 0.294 & 0.225\,{\scriptsize(+0.023)} & 0.325 & 0.259\,{\scriptsize(+0.015)} & 0.344 & 0.273\,{\scriptsize(+0.048)}\\
no place cells & $-$384 & 0.300 & 0.223\,{\scriptsize(+0.021)} & 0.331 & 0.250\,{\scriptsize(+0.007)} & 0.331 & 0.249\,{\scriptsize(+0.024)}\\
floor count (no half-phase start)$^\dagger$ & 0 & 0.309 & 0.222\,{\scriptsize(+0.020)} & 0.322 & 0.232\,{\scriptsize($-$0.011)} & \textcolor{gray}{0.313} & \textcolor{gray}{0.227\,{\scriptsize(+0.002)}}\\
one-sided (no OFF neurons) & $-$9{,}216 & 0.258 & 0.168\,{\scriptsize($-$0.033)} & 0.332 & 0.246\,{\scriptsize(+0.002)} & 0.355 & 0.261\,{\scriptsize(+0.036)}\\
LayerNorm instead of PTBN (not spike-driven) & 0 & 0.237 & 0.163\,{\scriptsize($-$0.039)} & 0.305 & 0.220\,{\scriptsize($-$0.024)} & 0.282 & 0.202\,{\scriptsize($-$0.023)}\\
spike window $D_{QK}=D_{\mathrm{hid}}=2$ & 0 & 0.299 & 0.215\,{\scriptsize(+0.013)} & 0.309 & 0.225\,{\scriptsize($-$0.018)} & 0.307 & 0.221\,{\scriptsize($-$0.004)}\\
\bottomrule
\end{tabular}
\end{adjustbox}
\par\smallskip{\footnotesize\raggedright $^\dagger$Start at reset instead of half phase.
The LIF count has no start phase in our code, so the grey LIF entries repeat the reference run and show the run-to-run
variation; a second IF reference run scored 0.301 and 0.218. --: the reference itself (no change). In the spike-window row the input and output windows scale with it ($D_{\mathrm{in}}=D_o=4$).\par}
\end{table}

\begin{table}[pos=!htbp]
\centering\small
\caption{Short-schedule runs ($10^5$ steps) that selected the design, and the full-scale models ($10^6$ steps): mean relative error over the 19 types with five
demos on the test set and on the validation set.}
\label{tab:validation}
\begin{tabular}{llrr}
\toprule
 & & \multicolumn{2}{c}{Error, 5 demos}\\
\cmidrule(lr){3-4}
Short-schedule run & Change & test set & validation set\\
\midrule
\multicolumn{4}{l}{\emph{Selection steps (QIF count, first design)}}\\
first design & peak learning rate $10^{-4}$ & 0.336 & 0.344\\
 & peak learning rate $2\times10^{-4}$ & 0.307 & 0.314\\
 & + mask-block gains ($10^{-4}$) & 0.272 & 0.279\\
 & + own-pair heads ($10^{-4}$) & 0.268 & 0.276\\
 & + both, $2\times10^{-4}$ (final design) & 0.244 & 0.249\\
\midrule
\multicolumn{4}{l}{\emph{Full scale ($10^6$ steps)}}\\
IFICON & & 0.065 & 0.067\\
IFICON-QIF & & 0.073 & 0.075\\
IFICON-LIF & & 0.089 & 0.090\\
IFICON-wide & & 0.058 & 0.059\\
ICON-linear & & 0.031 & 0.032\\
ICON-LM, our run & & 0.016 & 0.016\\
\midrule
\multicolumn{4}{l}{\emph{Removal from the final design}}\\
IFICON & reference & 0.202 & 0.207\\
 & without mask-block gains & 0.217 & 0.221\\
 & without own-pair heads & 0.225 & 0.228\\
\bottomrule
\end{tabular}
\par\smallskip{\footnotesize\raggedright Blank first cell: the same run family as the row above.\par}
\end{table}

% ==================================================================
% (no \FloatBarrier here: let the appendix text fill the page after the previous floats)
\section{Out-of-distribution sets, spike window, spike activity and attention}\label{app:ood}
% ==================================================================
\Cref{tab:ood} gives the error inside and outside the training ranges for the five out-of-distribution types of
\cref{sec:ood}.

\begin{table}[pos=!htbp]
\centering\small
\caption{Relative error (five demos) on ICON's out-of-distribution sets inside (in) and outside (out) the training range
of the coefficients, and their ratio (from unrounded errors); forward and inverse pooled.}
\label{tab:ood}
\begin{adjustbox}{max width=\textwidth}\begin{tabular}{lrrrrrrrrrrrr}
\toprule
 & \multicolumn{3}{c}{IFICON} & \multicolumn{3}{c}{IFICON-QIF} & \multicolumn{3}{c}{IFICON-LIF} & \multicolumn{3}{c}{ICON-LM (our run)}\\
\cmidrule(lr){2-4}\cmidrule(lr){5-7}\cmidrule(lr){8-10}\cmidrule(lr){11-13}
Type & in & out & ratio & in & out & ratio & in & out & ratio & in & out & ratio\\
\midrule
ODE 1 & 0.054 & 0.218 & 4.0 & 0.063 & 0.261 & 4.1 & 0.082 & 0.284 & 3.5 & 0.011 & 0.105 & 9.8\\
ODE 2 & 0.097 & 0.404 & 4.2 & 0.108 & 0.456 & 4.2 & 0.123 & 0.439 & 3.6 & 0.018 & 0.313 & 17.8\\
ODE 3 & 0.061 & 0.247 & 4.0 & 0.072 & 0.278 & 3.9 & 0.095 & 0.304 & 3.2 & 0.014 & 0.112 & 8.2\\
Linear reaction--diffusion & 0.057 & 0.216 & 3.8 & 0.061 & 0.217 & 3.6 & 0.075 & 0.240 & 3.2 & 0.015 & 0.103 & 6.7\\
Damped oscillator & 0.133 & 0.340 & 2.6 & 0.155 & 0.359 & 2.3 & 0.180 & 0.381 & 2.1 & 0.037 & 0.175 & 4.7\\
\bottomrule
\end{tabular}
\end{adjustbox}
\end{table}

\subsection{Spike window at full scale}\label{sec:dsweep}
For a graded count neuron the counterpart of the number of time steps of spiking transformers is the spike window $D$,
the largest count a neuron can send. We train IFICON at full scale ($10^6$ steps, otherwise unchanged) with
$D_{QK}=D_{\mathrm{hid}}=D=1$ (binary Q/K and hidden spikes), 2, 4 (IFICON of \cref{tab:main}) and 8, scaling the input,
value and attention-output windows with it (\cref{tab:dsweep}); each run is trained once. Accuracy improves with the
window but saturates: the five-demo error falls from 0.094 with binary Q/K and hidden spikes to 0.077 ($D=2$) and 0.065
($D=4$), a reduction of 30\% (from unrounded errors), and doubling once more to $D=8$ lowers it only to 0.062 (5\%). The firing rate as a share
of the window falls at the same time (22.7\% to 14.6\%), but not fast enough to offset the larger window: sent as counts,
the energy grows by a factor of 1.5--1.8 per doubling, from 2.6\,mJ ($D=1$) to 6.5\,mJ ($D=4$) and 11.5\,mJ ($D=8$).
Under the binary clock it grows only from 1.8 to 3.3\,mJ over the whole sweep, and only 4.4\% of the slots carry a spike
at $D=8$; the $D=8$ network is then both the most accurate in the sweep and cheaper (3.3\,mJ) than the $D=4$ network sent as counts (6.5\,mJ), 25.6 times below ICON-LM (84.1\,mJ). We keep $D=4$ as the main model, since all other experiments use it; on
hardware with the binary clock a larger window is the better choice.

\begin{table}[pos=!tbp]
\centering\small
\caption{IFICON at full scale with spike windows $D=1,2,4,8$: relative error (mean over the 19 types),
firing rate at five demos, slots per count under the binary clock ($\lceil\log_2(D+1)\rceil$ for the hidden and Q/K
neurons; inputs, values and attention output, with window $2D$, use one slot more), and 45\,nm compute energy per prompt (five demos)
with spike counts and with the binary clock. $D=4$ is IFICON.}
\label{tab:dsweep}
\begin{adjustbox}{max width=\textwidth}\begin{tabular}{rrrrrrrrr}
\toprule
$D$ (hidden, Q/K) & $D_{\mathrm{in}}$ & $D_o$ & Error, 1 demo & 5 demos & Firing (\% of $D$) & Clock slots & mJ, counts & mJ, clock\\
\midrule
1 & 2 & 2 & 0.164 & 0.094 & 22.7 & 1 & 2.6 & 1.8\\
2 & 4 & 4 & 0.143 & 0.077 & 18.8 & 2 & 4.0 & 2.2\\
4 & 8 & 8 & 0.127 & 0.065 & 15.9 & 3 & 6.5 & 2.7\\
8 & 16 & 16 & 0.123 & 0.062 & 14.6 & 4 & 11.5 & 3.3\\
\bottomrule
\end{tabular}
\end{adjustbox}
\end{table}

\subsection{Spike activity and the binary clock}\label{app:spikes}
Across the 19 types the firing rate of IFICON varies only between 15.2\% and 16.5\%. Per layer no layer dominates: the
total stays between 14.6\% and 22.5\% of capacity in every layer with spike counts and between 6\% and 9\% with the binary
clock. \Cref{tab:efficiency} gives the spikes, accumulates and compute energy per prompt of \cref{sec:energy}. To check the identity \eqref{eq:clock} numerically we run each network with every synapse
evaluated slot by slot: the largest difference of any synapse output from the original is $6\times10^{-4}$ (IF),
$4\times10^{-4}$ (QIF) and $1\times10^{-3}$ (LIF), from the float32 summation order (0 in the integer network), and the
relative error stays within 0.4\% of the same network evaluated with spike counts (0.5\% of the reported five-demo result). The clock removes between 50\% and 75\% of the spikes in every
population type.

\begin{table}[pos=!htbp]
\centering\small
\caption{Spikes, accumulates and 45\,nm compute energy (float32 prices) per test prompt (five demos), with unary counts
and with the binary clock. Spike rates over all test prompts with 1--5 demos (five demos alone: 15.9\%, 20.0\%,
20.7\%). The integer IFICON is in \cref{tab:precision}.}
\label{tab:efficiency}
\begin{adjustbox}{max width=\textwidth}\begin{tabular}{llrrrrrrrr}
\toprule
 & & & \multicolumn{2}{c}{Spikes (\% of capacity)} & \multicolumn{2}{c}{ACs ($10^9$)} & MACs & \multicolumn{2}{c}{Energy (mJ)}\\
\cmidrule(lr){4-5}\cmidrule(lr){6-7}\cmidrule(lr){9-10}
Model & Arithmetic & Error, 5 demos & counts & clock & counts & clock & ($10^9$) & counts & clock\\
\midrule
IFICON & float32 & 0.065 & 16.0 & 6.9 & 6.90 & 2.62 & 0.07 & 6.5 & 2.7\\
IFICON-QIF & float32 & 0.073 & 20.0 & 8.1 & 8.82 & 3.14 & 0.07 & 8.2 & 3.1\\
IFICON-LIF & float32 & 0.089 & 20.8 & 6.3 & 8.46 & 2.17 & 0.07 & 7.9 & 2.3\\
\midrule
ICON-linear$^\ddagger$ & float32 & 0.031 & -- & -- & -- & -- & 2.89 & 13.3 & --\\
Continuous twins (IF, QIF, LIF)$^\ddagger$ & float32 & 0.048, 0.081, 0.296 & -- & -- & -- & -- & 2.89 & 13.3 & --\\
ICON-LM (our run) & float32 & 0.016 & -- & -- & -- & -- & 18.28 & 84.1 & --\\
\bottomrule
\end{tabular}
\end{adjustbox}
\par\smallskip{\footnotesize\raggedright $^\ddagger$ICON-linear and the three continuous twins share one
dense-MAC count. --: not applicable (the dense models send no spikes, perform no accumulates and have no clock coding). Split of the ACs ($10^9$, counts / clock): synaptic 6.222 / 2.502 (IF), 7.951 / 3.012 (QIF), 7.589 / 2.055 (LIF), i.e.\ divided by 2.5, 2.6 and 3.7; attention 0.674 / 0.120, 0.866 / 0.130, 0.873 / 0.114, divided by 5.6, 6.7 and 7.7. IFICON's synaptic ACs cost 5.6\,mJ with counts.\par}
\end{table}

\subsection{Attention maps}\label{sec:attn-maps}
\begin{figure}[pos=!hb]
\centering
\includegraphics[width=0.6\textwidth]{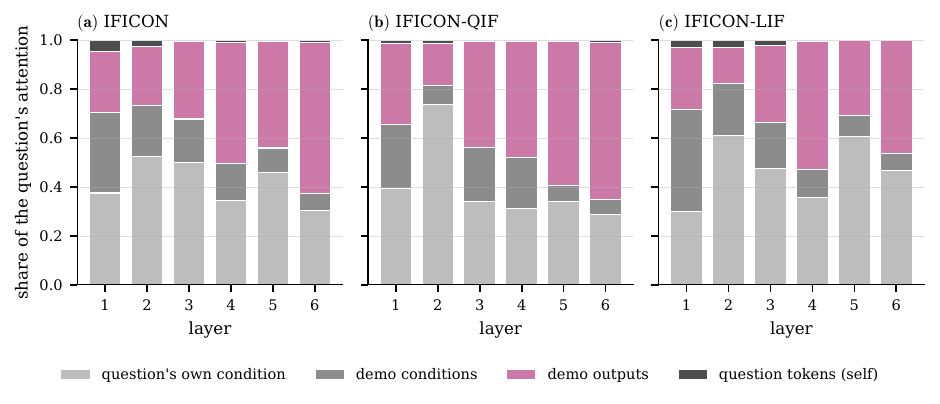}
\caption{Share of the question tokens' attention on their own condition, the demos' conditions, the demos' outputs and
themselves, per layer, for the three count neurons (mean over four test prompts, five demos).}
\label{fig:attn-shares}
\end{figure}
The division-free attention computes $o_i=\sum_j A_{ij}v_j$ with
\begin{equation}
A_{ij}=\frac{1}{N^\eta_{\mathrm{vis}}}\big[g^{\mathrm s}_{\eta\beta}\,q_i^\top k_j+\sum_m g^{\mathrm{pl}}_{\eta\beta m}\,w_\eta\,n^{\mathrm{pl}}(\kappa_{i,m}-s_{\eta,m})^\top n^{\mathrm{pl}}(\kappa_{j,m})\big],\qquad \beta=\beta(i,j),
\end{equation}
for the keys $j$ visible to token $i$ under the ICON mask (plus the self term $g^\circ_\eta$ of \eqref{eq:attn-blocks} for the
question tokens), with the notation of \eqref{eq:attn-blocks}.
All terms are non-negative, so $A$ is an attention map; we reconstruct it exactly from each network's spike counts and
gains on four test prompts per neuron (ODE 1, Poisson, damped oscillator, MFC $g$ 1D$\to$2D; five demos), averaged over
heads. \Cref{fig:attn-shares} shows where the question tokens' attention goes. The pattern is the same for the three
count neurons: in the first layer the question attends to the demos' conditions and its own condition (demo conditions
26--42\% of its attention, demo outputs 25--33\%; for QIF the demo outputs already exceed the demo conditions in the first layer, 33\% against 26\%), and with depth it
shifts toward the demos' outputs (46--64\% in the last layer, demo conditions 6--7\%), i.e.\ the network first relates
conditions and then reads out the demos' answers.

\end{document}